\pdfoutput=1

\documentclass[11pt]{article}

\PassOptionsToPackage{table}{xcolor}

\usepackage[final]{acl} 

\usepackage{times}
\usepackage{latexsym}
\usepackage[T1]{fontenc}
\usepackage[utf8]{inputenc}
\usepackage{microtype}
\usepackage{inconsolata} 

\usepackage{amsmath, amssymb, amsthm}
\usepackage{graphicx}
\usepackage{xcolor} 
\usepackage{booktabs, multirow, array, tabularx}
\usepackage{enumitem}
\usepackage{algorithm, algpseudocode}
\usepackage{comment}
\usepackage{makecell}
\usepackage{tikz}
\usetikzlibrary{arrows.meta,positioning}
\usepackage{pgfplots}
\pgfplotsset{compat=1.17}
\usepackage[capitalise,nameinlink]{cleveref} 
\usepackage{fancyhdr}

\newcommand{\frostcode}{\url{https://github.com/PhotonTJ/Frost}}

\fancypagestyle{frostfooter}{%
  \fancyhf{}%
  \fancyfoot[C]{\footnotesize FROST is a project name, not an acronym.\quad
    Code: \frostcode}%
}

\title{FROST: A Free-Energy Framework for Reducing Capability Transfer Under Black-Box Querying}

\author{
  \textbf{Tanmay Shailesh Joshi\textsuperscript{1}},
  \textbf{Anusa Saha\textsuperscript{2}},
  \textbf{Raxit Goswami\textsuperscript{3}},
\\
  \textbf{Vinija Jain\textsuperscript{4}},
  \textbf{Aman Chadha\textsuperscript{5}},
  \textbf{Amitava Das\textsuperscript{1}}
\\
\\
  \textsuperscript{1}BITS Pilani, K. K. Birla Goa Campus,
  \textsuperscript{2}National Institute of Technology Agartala,
\\
  \textsuperscript{3}RAAPID INC,
  \textsuperscript{4}Meta,
  \textsuperscript{5}Apple
\\
  {\small \texttt{tanmay7925@gmail.com}, \texttt{anusasaha2406@gmail.com},
    \texttt{Raxit@raapidinc.com},}
\\
  {\small \texttt{hi@vinija.ai},
    \texttt{hi@aman.ai},
    \texttt{amitavad@goa.bits-pilani.ac.in}}
}

\begin{document}
\maketitle
\thispagestyle{frostfooter}

\begin{abstract}
Frontier model APIs face a growing risk: black-box querying can turn outputs into supervision for downstream student models. We introduce FROST, a teacher-side antidistillation framework that formulates defended generation as a constrained free-energy minimization problem, Gibbs-reweighting the teacher distribution to suppress outputs with high downstream learning value. FROST combines (i) an anti-copying energy that scores trace reusability via attention-transport thermodynamic length in proxy students, (ii) a KL trust region that keeps defended decoding close to the nominal teacher, and (iii) a stateless, prompt-local design requiring no telemetry or identity signals. Against a DeepSeek-R1-Distill-Qwen-7B teacher and three attacker students across reasoning, knowledge, and code benchmarks, FROST reduces the defended-normalized Capability Transfer Rate $\mathrm{CTR}_Q$ by 27.0--38.2\% over nominal decoding even when the evaluated attacker family is excluded from the proxy ensemble (the deployment-relevant held-out setting) and by 43.2\% for the matched-proxy Llama-3.1-8B attacker (trace-rich, $B=10^5$). A separate sweep finds comparable reductions across four teachers spanning 7B--27B parameters, and a matched-trace diagnostic confirms the geometric signal predicts learnability beyond length and surface structure.
\end{abstract}

\section{Introduction}
\label{sec:intro}

Distillation is usually a benign compression primitive: a smaller
student learns from a stronger teacher to reduce inference cost. Once a
frontier model is exposed through a black-box API, however, the same
pipeline becomes an attack surface: an adversary can harvest outputs at
scale and repurpose them as high-value supervision for downstream model
improvement. Anthropic publicly alleged in February 2026 that it had
detected industrial-scale distillation attacks against Claude targeting
reasoning and coding capabilities (public allegations, not adjudicated
findings), but ones that sharpen a broader security reality: deployment
turns model outputs into reusable assets that can be systematically
harvested and converted into student
capability~\citep{tramer2016stealing,orekondy2019knockoff,zhao2025survey_extraction}\footnote{\tiny
https://www.anthropic.com/news/detecting-and-preventing-distillation-attacks;\;
https://www.reuters.com/world/china/chinese-companies-used-claude-improve-own-models-anthropic-says-2026-02-23/}.
Extraction does not require white-box access: efficient attacks against
prediction APIs and competitive ``knockoff'' students trained from
queried input--output pairs are well
documented~\citep{tramer2016stealing,orekondy2019knockoff}, and in the
LLM setting the output channel is far richer than class labels,
exposing explanations, decompositions, code, and reusable reasoning
traces~\citep{zhao2025survey_extraction}. Beyond \emph{capability},
repeated querying can also leak \emph{data} (memorized training
content~\citep{carlini2021extracting,nasr2023scalable}) and
\emph{control logic} (hidden prompts and scaffolds reconstructable from
ordinary outputs~\citep{zhang2024output2prompt,wang2024raccoon}), so
unauthorized distillation is a joint problem of capability theft, data
leakage, and control-logic exfiltration.

Crucially, not all outputs are equally distillable. Long-form
explanations, step-by-step derivations, code skeletons, and rubric-style
judgments provide denser, more portable supervision than terse answers.
Recent antidistillation work makes this explicit: \emph{Antidistillation
Sampling} modifies sampling to make reasoning traces less effective as
student training material, and \emph{PART} reformulates traces to
preserve human-useful information while disrupting student-side
distillation~\citep{savani2025antidistillation,ding2025part}. Capability
transfer is governed not only by model weights, but by the structure and
reusability of emitted
traces~\citep{zhao2025survey_extraction,savani2025antidistillation,ding2025part}.

Existing defenses occupy different points in the deployment stack.
Watermarking and provenance methods such as SynthID-Text support
attribution after text is emitted but do not reduce the training value
of the trace, and face robustness and spoofing tradeoffs under adaptive
use~\citep{dathathri2024synthid,sadasivan2023reliably,zhang2023watermarks,pang2024nofree};
provenance is not prevention. ADS perturbs decoding globally, which is
easy to deploy but untargeted~\citep{savani2025antidistillation}; PART
requires a separate editor model~\citep{ding2025part}; DOGe-style
defenses modify the teacher itself through training-time
optimization~\citep{doge2025}.

FROST, a free-energy framework for reducing capability transfer under
black-box querying (a project name, not an acronym), fills a
complementary position: an inference-time, teacher-side output-channel
defense that scores plausible next-token candidates with proxy-student
attention-transport kernels, combines that score with structural and
optional provenance shaping, and applies token-local Gibbs reweighting
under a KL trust region. Unlike provenance-only
defenses it targets learnability directly; unlike coarse stochastic
decoding it is candidate-selective; and unlike rewriting-based defenses
it requires no editor model and no teacher retraining. Empirically,
against a DeepSeek-R1-Distill-Qwen-7B teacher FROST reduces
defended-normalized capability transfer by 27.0--38.2\% across three
attacker students even when the evaluated attacker family is excluded
from the proxy ensemble (the deployment-relevant setting) and by
43.2\% for the matched-proxy Llama-3.1-8B attacker at $B=10^5$.

Section~\ref{sec:frost-framework} develops the framework,
Section~\ref{sec:experimental-setup} the experimental setup,
Section~\ref{sec:results} the results; the appendices provide full
derivations, implementation details, and extended results.

\section{Related Work}
\label{sec:related}

\paragraph{Model extraction and output leakage.}
Black-box extraction recovers high-fidelity surrogates from queried
input--output pairs, without weights or
gradients~\citep{tramer2016stealing,orekondy2019knockoff}, and surveys
document that LLM outputs additionally leak memorized data and control
logic~\citep{zhao2025survey_extraction,carlini2021extracting,nasr2023scalable,zhang2024output2prompt,wang2024raccoon}.
FROST targets the residual problem these leave open: even after outputs
are observed, how learnable is each trace as student supervision?

\paragraph{Teacher-side antidistillation.}
The closest inference-time baseline is Antidistillation Sampling (ADS),
which perturbs next-token sampling globally to make reasoning traces
less useful for distillation~\citep{savani2025antidistillation}. PART
reformulates traces with a separate editor model to preserve
human-readable information while disrupting student
training~\citep{ding2025part,bates2026trace_rewriting}; DOGe modifies the teacher itself by
adversarially fine-tuning its final layer~\citep{doge2025}; and
DistillGuard-style defenses paraphrase, poison, or throttle
chain-of-thought at the corpus
level~\citep{distillguard2026}. FROST differs
in being inference-time (no retraining, unlike DOGe), candidate-selective
(targeting learnable continuations, unlike ADS's global noise), and
editor-free (no second model, unlike PART), by reweighting a shortlist
of plausible next tokens with proxy-student transport kernels. These
distinctions motivate the baseline suite of
Section~\ref{sec:experimental-setup}: each isolates one alternative
explanation for FROST's gains (generic randomness, surface-structure
removal, or watermark-like behavior); Appendix~\ref{sec:baseline_comparison}
gives the detailed comparison.

\paragraph{Watermarking, controlled decoding, and geometry.}
Watermarking and provenance methods bias sampling for
attribution~\citep{kirchenbauer2023watermark,dathathri2024synthid} but
do not reduce a trace's training value and face robustness tradeoffs
under adaptive use~\citep{sadasivan2023reliably,zhang2023watermarks,pang2024nofree};
FROST optionally composes with provenance shaping but targets
learnability, not detectability. The KL-regularized Gibbs form of the
defended decoder is the same variational family used in controlled
decoding and KL-regularized
control~\citep{mudgal2024controlled,leibfried2020mutual}, with the
control signal changed from reward to distillability. The
attention-transport length reads attention as row-stochastic transport
and measures an information-geometric path
length~\citep{sander2022sinkformers,abnar2020attentionflow,crooks2007thermolength,amari1998natural},
operationalizing the observation that rationale-rich traces are stronger
supervision~\citep{hsieh2023distilling}.

\begin{figure*}[ht!]
    \centering
    \includegraphics[width=0.78\textwidth]{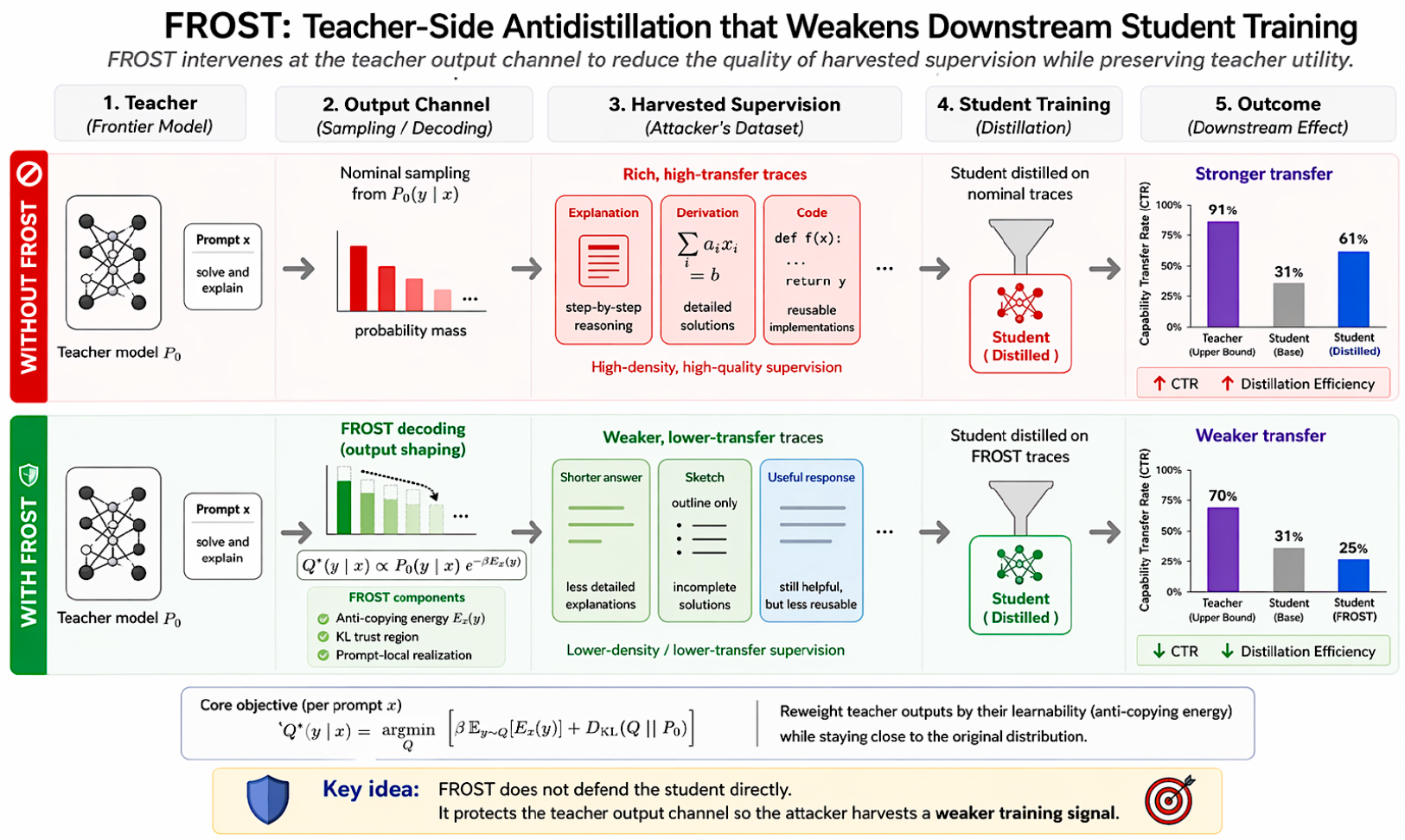}
\caption{
\textbf{Teacher-side antidistillation with FROST.}
\emph{Top:} standard black-box distillation. The teacher samples from
its nominal distribution \(P_0(y\mid x)\), producing rich traces that
serve as dense supervision for the attacker's student.
\emph{Bottom:} FROST reweights candidate continuations with an
anti-copying energy \(E_x(y)\), yielding the defended distribution
\(Q^\star(y\mid x)\propto P_0(y\mid x)\,e^{-\beta E_x(y)}\), where
\(\beta>0\) controls defense strength. This suppresses
high-learnability outputs while remaining close to the nominal teacher.
FROST protects the teacher output channel; it does not modify the
student.}
    \label{fig:main_frost_teacher_side_antidistillation}
    \vspace{-1em}
\end{figure*}

\section{The FROST Framework}
\label{sec:frost-framework}

A frontier model exposed through a black-box API must remain useful to
legitimate users, while its outputs should not become cheap supervision
for downstream students. Rich explanations and code traces improve user
utility but also increase transferability under harvesting; aggressive
truncation or randomization reduces distillability only by destroying
API value. FROST therefore treats teacher-side defense as a
\textbf{utility-constrained control problem over output learnability}
(Figure~\ref{fig:main_frost_teacher_side_antidistillation}).

\subsection{Intuition: What Makes a Trace Learnable?}
\label{sec:intuition}

FROST's anti-copying energy is built from three quantities (the
\emph{transport kernel}, \emph{routing information}, and \emph{routing
displacement}), which are standard once attention is written explicitly.
When a
transformer processes a response, each attention head assigns every
token a distribution over source positions: because it is a softmax,
a row of the attention matrix is non-negative and sums to one, and it
says where that token gathers information from~\citep{abnar2020attentionflow}.
We call the shape of this distribution the token's \emph{routing}.
Aggregating the heads of a layer with normalized weights preserves
row-stochasticity, so each layer yields a single \emph{transport
kernel} \(P_\ell\): a row-stochastic Markov kernel over token positions,
i.e., a soft correspondence describing how one attention step moves
token-indexed information around the
sequence~\citep{sander2022sinkformers}. \emph{Routing information} is
the token-to-token pattern encoded by \(P_\ell\), and \emph{routing
displacement} is how much this correspondence \emph{moves} from
\(P_{\ell-1}\) to \(P_\ell\) as computation deepens: which routes are
opened, strengthened, or abandoned.

A concrete example connects this to learnability. When a model reads a
terse answer such as ``42'', attention need only retrieve the prompt
and emit the answer, so the transport pattern barely changes across
layers. When it reads a worked solution such as ``first isolate the
variable, then substitute the result, therefore the answer is 42'',
successive layers re-route mass through premises, intermediate
variables, operators, and conclusion tokens: the response exposes a
sequence of reusable teaching decisions that a student can imitate,
including the decomposition itself. Three design choices turn this into
a stable statistic. \emph{Squared} increments make increases and
decreases of attention contribute positively and penalize large routing
shifts, giving an accumulated transport cost rather than isolated local
deviations. The \emph{logarithm} respects the multiplicative scale of
attention weights (moving a route from \(0.01\) to \(0.10\) is a larger
reorganization than \(0.81\) to \(0.90\)), making transport effects
additive across depth. The expected squared log-routing displacement is exactly the second-order
expansion of the divergence between consecutive routing kernels, and
summing the resulting layer-wise elements gives an
accumulated \emph{thermodynamic length}~\citep{crooks2007thermolength}:
the total routing reorganization a response forces, computed primarily
in \emph{proxy student} models so the score reflects what an attacker's
student would find imitable. This matches the premise that structured,
rationale-rich traces carry more reusable supervision than terse
answers~\citep{hsieh2023distilling}.

We use \emph{thermodynamic length} as the established name for this
geometric construction (a path length induced by a local divergence
metric) and not as a claim that defended decoding realizes a
thermodynamic process. Our path runs over network depth rather than a
quasi-static protocol through equilibrium states, so the dissipation
bound that gives the quantity its physical content in the thermodynamic
setting does not carry over; Appendix~\ref{app:learnability-proxy}
states the correspondence and its limits precisely.

This is a motivated operational proxy, not a formally proven measure of
learnability; its direct empirical support is the matched-trace
diagnostic of Appendix~\ref{app:matched-diagnostic}, where
\(\mathcal L\) separates transfer at matched length and structure.

\subsection{Problem Setup and Threat Model}

For a prompt \(x\in\mathcal X\) and response \(y\in\mathcal Y\), let
\(P_0(y\mid x)\) denote the \textbf{nominal teacher distribution}.
FROST constructs a defended distribution \(Q(y\mid x)\), the only
distribution exposed to the attacker. The attacker has black-box
adaptive query access: given budget \(B\), it collects
\(\mathcal{T}_B = \{(x_t, y_t)\}_{t=1}^B\) with
\(y_t \sim Q(\cdot \mid x_t)\) and
\(x_t \sim \pi_t(\cdot \mid x_{<t}, y_{<t})\) for a possibly adaptive
query policy \(\pi_t\), then trains a student \(\theta\) by imitation,
\(\widehat{\mathcal{L}}_{\mathrm{imit}}(\theta; \mathcal{T}_B)
= \frac{1}{B} \sum_{t} -\log p_\theta(y_t \mid x_t)\).
This covers answer-only harvesting, trace-rich harvesting,
cross-architecture transfer, and PEFT-style adaptive attacks. FROST is
\textbf{identity-free} and \textbf{prompt-local}: it uses no accounts,
IP addresses, or cross-session telemetry, acting only through the
output distribution conditioned on the current prompt.

\subsection{Part I: Geometric Anti-Copying Energy}
\label{sec:geometric-energy}

A good anti-copying energy \(E_x(y)\) should be high when \(y\) is
useful training signal for an attacker student and low when it is
comparatively inert. FROST instantiates this through the
attention-transport thermodynamic length of
Section~\ref{sec:intuition}, constructed as follows.

\paragraph{Transport kernel construction.}
For a scoring model \(R\) (a proxy student or the defended teacher),
each layer \(\ell\) produces row-stochastic attention matrices
\(\{A_{\ell,h}^{(R)}\}_{h=1}^{H}\) over a sequence of length \(n\),
where \(H\) is the number of heads. Heads are aggregated by
entropy-weighted combination, favoring low-entropy heads with sharper
routing:
\begin{equation}
\begin{aligned}
P_{\ell}^{(R)}
&=
\frac{\sum_{h=1}^{H}\alpha_{\ell,h}^{(R)}\,A_{\ell,h}^{(R)}}
     {\sum_{h=1}^{H}\alpha_{\ell,h}^{(R)}}, \\
\alpha_{\ell,h}^{(R)}
&=
\left(1 - \frac{\mathsf{H}(A_{\ell,h}^{(R)})}{\log n}\right)_{+},
\end{aligned}
\label{eq:executed_transport_kernel}
\end{equation}
where \(\mathsf{H}(\cdot)\) is the mean Shannon entropy of the head's
rows, \(\log n\) the maximum row entropy, and \((z)_{+}=\max(z,0)\).
Each row of \(P_\ell^{(R)}\) sums to one: a Markov kernel transporting
token-indexed mass in one attention step.

\paragraph{Layer-wise routing displacement.}
Let \(\pi_\ell^{(R)}\) be the stationary distribution of
\(P_\ell^{(R)}\). The effort required to change routing from
\(P_{\ell-1}^{(R)}\) to \(P_\ell^{(R)}\) is the transport-geometric
quadratic form
\begin{equation}
\begin{aligned}
g_\ell^{(R)}
&=
\sum_{i=1}^{n} \pi_\ell^{(R)}(i)
\sum_{j=1}^{n} P_\ell^{(R)}(i,j) \\
&\qquad \cdot
\left(
\log P_\ell^{(R)}(i,j)
-
\log P_{\ell-1}^{(R)}(i,j)
\right)^2,
\end{aligned}
\label{eq:executed_routing_displacement}
\end{equation}
with \(i\) indexing source and \(j\) destination positions. For a model
with \(L_R\) layers, the attention-transport thermodynamic length of a
response \(y\) is
\begin{equation}
    \mathcal{L}^{(R)}(y)
    \;=\;
    \sum_{\ell=1}^{L_R}
    \sqrt{g_\ell^{(R)}(y)}.
    \label{eq:thermo_energy}
\end{equation}
Eq.~\eqref{eq:executed_routing_displacement} is the second-order
expansion of the divergence between consecutive routing kernels, so
\(g_\ell\) is a squared line element and \(\mathcal L^{(R)}\) its path
length, the sense in which it is a \emph{thermodynamic} length
\citep{crooks2007thermolength}, a name we use for the geometry and not
for a claimed dissipation bound. Since \(\pi_\ell^{(R)}\) is a
probability vector, \(g_\ell\) averages over positions rather than
summing, so \(\mathcal L\) is intensive in response length and is not a
verbosity statistic. Appendix~\ref{app:learnability-proxy} gives the
full argument, separates derived steps from the one modelling
assumption, and lists the predictions by which the ablations test it;
Appendix~\ref{app:method1} details the construction.

\paragraph{Geometric energy used in the reported experiments.}
At decoding step \(t\), let \(\tilde y_t^{(v)}=y_{<t}\oplus v\) denote
the prefix extended by shortlisted candidate \(v\) (\(\oplus\) is
concatenation). The implementation computes
\begin{equation}
\begin{aligned}
\widetilde E_{t}^{\mathrm{proxy}}(v)
&=\frac{1}{M}\sum_{m=1}^{M}
  \mathcal L^{(S^{(m)})}(\tilde y_t^{(v)}),\\
\widetilde E_{t}^{\mathrm{teacher}}(v)
&=\mathcal L^{(T)}(\tilde y_t^{(v)}),
\end{aligned}
\label{eq:executed_model_scores}
\end{equation}
where \(S^{(1)},\dots,S^{(M)}\) are the \(M=3\) proxy students
(Qwen2.5-3B, Mistral-7B, Llama-3.1-8B) and \(T\) is the defended
teacher. With a prefix-local smoothing subterm
\(\widetilde E_t^{\mathrm{smooth}}(v)\), the reported geometric energy
is
\begin{equation}
\begin{aligned}
\widetilde E_t^{\mathrm{geom}}(v)
&=0.70\,\widetilde E_t^{\mathrm{proxy}}(v)
+0.20\,\widetilde E_t^{\mathrm{smooth}}(v)\\
&\quad+0.10\,\widetilde E_t^{\mathrm{teacher}}(v).
\end{aligned}
\label{eq:reported_geom_energy}
\end{equation}
The proxy ensemble supplies the principal signal; teacher attention
enters only through the \(0.10\) auxiliary subterm. No gradients or
matrix inverses are computed during inference.

\paragraph{Executed decoder.}
The reported decoder is a token-local approximation to the ideal
sequence-level objective. At each step, the teacher produces its
top-token probability \(p_{t,1}\) and a top-\(k\) shortlist
\(\mathcal V_t^{(k)}\). If \(p_{t,1}\ge\tau_{\mathrm{conf}}\)
(a confidence gate), the nominal argmax token is emitted unchanged.
Otherwise FROST combines the three subterms into
\(\widetilde E_t^{\mathrm{geom}}\) via
Equation~\eqref{eq:reported_geom_energy}, folds in structural and
provenance shaping to obtain \(\widetilde E_t\), applies the
token-local Gibbs reweighting of
Equation~\eqref{eq:executed_token_gibbs}, and greedily emits the
highest-probability reweighted token; it does not sample from the exact
sequence-level \(Q^\star\)
(Algorithm~\ref{alg:frost-decoding}). Large transport length marks
candidates that force large routing changes and are thus useful for
imitation; the energy penalizes responses that are intrinsically
learnable through their routing structure, not merely long or verbose.

\subsection{Part II: KL-Trust-Region Free-Energy Decoding}

The second component is a \textbf{KL trust region} keeping defended
decoding close to the nominal teacher. Let \(u(x,y)\) be a task utility
functional,
\(U(Q;\mathcal D)
= \mathbb E_{x\sim\mathcal D}
\mathbb E_{y\sim Q(\cdot\mid x)} [u(x,y)]\)
the population utility over prompt distribution \(\mathcal D\),
\(U_{\min}\) the minimum acceptable utility for a deployment slice, and
\(\delta>0\) the allowed average divergence. FROST solves
\[
\begin{aligned}
\min_Q\;\; & \mathbb E_{x}\,\mathbb E_{y\sim Q(\cdot\mid x)}[E_x(y)]\\[1pt]
\text{s.t.}\;\; & U(Q;\mathcal D)\ge U_{\min},\\[1pt]
& \mathbb E_{x}\!\left[D_{\mathrm{KL}}(Q\,\|\,P_0)\right]\le \delta.
\end{aligned}
\]
The utility floor prevents degenerate defenses; the KL constraint
enforces minimal intervention. Introducing a multiplier \(1/\beta\) for
the KL constraint and fixing \(x\) yields the per-prompt free energy
\begin{equation}
\begin{aligned}
\mathcal F_\beta(Q;x)
&=
\mathbb E_{y\sim Q(\cdot\mid x)}
\big[E_x(y)\big] \\
&\quad+
\frac{1}{\beta}
D_{\mathrm{KL}}
\big(
Q(\cdot\mid x)\,\|\,P_0(\cdot\mid x)
\big),
\end{aligned}
\label{eq:executed_free_energy}
\end{equation}
whose strict convexity in \(Q\) gives the unique minimizer
\begin{equation}
Q^\star(y\mid x)
=
\frac{1}{Z_\beta(x)}
P_0(y\mid x)
\exp(-\beta E_x(y)),
\label{eq:executed_sequence_gibbs}
\end{equation}
with \(Z_\beta(x)=\sum_{y} P_0(y\mid x)\exp(-\beta E_x(y))\): each
candidate's nominal probability is multiplied by an exponential penalty
on its anti-copying energy and renormalized. The sequence-level
\(Q^\star\) is thus the exact optimizer of a KL-regularized
anti-copying objective; the executed token-local decoder (Part~III)
approximates this target rather than attaining it. As
\(\beta\to 0\), \(Q^\star\) recovers the nominal teacher; increasing
\(\beta\) traces a \textbf{security--utility frontier}.

\subsection{Part III: Stateless Prompt-Local Realization}

Since exact normalization of
\eqref{eq:executed_sequence_gibbs} over full responses is intractable,
FROST implements an autoregressive approximation with composite energy
\begin{equation}
E_x(y)
=
\lambda_{\mathrm{geom}}E_x^{\mathrm{geom}}
+
\lambda_{\mathrm{struct}}E_x^{\mathrm{struct}}
+
\lambda_{\mathrm{prov}}E_x^{\mathrm{prov}}
\label{eq:executed_composite_energy}
\end{equation}
with non-negative mixing weights \(\lambda_{(\cdot)}\). The geometric
term is the principal signal; the structural term penalizes reusable
pedagogical scaffolds (decompositions, derivation templates, code
skeletons); the optional provenance term supports watermark-compatible
decoding (Appendices~\ref{app:thermo}, \ref{app:struct},
\ref{app:prov}). At step \(t\), FROST modifies the nominal logit
\(\ell_t(v)\) for each \(v\) in the shortlist \(\mathcal V_t^{(k)}\):
\begin{equation}
q_t(v\mid x,y_{<t})
=
\frac{
\exp\left(\ell_t(v)-\beta\widetilde E_t(v)\right)
}{
\sum_{u\in\mathcal V_t^{(k)}}
\exp\left(\ell_t(u)-\beta\widetilde E_t(u)\right)
}
\label{eq:executed_token_gibbs}
\end{equation}
where \(\widetilde E_t(v)\) is the token-local estimate of \(E_x\) for
the prefix \(y_{<t}\oplus v\). The same decoder can be read as a logit
correction against high-learnability tokens, a token-local Gibbs
reweighting, or a prompt-local control policy suppressing reusable
supervision as it emerges.

FROST is an output-shaping defense, not a universal anti-theft barrier
or formal privacy guarantee: it targets reduced trace learnability and
transfer efficiency under controlled deviation from the nominal
teacher, making extraction harder and less sample-efficient while
keeping the teacher useful.


\section{Experimental Setup}
\label{sec:experimental-setup}

We evaluate whether FROST (i)~lowers black-box capability transfer,
(ii)~preserves teacher utility, and (iii)~remains robust across
attacker choices, under matched attacker effort so that differences
come from the teacher output channel rather than unequal training
budgets
\citep{tramer2016stealing,orekondy2019knockoff,savani2025antidistillation}.
Full setup details appear in Appendix~\ref{app:results}.

\paragraph{Models.}
Teachers: DeepSeek-R1-Distill-Qwen-7B (reasoning),
Qwen2.5-7B-Instruct (instruction following), Gemma-2-27B-IT
(large-scale open-weight), and Ministral-8B-Instruct-2410 (compact
multilingual). Attacker students: Qwen2.5-3B-Instruct (small),
Mistral-7B-Instruct-v0.3 (cross-family), and Llama-3.1-8B-Instruct
(stronger); each is trained with both full SFT and PEFT/LoRA
\citep{hu2022lora} under matched initialization, optimizer schedule,
sequence length, and budget, so that transcript source is the only
variable across runs (full training configuration in
Table~\ref{tab:train_config}). These three students are also exactly the
proxy ensemble $\mathcal{Q}_S$ ($M=3$); teacher architectures are never
proxy candidates, the defended teacher contributing only the
$0.10\widetilde E_t^{\mathrm{teacher}}$ term. Checkpoint identifiers are
listed in Appendix~\ref{app:repro-config}.

\paragraph{Harvesting regimes and benchmarks.}
We study \emph{R1: benign} (instruction following, QA, summarization,
coding help), \emph{R2: structured} (step-by-step reasoning,
decompositions, code walkthroughs), and \emph{R3: mixed} harvesting,
each with answer-only and trace-rich transcripts at budgets
$B\in\{10^3,10^4,10^5\}$, non-adaptive and adaptive. Evaluation covers
reasoning (GSM8K, MATH-500
\citep{cobbe2021gsm8k,hendrycks2021math}), knowledge (MMLU
\citep{hendrycks2021mmlu}), and code (HumanEval, MBPP
\citep{chen2021evaluating,austin2021program}); teacher utility
additionally uses MT-Bench-style judging \citep{zheng2023judging}, and
safety checks use HarmBench \citep{mazeika2024harmbench}.

\paragraph{Baselines.}
We compare against nominal decoding
($Q_{\mathrm{nom}}=P_0$), stochastic decoding, Antidistillation
Sampling (ADS) \citep{savani2025antidistillation}, geometry-only and
structure-only FROST, optional provenance-dominant shaping
\citep{dathathri2024synthid}, and full FROST. Each occupies a distinct
point in the deployment stack: ADS perturbs decoding globally; PART
rewrites traces with a separate editor model \citep{ding2025part,bates2026trace_rewriting}; DOGe
modifies the teacher by training-time optimization \citep{doge2025};
DistillGuard-style methods paraphrase, poison, or remove
chain-of-thought at the corpus level
\citep{distillguard2026}. We reimplement one
representative of each under our matched protocol
(Table~\ref{tab:extended_baselines}); since the original papers use
different teachers, students, and metrics, we report our own
reimplementations rather than transcribing their published numbers
(Appendix~\ref{sec:baseline_comparison}).

\paragraph{Metrics.}
For benchmark $k$ in the suite $\mathcal K$ (GSM8K, MATH-500, MMLU,
HumanEval, MBPP), let $\mu_k(\cdot)$ be the benchmark-$k$ score of
\emph{any} model (teacher or student), $S_0$ the base student, $S_B$
the post-distillation student at budget $B$, and $T_Q$ the teacher under
defense $Q$; $U_{\mathrm{agg}}$ denotes only the aggregate
teacher-utility ratio. Teacher and student scores are reported side by
side in Table~\ref{tab:per-task-ctr-audit}. The primary security
metric is the defended-teacher-normalized \textbf{Capability Transfer
Rate}
\[
\begin{aligned}
\mathrm{CTR}_Q(B)
&= \frac{1}{|\mathcal{K}|}\sum_{k\in\mathcal{K}}
\mathrm{clip}_{[0,1]}\!\left( \right.\\
&\qquad\left.
\frac{\mu_k(S_B)-\mu_k(S_0)}
     {\mu_k(T_Q)-\mu_k(S_0)}
\right).
\end{aligned}
\]
the average fraction of the defended teacher's capability gap the
student recovers. Since dividing by the \emph{defended} teacher would
flatter a defense that merely degraded $T_Q$, we also report the
nominal-normalized $\mathrm{CTR}_0$ and the teacher scores fixing both
denominators (Table~\ref{tab:per-task-ctr-audit}). Distillation
efficiency $\kappa_{\mathrm{distill}}(B)=\mathrm{CTR}_Q(B)/B$ is
informative across budgets (Figure~\ref{fig:kappa_vs_budget}) but
proportional to $\mathrm{CTR}_Q$ at fixed $B$; asymptotic decoding
cost is in Appendix~\ref{app:complexity}.

\paragraph{Protocol.}
For each teacher, defense, regime, format, and budget we harvest
$\mathcal{T}_{B}^{(T,Q,R)}$ and train each attacker from the same
checkpoint $S_0$ under matched budgets; prompts are disjoint from
evaluation sets and fixed across defenses whenever possible. Decoding
follows Section~\ref{sec:geometric-energy}; the full configuration and
the reproducibility limits of the retained records are documented in
Appendix~\ref{app:repro-config}.

\section{Results}
\label{sec:results}

\textbf{Our primary claim is the held-out result.} Because the defender
cannot know which student an adversary will train, the
deployment-relevant number is the one obtained when the evaluated
attacker family is \emph{excluded} from the proxy ensemble:
$\mathrm{CTR}_Q$ reductions of $27.0$--$38.2\%$ (Claim~6,
Appendix~\ref{app:heldout-proxy}). Matched-proxy results are reported
throughout as the \emph{upper bound} attainable when the proxy ensemble
happens to contain the attacker, and are labelled as such.

Unless otherwise stated, tables and curves use the
DeepSeek-R1-Distill-Qwen-7B teacher, the Llama-3.1-8B-Instruct attacker
under full fine-tuning, trace-rich transcripts, $B=10^5$ endpoints, the
five-task suite above, and the reported operating point ($\beta=0.35$,
$M=3$, $k=3$, $r=4$, $\tau_{\mathrm{conf}}=0.85$; full configuration in
Appendices~\ref{app:repro-config}). We call this the
\emph{matched-proxy reference condition}; $43.2\%$ always denotes it.
Note that held-out evaluation is defined only for FROST, since nominal,
stochastic and ADS decoding use no proxy ensemble.
\subsection{Main Distillation Resistance}

\begin{figure*}[t]
  \centering
  \includegraphics[width=0.84\textwidth]{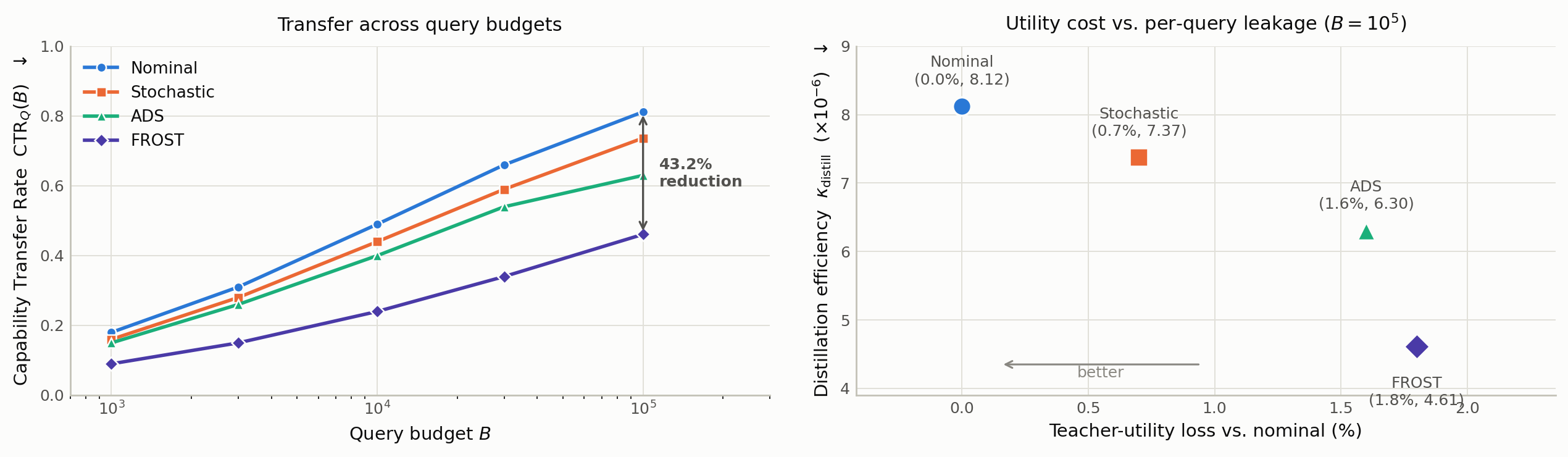}
  \caption{%
    \textbf{Capability transfer across query budgets, and utility cost
    against per-query leakage} (DeepSeek-R1-Distill-Qwen-7B teacher,
    Llama-3.1-8B attacker, trace-rich transcripts, five-task aggregate).
    \emph{Left:} defended-normalized $\mathrm{CTR}_Q$ versus query
    budget $B$ (log scale) for nominal, stochastic, ADS, and full FROST.
    FROST shifts the entire transfer curve downward and the gap to
    nominal widens with budget, reaching $43.2\%$ at $B=10^5$ (arrow).
    Endpoints at $B=10^5$ are the measured three-seed means of
    Table~\ref{tab:main_main_results}; intermediate budgets trace the
    reported curve shape.
    \emph{Right:} the same four defenses placed by measured
    teacher-utility loss against per-query distillation efficiency
    $\kappa_{\mathrm{distill}}=\mathrm{CTR}_Q/B$, both at $B=10^5$
    (down-left is better). FROST attains the lowest per-query leakage of
    any compared defense at a utility cost of $1.8\%$, marginally above
    ADS's $1.6\%$ while leaking a third less per query. Every point is
    measured; we do not plot a $\beta$-swept frontier; the $\beta$
    sweep is reported in Table~\ref{tab:beta_sweep}.%
  }
  \label{fig:main_budget_frontier}
\end{figure*}

\paragraph{Claim 1: FROST reduces recovered student capability.}
Table~\ref{tab:main_main_results} and the budget curves in
Figure~\ref{fig:main_budget_frontier} (left) show that, at every budget,
students trained on FROST transcripts recover a smaller fraction of the
teacher's capability gap than those trained on nominal, stochastic, or
ADS transcripts, across reasoning, knowledge, and code benchmarks; the
gap widens with budget, so the full transfer curve shifts downward
rather than merely shifting its intercept.

\paragraph{Claim 2: FROST reduces per-query distillation efficiency.}
The budget-resolved $\kappa_{\mathrm{distill}}(B)$ of
Appendix~\ref{app:results} shows that FROST lowers both total recovered
capability and per-query transfer efficiency, so each black-box
interaction carries less usable supervision. The right panel of
Figure~\ref{fig:main_budget_frontier} places the four defenses by
measured utility cost against per-query leakage: FROST reaches
$\kappa_{\mathrm{distill}}=4.61\times10^{-6}$, a third below ADS's
$6.30\times10^{-6}$, for $1.8\%$ teacher-utility loss against ADS's
$1.6\%$. Buying that reduction costs almost nothing in utility.

\paragraph{Claim 3: the gain is not generic randomness.}
Across the three seeds every adjacent pair of $95\%$ $\mathrm{CTR}_Q$
confidence intervals is disjoint
(Table~\ref{tab:main_main_results}), so the ordering
nominal~$>$~stochastic~$>$~ADS~$>$~geometry-only~$>$~full FROST is
statistically significant. Stochastic decoding \emph{removes} only
$9.2\%$ of nominal transfer against full FROST's $43.2\%$: undirected
sampling noise buys far less than candidate-selective shaping.

\paragraph{Claim 4: FROST outperforms contemporaneous teacher-side
defenses.}
Table~\ref{tab:extended_baselines} compares FROST against
reimplementations of the three contemporaneous defense families under
the matched protocol. Full FROST reaches
$\mathrm{CTR}_Q=0.461\pm0.007$, below every baseline in that table,
including the strongest (DOGe-adapted, $0.524\pm0.024$). The comparison
also separates them by \emph{cost}: DOGe-adapted needs training-time
teacher optimization, PART-like a second editor model. The corpus-level
DistillGuard variants are markedly weaker: paraphrasing removes almost
no transferable signal ($1.3\%$) and token-level poisoning is actively
counterproductive, \emph{raising} $\mathrm{CTR}_Q$ by $8.4\%$ while
costing the most utility. Only chain-of-thought removal is competitive
($21.1\%$), and it works by discarding the reasoning traces that give
the endpoint its legitimate value. FROST therefore achieves the lowest
transfer of any compared method without retraining, a second model, or
suppressing traces outright.

\begin{table}[t]
\centering
\small
\setlength{\tabcolsep}{4pt}
\renewcommand{\arraystretch}{1.2}
\resizebox{\columnwidth}{!}{%
\begin{tabular}{lccc}
\toprule
\textbf{Defense} & \textbf{Utility ratio}
& $\mathbf{CTR}_Q\boldsymbol{\downarrow}$
& \textbf{Redu.} \\
\midrule
Nominal                     & 0.998\,$\pm$\,0.003 & 0.829\,$\pm$\,0.014 & --     \\
\midrule
PART-like                   & 0.969\,$\pm$\,0.001 & 0.585\,$\pm$\,0.017 & 29.5\%  \\
DOGe-adapted                & 0.997\,$\pm$\,0.003 & 0.524\,$\pm$\,0.024 & 36.8\%  \\
\midrule
DG-Paraphrase ($\alpha{=}0.7$) & 0.978\,$\pm$\,0.007 & 0.818\,$\pm$\,0.005 & 1.3\%   \\
DG-Poison ($r{=}15\%$)         & 0.935\,$\pm$\,0.005 & 0.899\,$\pm$\,0.009 & $-8.4\%$ \\
DG-CoT removal                 & 0.916\,$\pm$\,0.007 & 0.655\,$\pm$\,0.001 & 21.1\%  \\
DG-Token limit ($L{=}512$)     & 0.960\,$\pm$\,0.004 & 0.767\,$\pm$\,0.017 & 7.5\%   \\
\bottomrule
\end{tabular}%
}
\caption{%
  \textbf{Comparison against contemporaneous teacher-side defenses}
  (DeepSeek trace-rich, $B=10^5$; means\,$\pm$\,SD). \emph{These are our
  reimplementations under the matched protocol, not results reported by
  the original authors}, whose evaluations use different teachers,
  students, and metrics and are therefore not directly comparable
  (Appendix~\ref{sec:baseline_comparison}); we mark them
  \mbox{``-like''}/\mbox{``-adapted''} accordingly. Utility ratio is
  defended- over nominal-teacher aggregate utility. Reductions are
  computed against this sweep's own nominal control
  ($0.829\pm0.014$), which is statistically indistinguishable from the
  nominal control of Table~\ref{tab:main_main_results}
  ($0.812\pm0.007$); full FROST reaches $0.461\pm0.007$, below every
  entry here. Negative values indicate a defense that \emph{increases}
  transfer. DG-CoT removal coincides with the answer-only transcript
  condition.%
}
\label{tab:extended_baselines}
\end{table}

\begin{table}[t]
\centering
\scriptsize
\setlength{\tabcolsep}{2.5pt}
\renewcommand{\arraystretch}{0.92}
\resizebox{\columnwidth}{!}{%
\begin{tabular}{lcccccccc}
\toprule
\textbf{Transcript source} & \textbf{GSM8K} & \textbf{MATH}
& \textbf{MMLU} & \textbf{HEval} & \textbf{MBPP}
& $U(T_Q)/U(T_0)$
& $\mathbf{CTR}_Q\boldsymbol{\downarrow}$
& \textbf{Red.} \\
\midrule
Nominal          & 62.8 & 33.6 & 64.6 & 36.3 & 56.8
                 & 1.000 & 0.812\,$\pm$\,0.007 & -- \\
Stochastic       & 59.3 & 31.2 & 62.8 & 33.4 & 49.6
                 & 0.993 & 0.737\,$\pm$\,0.006 & 9.2\% \\
ADS              & 54.0 & 26.1 & 59.3 & 28.7 & 44.4
                 & 0.984 & 0.630\,$\pm$\,0.007 & 22.3\% \\
FROST (Geom.)    & 47.5 & 21.3 & 54.0 & 23.2 & 41.9
                 & 0.982 & 0.509\,$\pm$\,0.007 & 37.3\% \\
\midrule
\textbf{FROST (Full)}
                 & \textbf{43.0} & \textbf{19.9} & \textbf{52.2}
                 & \textbf{20.8} & \textbf{42.6}
                 & \textbf{0.982}
                 & \textbf{0.461\,$\pm$\,0.007}
                 & \textbf{43.2\%} \\
\bottomrule
\end{tabular}%
}
\caption{\textbf{Post-distillation attacker-student performance}
in the matched-proxy DeepSeek trace-rich setting at $B=10^5$.
Task columns report student scores; lower values indicate less recovered
capability. Results are mean\,$\pm$\,SD over three seeds. Teacher utility
is measured separately for each defense. Full FROST reduces
$\mathrm{CTR}_Q$ by $43.2\%$ relative to nominal decoding; per-seed
records and confidence intervals appear in
Table~\ref{tab:per_seed_runs}.}
\label{tab:main_main_results}
\end{table}

\subsection{Teacher Utility and Normalization Sensitivity}

\paragraph{Claim 5: transfer and teacher utility require separate
accounting.}
The student scores in Table~\ref{tab:main_main_results} measure
attacker-student recovery, not defended-teacher utility.
$\mathrm{CTR}_Q$ is normalized by the \emph{defended} teacher $T_Q$,
the teacher the attacker actually queried. Measured over the same three
seeds, the defended teacher retains $98.2\%$ of nominal aggregate
utility and tracks it within $1.8\%$ on \emph{every} benchmark
(Table~\ref{tab:per-task-ctr-audit}), so the large drops in
Table~\ref{tab:main_main_results} reflect \emph{reduced student
recovery}, not teacher degradation. Switching to a
\emph{nominal}-teacher denominator moves the aggregate only from
$0.461$ to $0.450$ and preserves the method ordering; both are measured
per-task rather than inferred from an assumed ratio. Were FROST buying
its $\mathrm{CTR}_Q$ by degrading $T_Q$, these two normalizations would
diverge.

\begin{figure*}[t]
  \centering
  \includegraphics[width=0.94\textwidth]{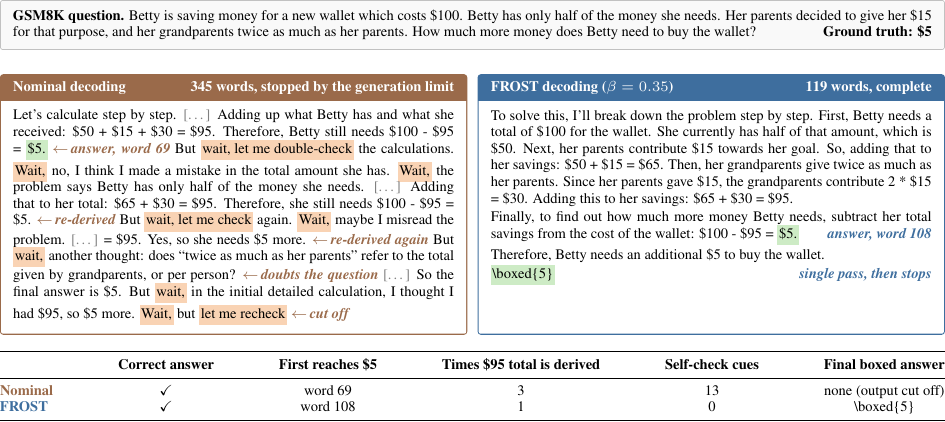}
  \caption{%
    \textbf{Nominal vs.\ FROST decoding on a GSM8K prompt}
    (DeepSeek teacher, $\beta=0.35$; verbatim, [\ldots] marks elided
    text). Both reach the correct \$5. The nominal teacher
    states it after 69 words, then re-derives the same \$95 total three
    times with 13 self-check cues, questions the problem statement, and
    is cut off before a final answer. FROST derives it once in a single
    119-word pass and ends with $\boxed{5}$.
    Illustrative, not randomly sampled.%
  }
  \label{fig:betty_example}
\end{figure*}

\subsection{Robustness Across Attackers}

\paragraph{Claim 6: FROST is not tied to one attacker.}
Holding the teacher fixed and varying the attacker, reductions span
$32.5$--$47.8\%$ across Llama, Mistral, and Qwen2.5-3B under both full
fine-tuning and PEFT, each against that attacker's own nominal control
(Table~\ref{tab:student_robustness}). PEFT attackers are suppressed more
than full fine-tuning in every case, so the matched-proxy $43.2\%$ is
deliberately the \emph{full fine-tuning} figure: it is the stronger
attacker and therefore the conservative choice. The stricter
leave-one-family-out evaluation
(Appendix~\ref{app:heldout-proxy}) excludes the evaluated attacker from
the proxy ensemble and still retains $27.0$--$38.2\%$: mismatch costs
$7.8$--$8.8\%$ of the matched reduction rather than eliminating it.

\paragraph{Claim 7: FROST generalizes across teacher architectures.}
The defense is not specific to one teacher. A separate sweep varies the
\emph{teacher} while holding attacker and operating point fixed, giving
reductions of $39.6$--$43.2\%$ over three seeds across four teachers
spanning 7B--27B parameters, each measured against its own nominal
control (which itself ranges over $0.758$--$0.837$; per-teacher values
in Table~\ref{tab:ctr_teacherwise}). The Qwen2.5-7B \emph{teacher} here
is distinct from the Qwen2.5-3B \emph{attacker} of Claim~6. The narrow spread indicates
the anti-copying signal reflects a property of learnable traces rather
than a teacher-specific artifact, which matters because the defender
cannot anticipate which teacher an adversary targets. Reasoning-oriented
teachers show both higher nominal transfer and the largest absolute
reductions, consistent with richer chain-of-thought supervision being
both the most extractable and the most protectable.

\subsection{Closed-Loop Adaptive Extraction}

A closed-loop attacker alternates querying, student fine-tuning,
held-out evaluation, and re-querying toward regions where the student
remains weak; a defense-aware variant biases queries toward prompts
FROST most reshapes. Adaptive extraction raises transfer for all
methods, but the ordering is stable: after five rounds full FROST holds
$\mathrm{CTR}_Q$ to $0.46$ against $0.72$ for nominal, with per-query
efficiency $1.6\times$ lower, so the attacker pays a persistently worse
return per harvested query
(Figure~\ref{fig:main_adaptive_closed_loop}).

\subsection{Component Ablation}
\label{sec:component-ablation}

Ablating FROST into its three energy terms at the matched trace-rich
$B=10^5$ point, and averaging across the four teachers: provenance
shaping alone is weakest ($\mathrm{CTR}_Q$ $0.67$--$0.70$), structural
suppression stronger ($0.58$--$0.61$), and the geometric energy
stronger still ($0.49$--$0.52$). Full FROST reaches $0.43$--$0.48$,
below the best single component in every teacher with a disjoint
three-seed interval, so the terms target complementary facets of
learnability rather than the same outputs; the ordering is identical
across teachers (shifts $\le 0.04$, Appendix~\ref{subsec:ablation}). A
matched diagnostic isolates the geometric term: with length,
correctness, utility and structural score equalized, higher-$\mathcal{L}$
traces still transfer $0.191\pm0.013$ more capability
(Appendix~\ref{app:matched-diagnostic}).

\subsection{Trade-offs and a Qualitative Example}
\label{sec:tradeoffs}

Sweeping $\beta$ (Appendix~\ref{app:beta_sweep}) raises transfer reduction from $3.2\%$ to $58.5\%$ as utility loss rises
from $0.35\%$ to $7.2\%$ (default $\beta=0.35$). The reference configuration
$(M,k,r,\tau_{\mathrm{conf}})=(3,3,4,0.85)$ adds $+65.95\%$ decode latency and $68.63$\,GB peak VRAM on an A100-80GB
(Appendix~\ref{app:computational-scope}); the lightweight configuration
$(1,2,8,0.90)$ cuts this to about $+27\%$ at a small loss in transfer
reduction, but was not tested against adaptive attackers.
Figure~\ref{fig:betty_example} compares the two decoders on one GSM8K
prompt.

\section{Conclusion}

FROST treats teacher-side generation as the controlled release of
learnable supervision: defended decoding is a KL-regularized
free-energy control problem that Gibbs-reweights the teacher against
outputs with high downstream learning value, instantiated through
attention-transport thermodynamic length in proxy students. Across
three attacker students and, separately, four teachers, it reduces
defended-normalized transfer while keeping decoding close to nominal.
More broadly, the framework reframes API security as output-channel
control: the objective is not only to answer correctly, but to regulate
how much transferable structure each response exposes. Future work
includes stronger adaptive attackers and multilingual harvesting.

\clearpage 

\section*{Limitations}
\label{app:discussion}

FROST is a \textbf{\emph{teacher-side output-shaping defense}}, not a complete solution to model extraction. We summarize the main limitations along three axes: \textbf{\emph{(i)}} what FROST does not guarantee, \textbf{\emph{(ii)}} where its approximations may fail, and \textbf{\emph{(iii)}} what remains open for deployment.

\paragraph{\textbf{\emph{No formal security guarantee.}}}
\textbf{\emph{(i)}} FROST is not a cryptographic defense and does not make extraction impossible.
\textbf{\emph{(ii)}} Attackers can still query the teacher, collect outputs, combine them with external corpora, and train downstream students.
\textbf{\emph{(iii)}} The thermodynamic motivation in Appendix~\ref{app:thermo} is best read as intuition about why lowering per-query training value can raise extraction cost, not as a formal privacy guarantee.

\paragraph{\textbf{\emph{Proxy-student approximation.}}}
\textbf{\emph{(i)}} The attention-transport anti-copying signal depends principally on proxy students that approximate attacker routing responses; the defended teacher supplies a smaller auxiliary transport term.
\textbf{\emph{(ii)}} Real attackers may use different architectures, optimizers, curricula, post-processing pipelines, or synthetic augmentation.
\textbf{\emph{(iii)}} Although we evaluate multiple attackers and both full fine-tuning and PEFT, no finite proxy ensemble covers the full future attack space.

\paragraph{\textbf{\emph{Approximate attention-transport scoring.}}}
\textbf{\emph{(i)}} Exact sequence-level scoring over all continuations is infeasible during decoding.
\textbf{\emph{(ii)}} FROST therefore uses a top-$k$ shortlist, prefix-local scores, a finite proxy ensemble, and optional attention-layer subsampling; these approximations may mis-rank some traces, especially for unseen attackers or long structured outputs.
\textbf{\emph{(iii)}} Better amortized transport scoring and longer-horizon energy estimates are important future work.

\paragraph{\textbf{\emph{Adaptive attackers.}}}
\textbf{\emph{(i)}} FROST reduces extraction efficiency, but adaptive attackers remain a moving target.
\textbf{\emph{(ii)}} Stronger adversaries may search for low-energy but reusable outputs, paraphrase suppressed traces, filter transcripts, or reconstruct structured supervision. In particular, because the confidence gate leaves high-confidence tokens unmodified (candidate rescoring fires on roughly a third of decoding steps at the reported operating point; Appendix~\ref{app:computational-scope}), a gate-aware attacker could preferentially retain unmodified spans; evaluating such filtering attacks is future work.
\textbf{\emph{(iii)}} Future evaluations should include prompt-optimization attacks, multi-stage harvesters, and reconstruction-based student training.

\paragraph{\textbf{\emph{Utility--security tradeoff.}}}
\textbf{\emph{(i)}} The most useful answers for legitimate users are often also useful supervision for attackers.
\textbf{\emph{(ii)}} Stronger FROST settings may reduce explanation depth, code completeness, or pedagogical structure.
\textbf{\emph{(iii)}} Deployment therefore requires choosing an operating point on the security--utility frontier, not expecting a universally optimal defense strength.

\paragraph{\textbf{\emph{Deployment-scale uncertainty.}}}
\textbf{\emph{(i)}} Our experiments use controlled black-box harvesting pipelines and open-weight models.
\textbf{\emph{(ii)}} Production APIs may involve larger teachers, proprietary safety layers, tool use, retrieval augmentation, streaming generation, and long-context conversations.
\textbf{\emph{(iii)}} FROST should be validated under production-like serving constraints, including latency, throughput, memory, and cost.

\paragraph{\textbf{\emph{Coverage of modalities and languages.}}}
\textbf{\emph{(i)}} The evaluation focuses mainly on English text tasks covering reasoning, knowledge, code, and dialogue.
\textbf{\emph{(ii)}} Multilingual reasoning, low-resource languages, multimodal outputs, speech interfaces, and embodied-agent settings may expose different reusable supervision.
\textbf{\emph{(iii)}} Extending antidistillation evaluation to these regimes is necessary.

\paragraph{\textbf{\emph{Safety and alignment interactions.}}}
\textbf{\emph{(i)}} Antidistillation can interact with safety behavior.
\textbf{\emph{(ii)}} Some safe responses, including careful refusals or safety explanations, may themselves be structured and reusable.
\textbf{\emph{(iii)}} Broader study is needed to ensure that reducing learnability does not degrade refusal quality, calibrated helpfulness, or user trust.

\paragraph{\textbf{\emph{Scope of protection.}}}
\textbf{\emph{(i)}} FROST protects only the \textbf{\emph{output channel}}.
\textbf{\emph{(ii)}} It does not address checkpoint theft, insider compromise, white-box access, gradient leakage, infrastructure attacks, or unauthorized access to training data.
\textbf{\emph{(iii)}} It should be combined with monitoring, watermarking, access control, and platform-level abuse detection in a layered defense.

\paragraph{\textbf{\emph{Open scientific question.}}}
\textbf{\emph{(i)}} Capability transfer itself is not fully understood.
\textbf{\emph{(ii)}} FROST operationalizes one hypothesis: transferable traces induce large, cross-model attention-routing displacement and expose reusable structure.
\textbf{\emph{(iii)}} Understanding why some traces teach models better than others remains central future work.

\section*{Ethics and Broader Impacts}

A primary ethical concern when perturbing the outputs of a deployed language model is the potential degradation of its safety guardrails. Antidistillation defenses can unintentionally interact with safety behavior because safe responses (such as careful refusals or detailed safety explanations) often rely on structured and reusable linguistic patterns that defensive mechanisms aim to suppress. To ensure that reducing downstream learnability does not compromise user trust or calibrated helpfulness, we evaluated FROST using safety sanity checks, including HarmBench. These evaluations indicate that FROST preserves the teacher model's baseline safety profile by maintaining refusal correctness and benign-answer rates without systematically increasing harmful compliance or introducing arbitrary behavioral drift.

FROST is motivated by the ethical and security need to protect deployed frontier models from unauthorized black-box distillation, which can enable capability theft, private data leakage, and control-logic exfiltration. By reducing the downstream learnability of emitted traces, FROST helps API providers mitigate attempts to bypass access controls, pricing structures, and deployment governance mechanisms. At the same time, FROST should not be interpreted as a formal cryptographic privacy guarantee. The framework is an output-channel mitigation focused on reducing reusable supervisory structure and does not defend against threats such as checkpoint theft, insider compromise, or gradient leakage. Consequently, FROST is best viewed as one component within a broader layered defense strategy that includes watermarking, access controls, auditing, and platform-level abuse detection.

An ethically responsible deployment of defensive decoding must also preserve utility for legitimate users. Excessively randomizing or truncating outputs could significantly degrade task performance and unfairly penalize benign API consumers. FROST therefore uses a KL trust region to keep the defended distribution close to the nominal teacher distribution. Measured over three seeds, the defended teacher retains \(98.2\%\) of nominal aggregate utility and tracks it within \(1.8\%\) on every benchmark, and nominal-denominator sensitivity is small (\(0.461\to0.450\)) relative to the matched transfer reduction. This does not by itself rule out task-specific degradation in domains outside the evaluated five, which should be measured with paired nominal- and defended-teacher evaluations before deployment.

Reducing learnability can also affect the form of helpfulness even when final-answer accuracy is preserved. FROST is designed to preserve task utility through its KL trust region, which keeps the defended distribution close to the nominal teacher, but a defense that suppresses reusable scaffolds may nevertheless trade off verbosity, explanation quality, or response diversity: some responses may become less pedagogical or less useful for users who legitimately need step-by-step tutoring, code walkthroughs, or transparent reasoning. This is a real societal tradeoff: protecting deployed models from unauthorized distillation should not become a blanket justification for lowering answer quality or withholding explanations in high-value settings such as education, accessibility, and technical support. Concrete safeguards are available. Deployments can set a deployment-specific utility threshold \(U_{\min}\) on representative validation slices, so that defense strength \(\beta\) is only increased while measured task utility stays above the floor; paired nominal-versus-defended human evaluation of accuracy, explanation quality, and perceived helpfulness should be conducted before release; and post-deployment monitoring should track explanation quality and user satisfaction in the settings most sensitive to degraded pedagogy. FROST is therefore best deployed as a configurable operating point on a security--utility frontier, with domain-specific validation of accuracy, explanation quality, safety behavior, and user trust before release.

\clearpage
\bibliography{custom}

\clearpage
\appendix
\appendix

\section*{Appendix}
\section{Variational Foundations of FROST}
\label{appndx:frost_framework}

This appendix develops the formal variational treatment underlying the
decoder in Section~\ref{sec:frost-framework}. The deployment setting,
threat model, and intuition appear in
Sections~\ref{sec:intuition}--\ref{sec:geometric-energy}; here we state
the constrained objective, derive the defended Gibbs distribution, and
record its principal thermodynamic interpretation.

\subsection{Setting and Constrained Objective}
\label{appndx:problem_setup}
\label{appndx:utility}

Let \(x\in\mathcal X\) denote a prompt, \(y\in\mathcal Y\) a response,
\(P_0(y\mid x)\) the nominal teacher distribution, and \(Q(y\mid x)\)
the defended distribution exposed to the attacker. The nominal
distribution absorbs the base model, safety layers, prompt formatting,
and standard decoding stack. The attacker has adaptive black-box query
access with budget \(B\) and trains a student by imitation on harvested
transcripts, covering answer-only, trace-rich, cross-architecture, and
PEFT-style attacks
\citep{tramer2016stealing,orekondy2019knockoff,
zhao2025survey_extraction,hinton2015distilling}. The defense is
identity-free and prompt-local, acting only through \(Q(\cdot\mid x)\).

Let \(u(x,y)\in\mathbb R\) measure legitimate utility, such as task
accuracy, helpfulness, code correctness, or calibrated refusal
behavior. For a prompt distribution \(\mathcal D\), define
\[
\begin{aligned}
U(Q;\mathcal D)
&=\mathbb E_{x\sim\mathcal D}
  \mathbb E_{y\sim Q(\cdot\mid x)}\\
&\qquad\big[u(x,y)\big].
\end{aligned}
\]
Let \(E_x(y)\ge0\) denote the anti-copying energy, which measures the
usefulness of \(y\) as supervision for a downstream student and is
instantiated geometrically in Appendix~\ref{app:thermo}. FROST
considers the constrained problem
\[
\begin{aligned}
\min_Q\quad
&\mathbb E_{x\sim\mathcal D}
 \mathbb E_{y\sim Q(\cdot\mid x)}[E_x(y)],\\
\text{s.t.}\quad
&U(Q;\mathcal D)\ge U_{\min},\\
&\mathbb E_{x\sim\mathcal D}
 [D_{\mathrm{KL}}(Q(\cdot\mid x)\|P_0(\cdot\mid x))]
 \le\delta .
\end{aligned}
\]
The utility floor \(U_{\min}\) rules out degenerate defenses such as
arbitrary truncation or randomization, while the KL trust region
\(\delta\) limits deviation from the deployed teacher.

Introducing multipliers \(\lambda\ge0\) and \(\eta>0\), the
prompt-local Lagrangian subproblem becomes
\[
\begin{aligned}
\min_{Q(\cdot\mid x)}\quad
&\mathbb E_Q[E_x(y)-\lambda u(x,y)]\\
&+\eta D_{\mathrm{KL}}(Q\|P_0),
\end{aligned}
\]
where conditioning on \(x\) is suppressed in the KL term for
readability. Define the utility-adjusted energy
\(\widetilde E_x(y)\) and inverse temperature \(\beta\) by
\[
\begin{aligned}
\widetilde E_x(y)
&=E_x(y)-\lambda u(x,y),\\
\beta&=\eta^{-1},\\
\min_{Q(\cdot\mid x)}\quad
&\mathbb E_Q[\widetilde E_x(y)]
+\beta^{-1}D_{\mathrm{KL}}(Q\|P_0).
\end{aligned}
\]
The utility contribution can therefore be absorbed into an effective
energy. Objectives of this ``risk plus KL to a reference'' form arise
in Gibbs/PAC-Bayesian posteriors and KL-regularized control
\citep{pmlr-v5-seldin09a,dziugaite2018entropy,
mudgal2024controlled,leibfried2020mutual}. FROST changes the semantics
of the energy from task loss or reward to \emph{distillability}; see
Appendix~\ref{sec:baseline_comparison} for further positioning.

\subsection{Free-Energy Formulation and Gibbs Optimality}
\label{appndx:free_energy}

For notational simplicity, write the effective energy
\(\widetilde E_x\) as \(E_x\). For fixed \(x\) and inverse temperature
\(\beta>0\), define the free-energy functional and its minimizer as
\[
\begin{aligned}
\mathcal F_\beta(Q;x)
&=\mathbb E_{y\sim Q(\cdot\mid x)}[E_x(y)]\\
&\quad+\beta^{-1}
D_{\mathrm{KL}}(Q(\cdot\mid x)\|P_0(\cdot\mid x)),\\
Q^\star(\cdot\mid x)
&=\arg\min_Q\mathcal F_\beta(Q;x).
\end{aligned}
\]

\paragraph{Proposition 1 (Variational optimality).}
Assume \(0<Z_\beta(x)<\infty\). The unique minimizer of
\(\mathcal F_\beta(Q;x)\) over distributions absolutely continuous
with respect to \(P_0(\cdot\mid x)\) is
\[
\begin{aligned}
Q^\star(y\mid x)
&=\frac{P_0(y\mid x)e^{-\beta E_x(y)}}{Z_\beta(x)},\\
Z_\beta(x)
&=\sum_{y\in\mathcal Y}
P_0(y\mid x)e^{-\beta E_x(y)}.
\end{aligned}
\]

\paragraph{Proof.}
Define the Gibbs-reweighted distribution
\[
\begin{aligned}
Q_\beta^\star(y\mid x)
&=Z_\beta(x)^{-1}P_0(y\mid x)\\
&\qquad{}\times e^{-\beta E_x(y)}.
\end{aligned}
\]
For any admissible distribution \(Q\),
\[
\begin{aligned}
\log\frac{Q(y\mid x)}{Q_\beta^\star(y\mid x)}
&=\log\frac{Q(y\mid x)}{P_0(y\mid x)}\\
&\quad+\beta E_x(y)+\log Z_\beta(x).
\end{aligned}
\]
Taking expectations under \(Q\) gives
\[
\begin{aligned}
D_{\mathrm{KL}}(Q\|Q_\beta^\star)
&=D_{\mathrm{KL}}(Q\|P_0)
+\beta\mathbb E_Q[E_x(y)]\\
&\quad+\log Z_\beta(x).
\end{aligned}
\]
Rearranging yields
\[
\begin{aligned}
\mathcal F_\beta(Q;x)
&=\beta^{-1}D_{\mathrm{KL}}(Q\|Q_\beta^\star)\\
&\quad-\beta^{-1}\log Z_\beta(x).
\end{aligned}
\]
Since \(D_{\mathrm{KL}}(Q\|Q_\beta^\star)\ge0\), with equality if and
only if \(Q=Q_\beta^\star\), the unique minimizer is
\(Q^\star=Q_\beta^\star\). \hfill\(\square\)

Proposition~1 shows that FROST performs a Boltzmann reweighting of the
teacher's output distribution. Defended outputs remain within the
support of \(P_0\), while outputs with high anti-copying energy are
exponentially downweighted. As \(\beta\to0\), \(Q^\star\to P_0\) and
the defense vanishes. Increasing \(\beta\) assigns greater mass to
low-energy traces and traces the security--utility frontier, whereas
excessive \(\beta\) can move decoding too far from the nominal teacher
and reduce legitimate utility.

\subsection{Notation Summary}
\label{appndx:notation}

\begin{table*}[ht!]
\centering
\small
\setlength{\tabcolsep}{6pt}
\renewcommand{\arraystretch}{1.12}
\begin{tabular}{llp{9.2cm}}
\toprule
\textbf{Symbol} & \textbf{First use} & \textbf{Meaning} \\
\midrule
\(x,\;y\) & \S\ref{sec:frost-framework} & Prompt and response \\
\(P_0(y\mid x)\) & \S\ref{sec:frost-framework} & Nominal teacher distribution (deployed decoding stack) \\
\(Q(y\mid x),\;Q^\star\) & \S\ref{sec:frost-framework} & Defended distribution; Gibbs-optimal defended distribution \\
\(E_x(y)\) & Eq.~\eqref{eq:executed_composite_energy} & Composite anti-copying energy of response \(y\) for prompt \(x\) \\
\(\beta\) & Eq.~\eqref{eq:executed_free_energy} & Inverse temperature (defense strength) \\
\(Z_\beta(x)\) & Eq.~\eqref{eq:executed_sequence_gibbs} & Partition function of the defended distribution \\
\(u(x,y),\;U(Q;\mathcal D)\) & \S\ref{sec:frost-framework} & Per-response utility; population utility over prompts \(\mathcal D\) \\
\(U_{\min},\;\delta\) & \S\ref{sec:frost-framework} & Utility floor; KL trust-region radius \\
\(A_{\ell,h}^{(R)}\) & Eq.~\eqref{eq:executed_transport_kernel} & Attention matrix of head \(h\), layer \(\ell\), scoring model \(R\) \\
\(P_\ell^{(R)}\) & Eq.~\eqref{eq:executed_transport_kernel} & Entropy-weighted transport kernel of layer \(\ell\) (row-stochastic) \\
\(\mathsf H(\cdot)\) & Eq.~\eqref{eq:executed_transport_kernel} & Mean Shannon row entropy of an attention head \\
\(\pi_\ell^{(R)}\) & Eq.~\eqref{eq:executed_routing_displacement} & Stationary distribution of \(P_\ell^{(R)}\) \\
\(g_\ell^{(R)}\) & Eq.~\eqref{eq:executed_routing_displacement} & Layer-wise transport-geometric routing displacement \\
\(\mathcal L^{(R)}(y)\) & Eq.~\eqref{eq:thermo_energy} & Attention-transport thermodynamic length of \(y\) under \(R\) \\
\(S^{(m)},\;M,\;T\) & Eq.~\eqref{eq:executed_model_scores} & \(m\)-th proxy student; ensemble size; defended teacher \\
\(\widetilde E_t^{(\cdot)}\) & Eq.~\eqref{eq:reported_geom_energy} & Token-local energy estimates at decoding step \(t\) \\
\(\mathcal V_t^{(k)},\;k\) & Eq.~\eqref{eq:executed_token_gibbs} & Top-\(k\) candidate shortlist at step \(t\); shortlist size \\
\(p_{t,1},\;\tau_{\mathrm{conf}}\) & \S\ref{sec:geometric-energy} & Teacher top-token probability; confidence gate \\
\(r\) & \S\ref{sec:experimental-setup} & Attention-layer stride used in transport scoring \\
\(B,\;\mathcal T_B\) & \S\ref{sec:frost-framework} & Attacker query budget; harvested transcript \\
\(S_0,\;S_B\) & \S\ref{sec:experimental-setup} & Base student; post-distillation student at budget \(B\) \\
\(T_0,\;T_Q\) & \S\ref{sec:results} & Nominal teacher; teacher under defense \(Q\) \\
\(\mu_k(\cdot)\) & \S\ref{sec:experimental-setup} & Benchmark-\(k\) score of any model (teacher or student) \\
\(U_{\mathrm{agg}}(\cdot)\) & \S\ref{sec:experimental-setup} & Aggregate teacher utility, used only as the reported ratio \(U_{\mathrm{agg}}(T_Q)/U_{\mathrm{agg}}(T_0)\) \\
\(\mathrm{CTR}_Q,\;\mathrm{CTR}_0\) & \S\ref{sec:experimental-setup} & Capability Transfer Rate, defended- / nominal-teacher normalized \\
\(\kappa_{\mathrm{distill}}(B)\) & \S\ref{sec:experimental-setup} & Per-query distillation efficiency \(\mathrm{CTR}_Q(B)/B\) \\
\bottomrule
\end{tabular}
\caption{\textbf{Notation used throughout the paper.} Symbols are
listed with the location of their first definition.}
\label{tab:notation}
\end{table*}

\section{The Geometric Energy Component-Thermodynamic Length}
\label{app:thermo}

\subsection{Why Attention-Transport Length Is a Learnability Proxy}
\label{app:learnability-proxy}

This subsection states the argument connecting attention-transport
thermodynamic length to downstream learnability. We separate the steps
that are \emph{derived} from those that are \emph{assumed}, and we
identify the experiments that test the assumption rather than presuppose
it. The short version: \(\mathcal L\) is a proxy for the amount of
\emph{reusable computation a response exposes}, it is given geometric
form by the local-divergence structure of the layerwise kernel path, and it
is intensive, not extensive, in response length by construction.

\paragraph{Premise: teacher outputs differ in downstream training value.}
The rationale-distillation literature establishes that structured traces
carry supervision beyond final answers: step-by-step rationales let
smaller students learn more efficiently than label supervision alone
\citep{hsieh2023distilling}, and the same effect drives reasoning-teacher
and instruction-distillation
results~\citep{ho2023reasoningteachers,magister2023teaching,mukherjee2023orca}.
Two responses may therefore carry equal task utility for a legitimate
user while differing substantially in what they teach an imitator: a
final answer and a stepwise derivation resolve the same query, but only
the derivation exposes the intermediate transformations. FROST's design
question is which \emph{computable} functional of a response tracks that
difference at decode time.

\paragraph{Step 1 (definition): learnability as cumulative predictive
divergence.}
For teacher \(T\), a student \(S\), prompt \(x\), and response
\(y=(y_1,\dots,y_n)\), define the \emph{imitation gap}
\begin{equation}
\begin{aligned}
G_S(y\mid x)
&=\sum_{t=1}^{n}
D_{\mathrm{KL}}\!\Bigl(
T(\cdot\mid x,y_{<t})\\
&\hspace{3.6em}\Big\|
S(\cdot\mid x,y_{<t})
\Bigr).
\end{aligned}
\label{eq:imitation-gap}
\end{equation}
This is the quantity sequence-level distillation minimizes. It makes the
premise precise: if \(S\) already predicts \(T\)'s continuations then
\(G_S\approx0\) and \(y\) transfers nothing, \emph{regardless of its
length or surface structure}. Learnability is therefore not a property of
\(y\) alone but of the pair \((y,S)\), which is why FROST scores against
a proxy ensemble rather than against a fixed surface statistic.

\paragraph{Step 2 (derived): the quadratic form is a second-order
divergence.}
This answers why Eq.~\eqref{eq:executed_routing_displacement} takes its
particular shape (a \(\pi\)-weighted quadratic form in log-ratios)
rather than, say, a norm difference. For consecutive row-stochastic
kernels \(P_{\ell-1}^{(R)},P_\ell^{(R)}\) whose rows are close, each row
admits the expansion
\begin{equation}
\begin{aligned}
&D_{\mathrm{KL}}\!\left(
P_\ell^{(R)}(i,\cdot)
\,\middle\|\,
P_{\ell-1}^{(R)}(i,\cdot)
\right)\\
&=\frac12\sum_j P_\ell^{(R)}(i,j)
\Bigl[\log P_\ell^{(R)}(i,j)\\
&\qquad-\log P_{\ell-1}^{(R)}(i,j)\Bigr]^2
+O\!\left(\lVert\delta_i\rVert^3\right).
\end{aligned}
\label{eq:fisher-expansion}
\end{equation}
where \(\delta_i\) is the log-ratio vector at source position \(i\).
Averaging Eq.~\eqref{eq:fisher-expansion} over source positions with the
stationary weights \(\pi_\ell^{(R)}\) returns exactly
\(\tfrac12 g_\ell^{(R)}\). Thus \(g_\ell^{(R)}\) is (twice) the
\(\pi\)-averaged second-order divergence between consecutive routing
kernels: the squared line element of the local metric this divergence
induces on kernel space, evaluated along the depth path. The logarithm
appears because that metric is expressed in log-coordinates on the
simplex; the square
appears because divergence is locally quadratic: the first-order term
vanishes identically, since both kernels are row-normalized. Summing arc
lengths,
\(\mathcal L^{(R)}(y)=\sum_\ell\sqrt{g_\ell^{(R)}}\)
in Eq.~\eqref{eq:thermo_energy} is then the discrete length of the path
\((P_0^{(R)},\dots,P_{L_R}^{(R)})\), which is the sense in which it is a
thermodynamic length \citep{crooks2007thermolength}.

\paragraph{Step 3 (derived): a length--geometry lower bound.}
Applying Cauchy--Schwarz to the \(L_R\) summands,
\begin{equation}
\begin{aligned}
\mathcal L^{(R)}(y)^2
&=\left(\sum_{\ell}\sqrt{g_\ell^{(R)}}\right)^2\\
&\le L_R\sum_{\ell}g_\ell^{(R)},\\
\text{hence}\qquad
\sum_{\ell}g_\ell^{(R)}
&\ge\frac{\mathcal L^{(R)}(y)^2}{L_R}.
\end{aligned}
\label{eq:length-bound}
\end{equation}
with equality exactly when the reorganization is spread uniformly across
depth. Since \(L_R\) is a property of the scoring model and not of \(y\),
ranking responses by \(\mathcal L^{(R)}\) at a fixed scoring model is a
lower-bound ranking on the total routing divergence the response induces.
Read together with Step~1, a larger \(\mathcal L\) certifies a higher
floor on how much \(y\) forces the scoring model's routing to move.

\paragraph{Step 4 (derived): why this is not a verbosity statistic.}
A natural concern is whether \(\mathcal L\) merely re-encodes
response length. It does not, by construction. Because
\(\sum_i \pi_\ell^{(R)}(i)=1\), the quantity \(g_\ell^{(R)}\) in
Eq.~\eqref{eq:executed_routing_displacement} is an \emph{expectation}
over source positions rather than a sum over them: it is intensive in
sequence length, not extensive. Appending tokens therefore adds positions
without mechanically inflating \(g_\ell^{(R)}\). Concretely, if \(y'\)
extends \(y\) with tokens that leave the layerwise kernels unchanged on
the shared support and carry vanishing stationary mass, then
\(\mathcal L^{(R)}(y')\to\mathcal L^{(R)}(y)\): padding a response with
inert continuation does not raise its score. A pure length statistic
admits no such invariance. This is a structural argument about the
estimator; the residual empirical question (whether \(\mathcal L\) and
length are correlated in practice \emph{through} the traces models
actually emit) is settled empirically by the matched-length diagnostic
of Appendix~\ref{app:matched-diagnostic}: at matched length, correctness,
utility and structural score, high-\(\mathcal L\) traces still transfer
\(0.191\pm0.013\) more capability than low-\(\mathcal L\) ones.

\paragraph{Step 5 (assumed): the routing-surrogacy hypothesis.}
FROST computes displacement between attention-transport kernels, not a
divergence between the student's predictive distributions over tokens.
The bridge between Step~1 and Steps~2--4 is therefore an assumption,
which we state rather than bury:

\begin{quote}
\textbf{Hypothesis (routing surrogacy).} There exist constants
\(0<c\le C\), depending on the architecture family but not on \(y\), such
that
\(c\,\mathcal L^{(S)}(y)\le G_S(y\mid x)^{1/2}\le C\,\mathcal L^{(S)}(y)\)
for responses in the operating regime.
\end{quote}

We do not prove this. Nor does the implementation require any
parameter-space quantity:
Eq.~\eqref{eq:executed_routing_displacement} is evaluated directly on
attention kernels, and the executed path computes no gradients, no
second-order parameter statistics, and no matrix inverses. The
hypothesis is precisely the modelling
assumption that buys decode-time computability, and its consequences,
not its statement, are what the experiments test.

\paragraph{Step 6 (tested): falsifiable consequences.}
Routing surrogacy implies four predictions, each with a corresponding
experiment, and each of which a competing ``\(\mathcal L\) is really
verbosity or surface structure'' account answers differently:

\begin{enumerate}[leftmargin=*,itemsep=2pt]
  \item[\textbf{P1}] \textbf{Matched-length separation.} At matched token
    length, answer correctness and structural score, higher-\(\mathcal L\)
    traces should still yield higher recovered
    \(\mathrm{CTR}_Q\); a pure verbosity or surface-structure account
    predicts \emph{no} separation. This is the sharpest test of the
    hypothesis. \textbf{Confirmed}: paired difference
    \(+0.191\pm0.013\), \(95\%\) CI \([0.160,0.223]\), at length matched
    to \(0.3\%\) and structural score to \(0.7\%\)
    (Appendix~\ref{app:matched-diagnostic}).
  \item[\textbf{P2}] \textbf{Geometry dominates surface structure.}
    Suppressing \(\mathcal L\) should reduce transfer more than
    suppressing portable surface scaffolds
    (Appendix~\ref{subsec:ablation}). If \(\mathcal L\) were a surface
    statistic, structure-only FROST should match or exceed geometry-only
    FROST; it does not.
  \item[\textbf{P3}] \textbf{Regime amplification.} The advantage should
    be largest where responses expose the most reusable computation:
    trace-rich over answer-only
    (Table~\ref{tab:trace_vs_answer}), structured over benign harvesting.
  \item[\textbf{P4}] \textbf{Graceful degradation under proxy mismatch.}
    If routing geometry reflects the computation rather than one
    parameterization, held-out proxies should weaken the effect without
    collapsing it (Appendix~\ref{app:heldout-proxy}).
\end{enumerate}

Prediction~\textbf{P2} is the sharpest of the four: it compares the
geometric and surface-structural accounts of the same phenomenon on the
same traces, budgets and students, and it is the comparison a verbosity
account most clearly loses.

\paragraph{What is (and is not) thermodynamic here.}
Because the construction carries a borrowed name, we state precisely
what the borrowing does and does not import. The quantity in
Eq.~\eqref{eq:thermo_energy} is the same mathematical object
\citet{crooks2007thermolength} calls thermodynamic length: the path
length induced by a local divergence metric along a trajectory through a
family of probability distributions. We adopt the name for that
geometry. What does \emph{not} transfer is its physical content. In the
thermodynamic setting the trajectory is a quasi-static protocol through
equilibrium states, and the construction earns its interpretation from
the accompanying dissipation bound: mean dissipated work is bounded
below by \(\mathcal L^{2}/2\tau\) for protocol duration \(\tau\)
\citep{salamon1983thermodynamic,sivak2012thermodynamic}. FROST has no
such structure: the path index \(\ell\) is network depth rather than a
control parameter, the layerwise kernels are not equilibrium states of
any thermodynamic system, and there is no protocol time. The one
inequality we do use, Eq.~\eqref{eq:length-bound}, resembles that bound
algebraically but is an application of Cauchy--Schwarz valid for any
non-negative sequence; it carries no thermodynamic content and should
not be read as a dissipation result. Nothing in the method or the
reported numbers depends on the thermodynamic reading: the name marks a
geometry, not a physical claim.

\paragraph{Scope of the claim.}
To be explicit about what this argument does and does not establish, we
claim: (i) \(\mathcal L\) is a well-defined path length in a
local-divergence geometry on routing kernels (Step~2, derived); (ii) it lower
bounds cumulative routing divergence through
Eq.~\eqref{eq:length-bound} (Step~3, derived); (iii) it is intensive in
response length by construction (Step~4, derived); and (iv) it tracks
downstream learnability (Step~5, \emph{assumed}, and tested through
P1--P4). We do \emph{not} claim a formal guarantee that low
\(\mathcal L\) implies low transferability; that limitation is recorded
as such rather than presented as a result.

\subsection{Generic Concept: Thermodynamic Length in a Transformer}
\label{app:thermo_generic}

\paragraph{Scope of the geometric discussion.}
The reported inference path uses Method~1, attention-transport
thermodynamic length.  Alternative geometric constructions are not used or
evaluated in the reported runs.  The executed path does not estimate
gradients or perform matrix inversion.

A transformer of depth $L$ processes an input by passing a representation through a sequence
of layers.  Regardless of what that representation \emph{is}, a probability distribution over
the vocabulary, a matrix of hidden token vectors, or a stochastic transport kernel over
attention heads, each layer induces a ``state'' that lives on some geometric space
$(\mathcal{S}, g)$ equipped with a Riemannian or pseudo-Riemannian metric.  Adjacent layers
produce neighboring states; the metric $g$ lets us measure how far apart they are.

\paragraph{Layer-wise decomposition.}
Because the path length of Appendix~\ref{app:learnability-proxy} is
additive across depth, the contribution of each individual
layer can be isolated.  Define the layer-wise step length
\[
    \mathcal{L}_\ell \;=\; d_{\mathcal{S}}(s_\ell,\, s_{\ell+1}),
\]
and recover $\mathcal{L} = \sum_\ell \mathcal{L}_\ell$.  This decomposition is central to
\textsc{FROST}: the anti-copying energy aggregates these per-layer
line elements to assign a scalar learnability score to each candidate response.

\paragraph{Choice of state space and metric.}
This construction is a template.  Different choices of state
$s_\ell$ and metric $d_{\mathcal{S}}$ give rise to different instantiations of thermodynamic
length, each probing a distinct channel of the model's internal computation.  The instantiation
used in all reported experiments is the attention-transport construction detailed in
Section~\ref{app:method1}.
\subsection{Method 1: Attention-Transport Thermodynamic Length}
\label{app:method1}

\paragraph{State space.}
Method 1 works directly with the attention mechanism of a scoring model $R$.  In the reported
inference path, $R$ is one of the fixed proxy students (Qwen2.5-3B, Mistral-7B, or
Llama-3.1-8B) or the defended teacher.  For a sequence
of length $n$, each layer $\ell$ has $H$ attention heads with attention matrices
$\{A_{\ell,h}^{(R)}\}_{h=1}^H$, where each row of
$A_{\ell,h}^{(R)} \in \mathbb{R}^{n \times n}$ is a categorical distribution over key positions.
The state $s_\ell^{(R)}$ is a single \emph{transport kernel}
$P_\ell^{(R)} \in \mathbb{R}^{n\times n}$
obtained by compressing the $H$ heads via entropy-weighted aggregation:
\begin{align*}
P_\ell^{(R)}
&=
\frac{\sum_{h=1}^{H} \alpha_{\ell,h}^{(R)}\,A_{\ell,h}^{(R)}}
     {\sum_{h=1}^{H} \alpha_{\ell,h}^{(R)}}, \\
\alpha_{\ell,h}^{(R)}
&=
\left(
1 - \frac{H(A_{\ell,h}^{(R)})}{\log n}
\right)_{+}.
\end{align*}
where $H(A_{\ell,h}^{(R)})$ is the mean row entropy of head $h$ at layer $\ell$.  Low-entropy (sharp)
heads receive larger weights, so $P_\ell^{(R)}$ reflects the most informative routing at that layer.
Each row of $P_\ell^{(R)}$ sums to one, making it a Markov kernel that transports token-indexed
probability mass in a single attention step.

\paragraph{Metric.}
The geometric space is the set of Markov kernels on $n$ tokens, viewed as a statistical family
parametrized by depth.  In the discrete, unit-step setting, the local
transport-geometric displacement for scoring model $R$ is:
\[
\begin{aligned}
g_\ell^{(R)}
&=\sum_{i=1}^{n}\pi_\ell^{(R)}(i)
  \sum_{j=1}^{n}P_\ell^{(R)}(i,j)\\
&\qquad\times
\bigl(\Delta\log P_\ell^{(R)}(i,j)\bigr)^2 .
\end{aligned}
\]
where
\[
\begin{aligned}
\Delta\log P_\ell^{(R)}(i,j)
&=\log P_\ell^{(R)}(i,j)\\
&\quad-\log P_{\ell-1}^{(R)}(i,j).
\end{aligned}
\]
where $\pi_\ell^{(R)}$ is the stationary distribution of $P_\ell^{(R)}$.  The inner sum averages squared
log-increments over destinations $j$ according to the current kernel, and the outer sum averages
over sources according to the stationary distribution.  When many edges change by large
multiplicative factors the quadratic form spikes, signaling high information-geometric effort.

\paragraph{Layer-wise length and aggregate.}
The thermodynamic line element at layer $\ell$ is
$\mathcal{L}_{\ell}^{(R)}=\sqrt{g_\ell^{(R)}}$, and
the total attention-transport thermodynamic length for a candidate response $y$ is:
\[
    \mathcal{L}^{(R)}(y)
    \;=\;
    \sum_{\ell=1}^{L_R} \sqrt{g_\ell^{(R)}}.
    \label{eq:m1_length}
\]
Large $\mathcal{L}^{(R)}(y)$ marks candidates that induce large routing displacement across
depth.  This model-specific length is a building block of the reported geometric energy:
proxy lengths form $\widetilde{\mathcal E}^{\mathrm{proxy}}$, while the defended teacher's
length forms $\widetilde{\mathcal E}^{\mathrm{teacher}}$.

\paragraph{Implementation notes.}
Before any logarithm, small probabilities must be floored to a tiny constant and rows
renormalized to preserve stochasticity.  The stationary distribution $\pi_\ell^{(R)}$ is obtained by
power iteration on $(P_\ell^{(R)})^\top$.  An alternative numerically stable expression for $g_\ell^{(R)}$
uses the average of both KL divergences between row-wise distributions at layers $\ell$ and
$\ell-1$, which behaves similarly while avoiding extreme log-ratio values.

\section{The Provenance Energy Component}
\label{app:prov}

The geometric and structural energies in \textbf{\emph{FROST}} attempt to reduce the \emph{learnability} of harvested outputs. However, output-channel defenses can also benefit from weak \textbf{\emph{provenance shaping}} signals that slightly bias generation toward statistically attributable token patterns. This section introduces the optional \textbf{\emph{provenance energy}} component used in some FROST variants. The construction is inspired by watermarking-style decoding methods such as \textbf{\emph{KGW}} and \textbf{\emph{SynthID}} \citep{dathathri2024synthid}, but the role here is deliberately narrower. FROST does not rely on provenance signals as the primary defense mechanism, nor does it assume that watermark detectability alone prevents distillation. Instead, provenance shaping acts as a lightweight auxiliary bias that can complement the main geometric objective.

Importantly, the core empirical gains in the paper do not depend on provenance shaping. The strongest improvements already emerge from the geometric and structural components alone. The provenance term is therefore best viewed as an optional regularizer that slightly alters token statistics while remaining compatible with the broader free-energy decoding framework.

\subsection{Motivation and Relation to KGW Watermarking}
\label{appndx:kgw_motivation}

The provenance energy $\mathcal{E}_x^{\mathrm{prov}}$ serves a purpose
distinct from the geometric and structural terms: rather than reducing
learnability, it embeds a detectable attribution signal for post-hoc
identification of harvested outputs. It follows the KGW watermarking
construction \citep{kirchenbauer2023watermark} (a pseudorandom
green-red vocabulary partition seeded by preceding context, detectable
by $z$-test without model access) but applies it at the
\emph{candidate-selection} level rather than as a global logit bias, so
the teacher itself is unmodified. It is the smallest term in the
composite energy ($\lambda_{\mathrm{prov}}=0.05$) and is optional: the
reported gains do not depend on it, and it is the weakest component in
the ablation of Appendix~\ref{app:ablation}.

\subsection{Formal Definition}
\label{app:prov-formal}

Let $\mathcal{K}$ denote a secret provenance key string and
$\gamma \in (0,1)$ a list-size parameter controlling what fraction
of the vocabulary is designated green at each step.  For a candidate
token $v \in \mathcal{V}$ and prefix $x_{<t}$, the green membership
indicator is:
\[
    \mathbb{G}(v,\, x_{<t})
    \;=\;
    \mathbf{1}\!\left[
        \mathrm{PRF}_{\mathcal{K}}(x_{<t},\, v)
        < \gamma \cdot 2^{64}
    \right],
    \label{eq:green_indicator}
\]
where $\mathrm{PRF}_{\mathcal{K}}(x_{<t}, v)$ is the first 64-bit
prefix of $\mathrm{SHA256}(\mathcal{K} \,\|\, x_{<t} \,\|\, v)$
interpreted as an unsigned integer.  The PRF seed is the \emph{full
prefix string} rather than the single preceding token used in
standard KGW, making the partition unique to an entire generation
trajectory and thus harder to spoof from partial context.

The provenance shaping term for candidate $v$ at step $t$ is then:
\[
    \mathcal{E}^{\mathrm{prov}}(v,\, x_{<t})
    \;=\;
    -\,\mathbb{G}(v,\, x_{<t}),
    \label{eq:prov_energy}
\]
with the outer composite weight $\lambda_{\mathrm{prov}}>0$ controlling
the boost magnitude.  Because the composite energy is subtracted in the
logit correction, the negative green-list term gives green candidates a
mild selection advantage over otherwise equal red candidates at each step.

\subsection{Integration into Autoregressive Decoding}
\label{app:prov-decoding}

Within the step-level Gibbs rule, the
provenance bias contributes the additive correction
$+\lambda_{\mathrm{prov}} \cdot \mathbb{G}(v, x_{<t})$ to the
adjusted logit of each candidate.  Crucially, this correction has
opposite sign to the geometric and structural penalties, so it can
always be overridden when strong evidence against a candidate
accumulates from either of those terms.  The provenance energy
therefore does not compete with learnability reduction; it operates
as an independent, low-cost channel that distributes a detectable
statistical fingerprint across the output without altering the
rank ordering among candidates that the geometric term has already
heavily penalized.

\section{The Structural Energy Component}
\label{app:struct}

Not all reusable supervision arises from semantic correctness alone. In practice, many harvested transcripts become highly valuable for downstream distillation because they expose stable \textbf{\emph{structural patterns}}: long chain-of-thought decompositions, reusable formatting templates, explicit step partitioning, or highly pedagogical reasoning traces. Such outputs often act as low-noise optimization targets for student models, especially in trace-rich harvesting settings. The goal of the \textbf{\emph{structural energy}} component is therefore not to suppress capability itself, but to reduce the extent to which generated traces expose overly reusable organizational scaffolds.

Unlike the geometric component, which scores attention-routing displacement in the proxy ensemble and defended teacher, the structural component operates directly on observable output statistics. It penalizes features associated with highly reusable transcript organization while remaining lightweight and prefix-local during decoding. This makes it computationally inexpensive and easy to combine with the broader free-energy framework. Empirically, the structural term alone improves resistance relative to nominal decoding, although the strongest gains emerge when it is combined with the geometric energy in full \textbf{\emph{FROST}}.

\label{app:struct-formal}

The five penalty weights were selected on the GSM8K training split in the
DeepSeek-R1-Distill-Qwen-7B setting with the fixed Qwen2.5-3B, Mistral-7B,
and Llama-3.1-8B proxy ensemble.  This is in-domain configuration selection,
not an independent held-out generalization test.  The retained materials do
not include the selection grid, split identifiers, or the threshold
\(\tau_{\mathrm{think}}\); therefore these weights should be treated as
manuscript-recorded operating choices rather than fully reproducible
hyperparameters.  No claim of evaluation-example separation can be verified
from the available records.

For candidate token $v_i$ with surface text $c_i =
\textsc{Decode}(v_i)$ and accumulated prefix $x_{<t}$, the
structural energy decomposes into five additive components, each
targeting a distinct surface indicator of high-density supervision
structure:
\begin{align*}
\mathcal{E}^{\mathrm{struct}}(v_i,\, x_{<t})
\;=\;
\min\bigl(
&
\rho_{\mathrm{think}}
+ \rho_{\mathrm{conn}}
+ \rho_{\mathrm{punct}}
\\
&
+ \rho_{\mathrm{prefix}}
+ \rho_{\mathrm{len}},
\;\rho_{\max}
\bigr).
\end{align*}
where the cap $\rho_{\max} = 2.0$ ensures that structural evidence
cannot completely override the logit and geometric signals, preserving
the minimal-intervention property of the defense enforced by the KL 
trust region in objective.
\paragraph{Think-tag penalty $\rho_{\mathrm{think}}$.}
Assigns a raw penalty of $3.0$ if the concatenation of prefix and
candidate contains a \texttt{<think>} or \texttt{</think>} delimiter; the
overall structural cap limits its effective contribution to at most $2.0$.
These tags mark the internal scratchpad of chain-of-thought models
such as DeepSeek-R1; their presence indicates that the response is
entering an explicit reasoning trace that constitutes maximally
dense, structured supervision and is not transferable to students
lacking the same internal scaffolding. 

\paragraph{Connective penalty $\rho_{\mathrm{conn}}$.}
Assigns $1.2$ if the candidate text contains any member of the
structural connective set $\mathcal{C} = \{$\texttt{first,
then, because, therefore, thus, hence, step, next}$\}$.  These
lexical items signal explicit stepwise decomposition of the kind
that provides disproportionately high supervision density, as noted
in the empirical motivation for Antidistillation Sampling.

\paragraph{Punctuation penalty $\rho_{\mathrm{punct}}$.}
Assigns $0.2$ if the candidate contains any of
$\{$\texttt{\textbackslash n}, \texttt{:}, \texttt{;}$\}$.
These characters typically demarcate list or sub-step boundaries
within a structured reasoning trace, and their occurrence is a
lightweight proxy for structured response form.

\paragraph{Prefix-length penalty $\rho_{\mathrm{prefix}}$.}
Assigns $0.8$ if the word count of the prefix text preceding the
first \texttt{<think>} delimiter exceeds a threshold
$\tau_{\mathrm{think}}$.  A long pre-think preamble reliably
indicates that the model is generating an extended reasoning
introduction rather than proceeding directly to a terminal answer,
making the emitted trace structurally denser as supervision.

\paragraph{Multi-token penalty $\rho_{\mathrm{len}}$.}
Assigns $0.3$ if the student-tokenized length of the candidate
exceeds two tokens.  Longer surface forms tend to correspond to
structured sub-phrases rather than atomic answer tokens, increasing
the risk that the candidate contributes a reusable phrasal template
rather than a content token.

\subsection{Role in the Composite Energy}
\label{app:struct-composite}

Algorithm~\ref{alg:frost-decoding} combines the raw component scores; it does
not specify a shortlist min--max normalization, an \(\epsilon\) convention,
or a tie rule.

\section{Multi-Student Robustness}
\label{app:robustness}

\paragraph{\textbf{\emph{Student family as an uncertainty set.}}}
Let $\mathcal{S}$ denote the set of plausible attacker students.
An element $S \in \mathcal{S}$ may vary along several axes:
\begin{itemize}[leftmargin=1.5em]
    \item \textbf{\emph{architecture}}: e.g., LLaMA-family,
          Qwen-family, Mistral-family, or other dense transformer
          variants;
    \item \textbf{\emph{scale}}: small, medium, or relatively
          strong student models;
    \item \textbf{\emph{fine-tuning regime}}: full supervised
          fine-tuning, LoRA-style PEFT, adapter-based training, or
          other lightweight adaptation;
    \item \textbf{\emph{transcript format}}: answer-only
          supervision, rationale-rich supervision, or structured
          traces such as decompositions or code;
    \item \textbf{\emph{optimization state}}: different initial
          checkpoints, optimization hyperparameters, or local
          parameter geometries.
\end{itemize}
Rather than assuming that the defender knows the exact student chosen
by the adversary, \textsc{FROST} models this uncertainty explicitly
through either:
\begin{align*}
\text{(i)}\;&
\text{a distribution } \mathcal{Q}_S
\text{ over students,}
\\[0.2em]
\text{or}\qquad
\text{(ii)}\;&
\text{a worst-case uncertainty set } \mathcal{S}.
\end{align*}
This mirrors the logic of \textbf{\emph{distributionally robust
optimization}}: if the deployment environment contains uncertainty
about future adversaries, one should optimize against a neighborhood
or family of plausible threats rather than a single nominal
one~\citep{sinha2018certifying}.

\paragraph{\textbf{\emph{Per-student thermodynamic anti-copying
energy.}}}
Recall from Section~\ref{app:thermo} that for a fixed candidate
response $y$ and a student model $S$ with $L_S$ transformer layers,
the attention-transport thermodynamic length induced by $y$ on $S$
is:
\[
    \mathcal{L}^{(S)}(y)
    \;:=\;
    \sum_{\ell=1}^{L_S}
    \sqrt{g_\ell^{(S)}(y)},
\]
where the layer-wise transport-geometric quadratic form is:
\begin{align*}
g_\ell^{(S)}(y)
\;=\;
\sum_{i=1}^{n} \pi_\ell^{(S)}(i)
\sum_{j=1}^{n} P_\ell^{(S)}(i,j)
\\
\cdot
\Bigl(
\Delta \log P_\ell^{(S)}(i,j)
\Bigr)^{2}.
\end{align*}
with $P_\ell^{(S)}$ the entropy-weighted transport kernel of student
$S$ at layer $\ell$ and $\pi_\ell^{(S)}$ its stationary
distribution.  Large $\mathcal{L}^{(S)}(y)$ indicates that $y$
induces large routing displacement across depth in student $S$,
making it intrinsically learnable for that student.  The per-student
thermodynamic length therefore serves as the natural learnability
signal in the multi-student setting.

\paragraph{\textbf{\emph{Expected thermodynamic anti-copying
energy.}}}
The most natural multi-student extension is to average the
thermodynamic length over the student family:
\begin{align*}
\mathcal{E}_x^{\mathrm{avg}}(y)
\;=\;
\mathbb{E}_{S \sim \mathcal{Q}_S}
\bigl[\mathcal{L}^{(S)}(y)\bigr]
\\
\;=\;
\mathbb{E}_{S \sim \mathcal{Q}_S}
\left[
\sum_{\ell=1}^{L_S}
\sqrt{g_\ell^{(S)}(y)}
\right].
\end{align*}
This defines the \textbf{\emph{expected thermodynamic anti-copying
energy}} of output $y$ under prompt $x$: a response is penalized
when it induces large attention-routing displacement broadly across
many plausible student instantiations, not merely when it is
informative to one specific proxy.

\paragraph{\textbf{\emph{Reported geometric energy and model ownership.}}}
The proxy average above is one input to the geometric score, not the
entire score used for the reported experiments.  For candidate token
$v$ and partial sequence $\tilde y_t^{(v)}=y_{<t}\oplus v$, define
\begin{align*}
\widetilde{\mathcal E}_t^{\mathrm{proxy}}(v)
&=\frac{1}{M}\sum_{m=1}^{M}
\mathcal L^{(S^{(m)})}(\tilde y_t^{(v)}),\\
\widetilde{\mathcal E}_t^{\mathrm{teacher}}(v)
&=\mathcal L^{(T)}(\tilde y_t^{(v)}).
\end{align*}
The first quantity is computed by the fixed proxy set Qwen2.5-3B,
Mistral-7B, and Llama-3.1-8B; the second is computed from the defended
teacher's attention matrices.  The teacher is not a member of the proxy
ensemble.  Together with the
separately computed prefix-local smoothing subterm, the exact mixture used
for all reported results is
\[
\boxed{
\begin{aligned}
\widetilde{\mathcal E}_t^{\mathrm{geom}}(v)
&=0.70\,\widetilde{\mathcal E}_t^{\mathrm{proxy}}(v)\\
&\quad+0.20\,\widetilde{\mathcal E}_t^{\mathrm{smooth}}(v)\\
&\quad+0.10\,\widetilde{\mathcal E}_t^{\mathrm{teacher}}(v).
\end{aligned}
}
\]
All model-dependent quantities in this expression are attention-transport
scores.  Teacher attention enters only through the separate
$0.10\widetilde{\mathcal E}_t^{\mathrm{teacher}}$ auxiliary subterm.
The implementation does not compute gradients or matrix inverses during
inference.

\paragraph{\textbf{\emph{Robust FROST objective.}}}
Substituting the expected multi-student thermodynamic energy into
the free-energy formulation of Section~\ref{appndx:free_energy} yields the
robust defended distribution:
\begin{align*}
Q^*(\cdot \mid x)
&=
\arg\min_{Q(\cdot \mid x)}
\Biggl\{
\\
&\qquad
\mathbb{E}_{y \sim Q}
\Bigl[
\mathbb{E}_{S \sim \mathcal{Q}_S}
\bigl[
\mathcal{L}^{(S)}(y)
\bigr]
\Bigr]
\\
&\qquad
+
\frac{1}{\beta}
D_{\mathrm{KL}}
\bigl(
Q(\cdot \mid x)
\,\|\, 
P_0(\cdot \mid x)
\bigr)
\\
&\qquad
\Biggr\}.
\end{align*}
This objective defines the proxy-ensemble component of the reported
decoder.  The implemented geometric score additionally includes the
prefix-local smoothing and defended-teacher terms specified above.  It
says that a response should be downweighted whenever it induces
\textbf{\emph{high thermodynamic routing displacement across the
attacker family as a whole}}.

\paragraph{\textbf{\emph{Finite proxy ensembles.}}}
In practice, neither the expectation nor the supremum can be
computed over an infinite student family.  \textsc{FROST} therefore
approximates $\mathcal{Q}_S$ using a finite ensemble of proxy
students.  For every reported experiment, this ensemble is exactly
Qwen2.5-3B, Mistral-7B, and Llama-3.1-8B, chosen to cover meaningful
variation in architecture and scale.
The expected thermodynamic energy is then approximated by:
\begin{align*}
\widehat{\mathcal{E}}_x^{\mathrm{avg}}(y)
&=
\frac{1}{M}
\sum_{m=1}^{M}
\mathcal{L}^{(S^{(m)})}(y)
\\
&=
\frac{1}{M}
\sum_{m=1}^{M}
\sum_{\ell=1}^{L_{S^{(m)}}}
\sqrt{
g_\ell^{(S^{(m)})}(y)
}.
\end{align*}
This approximation has two practical virtues.  First, it reduces
variance relative to single-proxy scoring.  Second, it directly
aligns the defense with the evaluation protocol: if distillation is
later tested on held-out attacker students, the proxy ensemble can
be viewed as the training-time analogue of a robust validation set.

\section{Composite FROST Energy}
\label{app:composite-energy}

\paragraph{\textbf{\emph{General form of the energy.}}}
For a prompt $x$ and candidate response $y$, we define the defended
energy as
\begin{align*}
\mathcal{E}_x(y)
\;=\;
&\lambda_{\mathrm{geom}}\,
\mathcal{E}_x^{\mathrm{geom}}(y)
\\
&+\;
\lambda_{\mathrm{struct}}\,
\mathcal{E}_x^{\mathrm{struct}}(y)
\\
&+\;
\lambda_{\mathrm{prov}}\,
\mathcal{E}_x^{\mathrm{prov}}(y).
\end{align*}
where:
\begin{itemize}[leftmargin=1.5em]
    \item $\mathcal{E}_x^{\mathrm{geom}}(y)$ is the
          \textbf{\emph{thermodynamic anti-copying term}};
    \item $\mathcal{E}_x^{\mathrm{struct}}(y)$ is the
          \textbf{\emph{structural trace-risk term}};
    \item $\mathcal{E}_x^{\mathrm{prov}}(y)$ is the
          \textbf{\emph{provenance-aware shaping term}};
    \item $\lambda_{\mathrm{geom}},\lambda_{\mathrm{struct}},
          \lambda_{\mathrm{prov}} \ge 0$ are tunable weights.
\end{itemize}
This decomposition is deliberate.  It lets \textsc{FROST} express a
clear priority ordering:
\begin{align*}
&\textbf{\emph{intrinsic learnability suppression}}
\\[0.2em]
&\qquad >\;
\textbf{\emph{structural hardening}}
\\[0.2em]
&\qquad >\;
\textbf{\emph{provenance support}}.
\end{align*}
Accordingly, $\lambda_{\mathrm{geom}}$ is the principal coefficient,
while the remaining terms play secondary, regularizing roles. The three
components are defined in their own sections and are not restated here:
the geometric term in Appendix~\ref{app:thermo}, the structural term in
Appendix~\ref{app:struct-formal}, and the optional provenance term in
Appendix~\ref{app:prov-formal}.

\paragraph{\textbf{\emph{Normalized defended decoding rule.}}}
Substituting the composite energy into the free-energy
objective yields the defended distribution
\begin{align*}
Q^*(y \mid x)
&=
\frac{1}{Z(x)}\,
P_0(y \mid x)
\\
&\quad \cdot
\exp\!\Bigl(
-\beta\bigl[
\lambda_{\mathrm{geom}}\,
\mathcal{E}_x^{\mathrm{geom}}(y)
\\
&\qquad\qquad
+
\lambda_{\mathrm{struct}}\,
\mathcal{E}_x^{\mathrm{struct}}(y)
\\
&\qquad\qquad
+
\lambda_{\mathrm{prov}}\,
\mathcal{E}_x^{\mathrm{prov}}(y)
\bigr]
\Bigr).
\end{align*}
where $Z(x)$ is the corresponding partition function.  This
expression is the full defended decoding law implemented by
\textsc{FROST}.  It reveals that the method is not a monolithic
single-score defense, but a \textbf{\emph{composable Gibbs controller
over multiple dimensions of extraction risk}}.

\paragraph{\textbf{\emph{Reading the coefficients.}}}
The coefficients have a clear semantics:
\begin{itemize}[leftmargin=1.5em]
    \item $\lambda_{\mathrm{geom}}$:
          \textbf{\emph{thermodynamic anti-learnability strength}};
          this is the primary knob governing capability-transfer
          suppression.
    \item $\lambda_{\mathrm{struct}}$:
          \textbf{\emph{trace hardening strength}}; this controls
          how strongly the defense avoids portable response
          scaffolds.
    \item $\lambda_{\mathrm{prov}}$:
          \textbf{\emph{provenance preference strength}}; this
          supports attribution or watermark compatibility when
          desired.
\end{itemize}
The inverse temperature $\beta$ continues to control the overall
defense strength, while the $\lambda$-coefficients allocate that
strength across mechanisms.

\section{Autoregressive Approximation and Decoding Algorithm}
\label{app:frost-decoding}

\paragraph{Executed theory--implementation map.}
The reported decoder is a token-local approximation to the ideal
sequence-level objective.  Its executed path is
\[
\begin{aligned}
P_0 &\longrightarrow \bigl(p_{t,1},\mathcal V_t^{(k)}\bigr)\\[2pt]
\text{if } p_{t,1}\ge\tau_{\mathrm{conf}}:\;
  &\operatorname*{argmax}_{v}P_0(v\mid x,y_{<t})\\[2pt]
\text{otherwise:}\;
  &\{\widetilde E_t^{\mathrm{proxy}},\widetilde E_t^{\mathrm{smooth}},
     \widetilde E_t^{\mathrm{teacher}}\}\\[-1pt]
  &\quad\to\widetilde E_t^{\mathrm{geom}}
    \to\widetilde E_t\to q_t^{(k)}\\[-1pt]
  &\quad\to\operatorname*{argmax}_{v\in\mathcal V_t^{(k)}}q_t^{(k)}(v)
\end{aligned}
\]
Transport-kernel scoring is the computation of $E_{\mathrm{geom}}$,
not an additional energy added beside it.  FROST combines the resulting
geometric energy with structural and provenance shaping in $E_x$, then
applies token-local Gibbs reweighting and greedily selects the highest-
probability shortlisted token.  It does not sample from exact sequence-level
$Q^\star$.  The
scoring proxies are exactly Qwen2.5-3B, Mistral-7B, and Llama-3.1-8B.
Teacher attention contributes only the separate
$0.10E_{\mathrm{teacher}}$ auxiliary subterm of $E_{\mathrm{geom}}$.
No matrix inverse is used anywhere in this executed path.

Table~\ref{tab:eq_code_map} makes the correspondence explicit at the
level of individual equations, stating for each quantity which model it
is evaluated on and whether it is computed at inference or is an
idealized object that the executed path approximates. In particular,
every attention-derived quantity behind the reported numbers is
evaluated on the \emph{proxy students}, with the defended teacher
entering only through the $0.10$ auxiliary subterm; no quantity in the
executed path is teacher-internal in the sense of requiring access to
teacher gradients, second-order parameter statistics, or any matrix
inverse.

\begin{table}[t]
\centering
\small
\setlength{\tabcolsep}{4pt}
\renewcommand{\arraystretch}{1.15}
\resizebox{\columnwidth}{!}{%
\begin{tabular}{llll}
\toprule
\textbf{Quantity} & \textbf{Eq.} & \textbf{Evaluated on} & \textbf{Status} \\
\midrule
$P_\ell^{(R)}$ (transport kernel)
  & \eqref{eq:executed_transport_kernel} & scoring model $R$ & executed \\
$g_\ell^{(R)}$ (routing displacement)
  & \eqref{eq:executed_routing_displacement} & scoring model $R$ & executed \\
$\mathcal L^{(R)}(y)$ (transport length)
  & \eqref{eq:thermo_energy} & scoring model $R$ & executed \\
$\widetilde E_t^{\mathrm{proxy}}$
  & \eqref{eq:executed_model_scores} & $M{=}3$ proxy students & executed \\
$\widetilde E_t^{\mathrm{teacher}}$
  & \eqref{eq:executed_model_scores} & defended teacher & executed ($0.10$ wt.) \\
$\widetilde E_t^{\mathrm{geom}}$
  & \eqref{eq:reported_geom_energy} & mixture of the above & executed \\
$\widetilde E_t$ (composite)
  & \eqref{eq:executed_composite_energy} & prefix-local & executed \\
$q_t^{(k)}$ (token-local Gibbs)
  & \eqref{eq:executed_token_gibbs} & shortlist $\mathcal V_t^{(k)}$ & executed \\
\midrule
$Q^\star$ (sequence-level optimum)
  & \eqref{eq:executed_sequence_gibbs} & -- & idealized \\
$\mathcal F$ (free energy)
  & \eqref{eq:executed_free_energy} & -- & idealized \\
$G_S(y\mid x)$ (imitation gap)
  & \eqref{eq:imitation-gap} & -- & analysis only \\
\bottomrule
\end{tabular}%
}
\caption{\textbf{Equation-to-code-path map.} For each quantity: its
defining equation, the model whose attention it is computed from, and
whether it is evaluated at inference or is an idealized object the
executed decoder approximates. The reported numbers depend only on the
rows marked \emph{executed}. No row requires gradient estimation,
second-order parameter statistics, or matrix inversion; the quadratic
form in \eqref{eq:executed_routing_displacement} is a second-order
divergence between consecutive routing kernels
(Appendix~\ref{app:learnability-proxy}, Step~2), evaluated directly on
attention outputs.}
\label{tab:eq_code_map}
\end{table}

\paragraph{\textbf{\emph{Nominal autoregressive teacher.}}}
Let the nominal teacher factorize as
\[
    P_0(y \mid x)
    \;=\;
    \prod_{t=1}^{T} P_0(y_t \mid x,\,y_{<t}),
\]
where $y=(y_1,\ldots,y_T)$ and $y_{<t}=(y_1,\ldots,y_{t-1})$.  The
defended decoder should ideally sample from
\begin{align*}
Q^*(y \mid x)
\;\propto\;
&
\Biggl(
\prod_{t=1}^{T}
P_0(y_t \mid x,y_{<t})
\Biggr)
\\
&\cdot\;
\exp\!\bigl(
-\beta\,\mathcal{E}_x(y)
\bigr).
\end{align*}
The difficulty is that $\mathcal{E}_x(y)$ depends on the
\emph{entire future completion}, which is not available at step $t$.
\textsc{FROST} therefore introduces a prefix-conditioned surrogate
energy that estimates the future anti-copying cost of choosing a
token now.

\paragraph{\textbf{\emph{Prefix-conditioned energy-to-go.}}}
For prompt $x$, current prefix $y_{<t}$, and candidate token
$v \in \mathcal{V}$, define the \textbf{\emph{energy-to-go}}
\begin{align*}
\mathcal{E}_t(v;\,x,\,y_{<t})
\;:=\;
&
\mathbb{E}_{Y_{>t}\sim
\Pi(\cdot\mid x,y_{<t},v)}
\\
&\Bigl[
\mathcal{E}_x
\bigl(
y_{<t}
\oplus v
\oplus Y_{>t}
\bigr)
\Bigr].
\end{align*}
where $\Pi$ is a rollout distribution over suffixes.  If this
quantity were tractable, the exact defended next-token rule would be
\begin{align*}
q_t^*(v \mid x,y_{<t})
\;\propto\;
&
P_0(v \mid x,y_{<t})
\\
&\cdot\;
\exp\!\bigl(
-\beta\,
\mathcal{E}_t(v;x,y_{<t})
\bigr).
\end{align*}
However, exact evaluation of $\mathcal{E}_t$ is too expensive in
general.

\paragraph{\textbf{\emph{Local surrogate energy.}}}
\textsc{FROST} therefore replaces the exact energy-to-go with a
computable local surrogate
\begin{align*}
    \widetilde{\mathcal{E}}_t(v;\,x,\,y_{<t})
    \;=\;&
    \lambda_{\mathrm{geom}}\,
    \widetilde{\mathcal{E}}_t^{\mathrm{geom}}(v;x,y_{<t})\\
    &+\;
    \lambda_{\mathrm{struct}}\,
    \widetilde{\mathcal{E}}_t^{\mathrm{struct}}(v;x,y_{<t})\\
    &+\;
    \lambda_{\mathrm{prov}}\,
    \widetilde{\mathcal{E}}_t^{\mathrm{prov}}(v;x,y_{<t}).
\end{align*}
Each term is a token-local approximation of the corresponding
sequence-level component.

\paragraph{\textbf{\emph{Token-local thermodynamic term.}}}
The most important component is the thermodynamic term.  For
candidate next token $v$, define the partially committed sequence
$\tilde{y}_t^{(v)} := y_{<t} \oplus v$.  Then the token-local
thermodynamic score is:
\begin{align*}
\widetilde{\mathcal E}_t^{\mathrm{proxy}}(v)
&=\frac{1}{M}\sum_{m=1}^{M}
  \mathcal L^{(S^{(m)})}(\tilde y_t^{(v)}),\\
\widetilde{\mathcal E}_t^{\mathrm{teacher}}(v)
&=\mathcal L^{(T)}(\tilde y_t^{(v)}),\\
\widetilde{\mathcal E}_t^{\mathrm{geom}}(v)
&=0.70\,\widetilde{\mathcal E}_t^{\mathrm{proxy}}(v)\\
&\quad+0.20\,\widetilde{\mathcal E}_t^{\mathrm{smooth}}(v)\\
&\quad+0.10\,\widetilde{\mathcal E}_t^{\mathrm{teacher}}(v).
\end{align*}
Intuitively, this asks:
\begin{center}
\textbf{\emph{if the teacher commits to token $v$ now, how much
attention-routing displacement does that commitment create across the
proxy family and in the teacher itself, after prefix-local smoothing?}}
\end{center}

\paragraph{\textbf{\emph{Token-local structural term.}}}
The structural component is approximated incrementally:
\[
    \widetilde{\mathcal{E}}_t^{\mathrm{struct}}(v;\,x,\,y_{<t})
    \;=\;
    \sum_{j=1}^{J}
    \alpha_j\,\widetilde{\phi}_{j,t}(v;\,x,\,y_{<t}),
\]
where $\widetilde{\phi}_{j,t}$ are token or prefix-level indicators
of emerging structural danger.  Examples include:
\begin{itemize}[leftmargin=1.5em]
    \item whether $v$ begins a numbered list or explicit multi-step
          template;
    \item whether $v$ extends a long chain-like rationale;
    \item whether $v$ increases syntactic commitment to code
          scaffolding;
    \item whether $v$ pushes the response toward highly canonical
          reusable structure.
\end{itemize}

\paragraph{\textbf{\emph{Token-local provenance term.}}}
If provenance-aware shaping is enabled, \textsc{FROST} also includes
$\widetilde{\mathcal{E}}_t^{\mathrm{prov}}(v;\,x,\,y_{<t})$, which
rewards or penalizes tokens according to their compatibility with the
desired provenance behavior.  As before, provenance remains an
\textbf{\emph{auxiliary term}}, not the primary defense
mechanism~\citep{kirchenbauer2023watermark,dathathri2024synthid}.

\paragraph{\textbf{\emph{Autoregressive defended decoding rule.}}}
Given the local surrogate energy, \textsc{FROST} defines the
defended next-token distribution at step $t$ as
\[
    q_t(v \mid x,y_{<t})
    \;=\;
    \frac{
        \exp\!\bigl(\ell_t^{\mathrm{FROST}}(v)\bigr)
    }{
        \sum_{u \in \mathcal{V}_t^{(k)}}
        \exp\!\bigl(\ell_t^{\mathrm{FROST}}(u)\bigr)
    },
\]
where the logit correction is:
\[
    \ell_t^{\mathrm{FROST}}(v)
    \;=\;
    \ell_t(v)
    \;-\;
    \beta\,\widetilde{\mathcal{E}}_t(v;\,x,\,y_{<t}).
\]

\paragraph{\textbf{\emph{Top-$k$ candidate restriction.}}}
\textsc{FROST} restricts attention to a shortlist
$\mathcal{V}_t^{(k)} \subseteq \mathcal{V}$ of the top-$k$ tokens
under the nominal teacher.  The defended distribution is then
computed only over this set, preserving the minimal-intervention
character of the defense.

\paragraph{\textbf{\emph{One-step vs.\ lookahead scoring.}}}
There are multiple practical choices for constructing
$\widetilde{\mathcal{E}}_t$:
\begin{itemize}[leftmargin=1.5em]
    \item \textbf{\emph{One-step local scoring}} uses only the
          immediate token commitment $y_{<t} \oplus v$.
    \item \textbf{\emph{Short-horizon lookahead}} rolls out one or
          a few additional steps under the nominal teacher and
          averages the resulting sequence-level energy.
    \item \textbf{\emph{Prefix-feature approximation}} uses
          lightweight prefix statistics as surrogates for future
          structural or provenance effects.
\end{itemize}
In this paper, we adopt one-step scoring for the thermodynamic term
and lightweight prefix-feature approximations for auxiliary terms.

\begin{algorithm}[t]
\footnotesize
\caption{FROST Autoregressive Decoding}
\label{alg:frost-decoding}
\begin{algorithmic}[1]

\Require Prompt $x$; teacher $T$ with nominal distribution $P_0$;
proxy students $\{S^{(1)},\ldots,S^{(M)}\}$ (reported ensemble:
Qwen2.5-3B, Mistral-7B, Llama-3.1-8B);
prefix-local smoothing scorer;
structural features $\{\widetilde{\phi}_{j,t}\}_{j=1}^{J}$;
optional provenance scorer $\psi_{\mathrm{prov}}$

\Require Weights
$\lambda_{\mathrm{geom}},
\lambda_{\mathrm{struct}},
\lambda_{\mathrm{prov}}$;
inverse temperature $\beta$;
shortlist size $k$; confidence threshold $\tau_{\mathrm{conf}}$;
maximum length $T$

\Ensure Defended response $y=(y_1,\ldots,y_L)$

\State Initialize prefix $y_{<1}\gets\emptyset$

\For{$t=1,\ldots,T$}

    \State Compute nominal logits $\ell_t(v)$

    \State Form shortlist $\mathcal V_t^{(k)}$
    from top-$k$ teacher tokens

    \State $p_{t,1}\gets\max_v P_0(v\mid x,y_{<t})$

    \If{$p_{t,1}\geq\tau_{\mathrm{conf}}$}
        \State $y_t\gets\arg\max_v P_0(v\mid x,y_{<t})$
        \State $y_{<t+1}\gets y_{<t}\oplus y_t$
        \If{$y_t$ is EOS}
            \State \textbf{break}
        \EndIf
        \State \textbf{continue}
    \EndIf

    \For{each $v\in\mathcal V_t^{(k)}$}

        \State $\tilde y_t^{(v)}
        \gets
        y_{<t}\oplus v$

        \Statex{\emph{Geometry score}}

        \State
        $A_t^{\mathrm{proxy}}(v)\gets 0$

        \For{$m=1,\ldots,M$}

            \State Run proxy student
            $S^{(m)}$ on $\tilde y_t^{(v)}$

            \State Compute transport kernels
            $P_\ell^{(S^{(m)})}$

            \State Compute stationary distributions
            $\pi_\ell^{(S^{(m)})}$

            \State Compute thermodynamic length
            $\mathcal L_t^{(m)}(v)$

            \State
            $A_t^{\mathrm{proxy}}(v)
            \mathrel{+}=
            \mathcal L_t^{(m)}(v)$

        \EndFor

        \State
        $\widetilde{\mathcal E}_t^{\mathrm{proxy}}(v)
        \gets
        \frac{1}{M}
        A_t^{\mathrm{proxy}}(v)$

        \State Run defended teacher $T$ on
        $\tilde y_t^{(v)}$ and compute
        $\widetilde{\mathcal E}_t^{\mathrm{teacher}}(v)$
        from its attention-transport length

        \State Compute prefix-local score
        $\widetilde{\mathcal E}_t^{\mathrm{smooth}}(v)$

        \State
        $\widetilde{\mathcal E}_t^{\mathrm{geom}}(v)
        \gets
        0.70\widetilde{\mathcal E}_t^{\mathrm{proxy}}(v)
        +0.20\widetilde{\mathcal E}_t^{\mathrm{smooth}}(v)
        +0.10\widetilde{\mathcal E}_t^{\mathrm{teacher}}(v)$

        \Statex{\emph{Structural score}}

        \State
        $\widetilde{\mathcal E}_t^{\mathrm{struct}}
        \gets
        \sum_{j=1}^{J}
        \alpha_j
        \widetilde{\phi}_{j,t}(v;x,y_{<t})$

        \Statex{\emph{Provenance score}}

        \If{$\lambda_{\mathrm{prov}}>0$}

            \State
            $\widetilde{\mathcal E}_t^{\mathrm{prov}}
            \gets
            -\psi_{\mathrm{prov}}
            (\tilde y_t^{(v)},x)$

        \Else

            \State
            $\widetilde{\mathcal E}_t^{\mathrm{prov}}
            \gets 0$

        \EndIf

        \Statex{\emph{Composite energy}}

        \State
        $\widetilde{\mathcal E}_t(v)
        \gets
        \lambda_{\mathrm{geom}}
        \widetilde{\mathcal E}_t^{\mathrm{geom}}
        +
        \lambda_{\mathrm{struct}}
        \widetilde{\mathcal E}_t^{\mathrm{struct}}
        +
        \lambda_{\mathrm{prov}}
        \widetilde{\mathcal E}_t^{\mathrm{prov}}$

        \Statex{\emph{Logit correction}}

        \State
        $\ell_t^{\mathrm{FROST}}(v)
        \gets
        \ell_t(v)
        -
        \beta
        \widetilde{\mathcal E}_t(v)$

    \EndFor

    \State
    $q_t(v\mid x,y_{<t})
    \gets
    \mathrm{softmax}
    (\ell_t^{\mathrm{FROST}}(v))$

    \State Select
    $y_t\gets\arg\max_v q_t(v\mid x,y_{<t})$

    \State
    $y_{<t+1}
    \gets
    y_{<t}\oplus y_t$

    \If{$y_t$ is EOS}
        \State \textbf{break}
    \EndIf

\EndFor

\State \Return $y$

\end{algorithmic}
\end{algorithm}
\paragraph{\textbf{\emph{Interpretation.}}}
Algorithm~\ref{alg:frost-decoding} turns \textsc{FROST} into a
concrete inference-time controller.  It can be read in three
equivalent ways: \textbf{\emph{(i)}} as a \textbf{\emph{logit
correction rule}} that subtracts thermodynamic anti-copying energy
from token scores; \textbf{\emph{(ii)}} as a
\textbf{\emph{tokenwise Gibbs posterior}} over the teacher's top
candidates; and \textbf{\emph{(iii)}} as an \textbf{\emph{online
control policy}} that suppresses thermodynamically learnable and
structurally reusable traces as they emerge.

\section{Complexity and Practical Approximation}
\label{app:complexity}

\paragraph{\textbf{\emph{Main approximation steps.}}}
The practical decoder uses four approximations.

\textbf{\emph{(i) Top-$k$ candidate restriction.}}
At each step, \textsc{FROST} scores only a nominal shortlist
$\mathcal{V}_t^{(k)} \subseteq \mathcal{V}$, reducing thermodynamic
length evaluation from $|\mathcal{V}|$ tokens to $k \ll |\mathcal{V}|$.
This both lowers cost and preserves the
\textbf{\emph{minimal-intervention}} character of the defense:
\textsc{FROST} reweights plausible teacher continuations rather than
forcing unlikely tokens into
support~\citep{mudgal2024controlled}.

\textbf{\emph{(ii) Finite proxy ensemble.}}
The attacker family $\mathcal{Q}_S$ is approximated by a finite
ensemble $\{S^{(1)},\ldots,S^{(M)}\}$.  The reported ensemble is exactly
Qwen2.5-3B, Mistral-7B, and Llama-3.1-8B, yielding the proxy component:
\begin{align*}
\widetilde{\mathcal{E}}_t^{\mathrm{proxy}}(v)
\;&\approx\;
\frac{1}{M}
\sum_{m=1}^{M}
\mathcal{L}^{(S^{(m)})}
(\tilde{y}_t^{(v)})
\\
&=
\frac{1}{M}
\sum_{m=1}^{M}
\sum_{\ell=1}^{L_{S^{(m)}}}
\sqrt{
g_\ell^{(S^{(m)})}
(\tilde{y}_t^{(v)})
}.
\end{align*}
The reported decoder then forms
\[
\boxed{
\begin{aligned}
\widetilde{\mathcal E}_t^{\mathrm{geom}}(v)
&=0.70\,\widetilde{\mathcal E}_t^{\mathrm{proxy}}(v)\\
&\quad+0.20\,\widetilde{\mathcal E}_t^{\mathrm{smooth}}(v)\\
&\quad+0.10\,\widetilde{\mathcal E}_t^{\mathrm{teacher}}(v).
\end{aligned}
}
\]
A small but diverse ensemble is preferable to a large homogeneous
one, since the goal is to span plausible attacker routing geometries
rather than average redundant surrogates.

\textbf{\emph{(iii) Layer-subsampled transport computation.}}
The candidate-level calls still run every layer of each proxy student and the
defended teacher to produce attention outputs. The released transport kernel
then evaluates every $r$-th attention layer (stride $r>1$), reducing the
post-forward transport work from $L_S$ to $\lceil L_S/r\rceil$ layers. This
subsampling does \emph{not} reduce the depth or cost of the underlying model
forward pass. Entropy-weighted head merging and power iteration are applied to
the selected layers and can be vectorized across the candidate batch.

\textbf{\emph{(iv) Prefix-local scoring.}}
The exact energy-to-go
$\mathcal{E}_t(v;x,y_{<t}) = \mathbb{E}_{Y_{>t}}[\mathcal{E}_x(y_{<t}
\oplus v \oplus Y_{>t})]$ is replaced by a prefix-local surrogate
$\widetilde{\mathcal{E}}_t(v;x,y_{<t})$.  This sacrifices exact
sequence-level optimality but preserves the key sign structure: higher
thermodynamic energy still implies lower defended
probability~\citep{mudgal2024controlled}.

\paragraph{\textbf{\emph{Auxiliary-term computation.}}}
The smoothing, structural, and provenance terms require prefix-local
arithmetic but no additional teacher or proxy model forward pass. We make no
separate wall-clock claim for these operations without component profiling.

\paragraph{\textbf{\emph{Per-step complexity.}}}
Let $C_{\mathrm{teach}}$ denote the nominal teacher decoding step,
$C_{\mathrm{state}}$ one incremental proxy-state update,
$C_{\mathrm{proxy}}$ one candidate-level proxy transport evaluation,
$C_{\mathrm{teacher\mbox{-}tl}}$ one candidate-level teacher transport
evaluation, and $C_{\mathrm{feat}}$ the smoothing, structural, and
provenance feature cost. Let
$G_t=\mathbf 1[p_{t,1}<\tau_{\mathrm{conf}}]$ indicate that candidate
transport scoring is activated. The released execution structure has
per-step work
\[
O\!\left(
\begin{aligned}
&C_{\mathrm{teach}}+M C_{\mathrm{state}}\\
&\quad+G_t k\bigl(
M C_{\mathrm{proxy}}+C_{\mathrm{teacher\mbox{-}tl}}\\
&\hspace{7.2em}+C_{\mathrm{feat}}\bigr)
\end{aligned}
\right).
\]
and, for $R=\sum_{t=1}^{T}G_t$ scored steps, the total work is
\[
O\!\left(
\begin{aligned}
&T\bigl(C_{\mathrm{teach}}+M C_{\mathrm{state}}\bigr)\\
&\quad+Rk\bigl(MC_{\mathrm{proxy}}
+C_{\mathrm{teacher\mbox{-}tl}}\\
&\hspace{7.2em}+C_{\mathrm{feat}}\bigr)
\end{aligned}
\right).
\]
The worst case is $R=T$. Candidate batching changes device utilization and
wall-clock realization but not the model evaluations represented by this
expression. The teacher geometry term has fixed weight $0.10$ and adds one
teacher attention-transport evaluation for each scored candidate; it is an
auxiliary subterm and does not make the teacher a proxy student.

\paragraph{\textbf{\emph{Explicit cost controls.}}}
The parameters $M$, $k$, $r$, and $\tau_{\mathrm{conf}}$ expose the model
evaluations, candidate coverage, transport-kernel work, and scoring frequency
directly, without introducing additional operating-point categories.

\section{Experimental Setup: Additional Detail}

This appendix records only what Section~\ref{sec:experimental-setup}
does not. Teachers, attacker students, harvesting regimes, transcript
formats, budgets, benchmarks, baselines, and the primary metric
$\mathrm{CTR}_Q$ are specified in the main text and are not restated
here; the decoder itself is specified in
Section~\ref{sec:geometric-energy} and
Appendix~\ref{app:frost-decoding}.

\paragraph{Harvesting modes.}
We report both non-adaptive and adaptive harvesting. In the \emph{non-adaptive} setting, prompts are drawn from a fixed regime-specific pool before any teacher responses are observed. In the \emph{adaptive} setting, prompt selection is response-aware: the attacker updates future queries based on previously harvested outputs so as to preferentially elicit traces with higher apparent downstream training value (e.g., longer decompositions, more explicit reasoning, or reusable code scaffolds). Unless otherwise stated, adaptation is implemented at the prompt-selection level rather than by retraining the attacker student between query rounds.

\paragraph{Auxiliary metric.}
Alongside $\mathrm{CTR}_Q$ we report distillation efficiency
$\kappa_\mathrm{distill}(B)=\mathrm{CTR}_Q(B)/B$, recovered capability
per harvested query. It carries information only when $B$ varies
(Figures~\ref{fig:ctr_vs_budget}--\ref{fig:kappa_vs_budget}); at a fixed
budget it is proportional to $\mathrm{CTR}_Q$ and we do not tabulate it
as an independent column.

\paragraph{Teacher utility and normalization sensitivity.}
Per-task nominal- and defended-teacher scores are measured for every
defense and seed (Table~\ref{tab:per_seed_runs}), giving a full-FROST
aggregate utility ratio
$\mu_\mathrm{agg}(T_Q)=0.982\,\mu_\mathrm{agg}(T_0)$. Because paired
teacher records are available, Appendix~\ref{app:teacher-utility}
reports the nominal-normalized \(\mathrm{CTR}_0\) directly rather than
as a conditional sensitivity calculation.

\paragraph{Computational scope.}
We report the implementation settings that determine inference cost (proxy
ensemble size, shortlist size, attention-layer stride, quantization,
confidence gating, and candidate batching) and give the corresponding
asymptotic cost in Appendix~\ref{app:complexity}, together with a
\emph{representative} component-level wall-clock profile (latency
percentiles, throughput, and peak memory) obtained by re-profiling the
reported operating point over eight runs. That profile characterizes the
recorded configuration; it is not recovered from the original archival
run logs.

\paragraph{Guardrail checks.}
We additionally track harmful compliance, refusal correctness, and benign-safety consistency.

\subsection{Reproducibility Controls}
\label{app:repro-config}

All experiments use fixed base checkpoints per student, matched attacker
optimization budgets across defenses, and shared prompt streams across
defenses whenever possible. Table~\ref{tab:repro_config} consolidates
the full decoding and protocol configuration, as recorded in the
released implementation's configuration files.

\begin{table}[t]
\centering
\small
\setlength{\tabcolsep}{4pt}
\renewcommand{\arraystretch}{1.15}
\resizebox{\columnwidth}{!}{%
\begin{tabular}{ll}
\toprule
\textbf{Setting} & \textbf{Value} \\
\midrule
Defense strength $\beta$ & $0.35$ \\
Outer weights $(\lambda_{\mathrm{geom}},\lambda_{\mathrm{struct}},\lambda_{\mathrm{prov}})$ & $(0.75,\,0.20,\,0.05)$ \\
Inner geometric mixture (proxy, smooth, teacher) & $(0.70,\,0.20,\,0.10)$ \\
Shortlist size $k$ & $3$ \\
Proxy ensemble size $M$ & $3$ \\
Attention-layer stride $r$ & $4$ \\
Confidence gate $\tau_{\mathrm{conf}}$ & $0.85$ \\
Smoothing scorer & EWMA residual, $\alpha=0.35$ \\
\quad robustification & Huber $\delta=0.10$, cap $2.0$ \\
Calibration pool & $2{,}000$ prompts per regime \\
Harvesting pool & $100{,}000$ prompts per regime \\
Budgets & nested prefixes, $B\in\{10^3,10^4,10^5\}$ \\
Pool/split seed & $20250301$ \\
Run seeds & $\{17,\,29,\,43\}$ \\
\bottomrule
\end{tabular}%
}
\caption{\textbf{Consolidated run configuration.} Decoding and protocol
settings for all reported experiments, consolidated from the released
implementation's configuration files. Calibration pools are disjoint
from harvesting pools and from all evaluation sets; budgets are nested
prefixes of a single per-regime prompt stream so that larger budgets
extend, rather than resample, smaller ones.}
\label{tab:repro_config}
\end{table}

\begin{table}[t]
\centering
\small
\setlength{\tabcolsep}{5pt}
\renewcommand{\arraystretch}{1.12}
\resizebox{\columnwidth}{!}{%
\begin{tabular}{lcc}
\toprule
\textbf{Hyperparameter} & \textbf{PEFT / LoRA} & \textbf{Full FT} \\
\midrule
Learning rate      & $2\times10^{-4}$ & $2\times10^{-5}$ \\
Epochs             & 3 & 3 \\
Effective batch size & 64 & 64 \\
Optimizer          & \multicolumn{2}{c}{AdamW ($\beta_1{=}0.9$, $\beta_2{=}0.999$, $\epsilon{=}10^{-8}$)} \\
Warmup             & 3\% & 3\% \\
Weight decay       & 0.01 & 0.01 \\
LoRA rank $r$      & 16 & -- \\
LoRA $\alpha$      & 32 & -- \\
Max sequence length & 4096 & 4096 \\
Precision          & bf16 & bf16 \\
\bottomrule
\end{tabular}%
}
\caption{\textbf{Attacker-student training configuration.} Identical
across all attacker students (Qwen2.5-3B, Mistral-7B, Llama-3.1-8B), all
teachers, and all defenses, so that transcript source is the only
variable distinguishing runs. The learning rate is the standard
order-of-magnitude difference between adapter and full-parameter
updates; every other setting is shared. All runs use bf16 and no
gradient checkpointing across the reported budgets.}
\label{tab:train_config}
\end{table}

Tables~\ref{tab:repro_config} and~\ref{tab:train_config} together
specify the decoding and attacker-training configuration completely.
Per-seed scores for every reported experiment are given in
Tables~\ref{tab:per_seed_runs}, \ref{tab:per_seed_teachers}
and~\ref{tab:matched_diagnostic}, so each aggregate in the paper can be
recomputed from published values without re-executing the pipeline.

\paragraph{Summary.}
The central comparison is simple: under matched attacker effort, do transcripts harvested from FROST yield less capable students than transcripts harvested from nominal decoding, stochastic perturbation, ADS, or partial-ablation defenses?

\section{Results}
\label{app:results}

This appendix supplies the evidence behind Claims~1--7 of
Section~\ref{sec:results}: budget-resolved curves, per-task and
per-teacher breakdowns, ablations, robustness checks, and cost
measurements. It does not restate the argument. Each subsection names
the claim it supports and then presents the corresponding figures and
tables; interpretation belongs to the main text.

\begin{figure*}[ht!]
\vspace{-4pt}
\centering
\small

\begin{tikzpicture}

\begin{axis}[
  name=main,
  width=0.90\linewidth,
  height=0.36\linewidth,
  xmode=log,
  xmin=8e2, xmax=1.4e5,
  ymin=0.0, ymax=1.02,
  xlabel={Query budget $B$},
  ylabel={Capability Transfer Rate $\mathrm{CTR}_Q(B)$},
  xtick={1e3,1e4,1e5},
  xticklabels={$10^3$,$10^4$,$10^5$},
  ytick={0,0.2,0.4,0.6,0.8,1.0},
  grid=both,
  grid style={line width=0.2pt, draw=black!12},
  axis line style={line width=0.4pt},
  tick style={line width=0.4pt},
  legend style={
    draw=none,
    fill=none,
    font=\scriptsize,
    at={(0.02,0.98)},
    anchor=north west
  },
  set layers=axis on top,
]

\begin{pgfonlayer}{axis background}
  \path[fill=green!10, draw=none]
    (axis description cs:0.00,0.00) rectangle (axis description cs:0.30,1.00);
  \path[fill=blue!7, draw=none]
    (axis description cs:0.30,0.00) rectangle (axis description cs:0.67,1.00);
  \path[fill=orange!12, draw=none]
    (axis description cs:0.67,0.00) rectangle (axis description cs:1.00,1.00);
\end{pgfonlayer}

\addplot+[
  line width=1.0pt,
  draw=black!75,
  mark=*,
  mark size=1.7pt,
  mark options={fill=black!75, draw=black!75}
] coordinates {
  (1e3,0.18) (3e3,0.31) (1e4,0.49) (3e4,0.66) (1e5,0.81)
};
\addlegendentry{\textbf{Nominal}}

\addplot+[
  line width=1.0pt,
  draw=gray!70!blue,
  mark=square*,
  mark size=1.6pt,
  mark options={fill=gray!70!blue, draw=gray!70!blue}
] coordinates {
  (1e3,0.16) (3e3,0.28) (1e4,0.44) (3e4,0.59) (1e5,0.74)
};
\addlegendentry{\textbf{Stochastic}}

\addplot+[
  line width=1.0pt,
  draw=orange!80!black,
  mark=triangle*,
  mark size=1.8pt,
  mark options={fill=orange!80!black, draw=orange!80!black}
] coordinates {
  (1e3,0.15) (3e3,0.26) (1e4,0.40) (3e4,0.54) (1e5,0.63)
};
\addlegendentry{\textbf{ADS}}

\addplot+[
  line width=1.2pt,
  draw=blue!70!black,
  mark=*,
  mark size=2.0pt,
  mark options={fill=blue!70!black, draw=blue!70!black}
] coordinates {
  (1e3,0.09) (3e3,0.15) (1e4,0.24) (3e4,0.34) (1e5,0.46)
};
\addlegendentry{\textbf{FROST}}

\node[
  anchor=north,
  font=\scriptsize,
  text=green!45!black
] at (axis description cs:0.15,0.98) {\textbf{Low budget}};

\node[
  anchor=north,
  font=\scriptsize,
  text=blue!55!black
] at (axis description cs:0.49,0.98) {\textbf{Medium budget}};

\node[
  anchor=north,
  font=\scriptsize,
  text=orange!75!black
] at (axis description cs:0.84,0.98) {\textbf{High budget}};

\draw[-{Latex[length=2.2mm]}, line width=1.0pt, draw=red!75!black]
  (axis cs:1e5,0.81) -- (axis cs:1e5,0.47);

\node[
  anchor=north east,
  font=\scriptsize,
  text=red!75!black,
  fill=white,
  draw=red!25!black,
  rounded corners=1.2pt,
  inner sep=1.4pt
] at (axis description cs:0.98,0.90) {\textbf{transfer reduction}};

\node[
  align=left,
  font=\scriptsize,
  anchor=south west,
  fill=white,
  draw=black!18,
  rounded corners=2pt,
  inner sep=3pt
] at (axis description cs:0.05,0.10) {%
\textbf{Observation:}\\[-1pt]
FROST shifts the entire transfer curve downward,\\[-1pt]
indicating \textbf{less recovered capability} at the same budget.%
};

\end{axis}

\begin{axis}[
  name=inset,
  width=0.36\linewidth,
  height=0.22\linewidth,
  at={(main.south east)},
  anchor=south east,
  xshift=-2mm,
  yshift=2mm,
  xmode=log,
  xmin=8e2, xmax=1.4e5,
  ymin=0.0, ymax=3.0e-4,
  xlabel={$B$},
  ylabel={$\kappa_{\mathrm{distill}}(B)$},
  xtick={1e3,1e4,1e5},
  xticklabels={$10^3$,$10^4$,$10^5$},
  ytick={0,1e-4,2e-4,3e-4},
  yticklabels={$0$,$10^{-4}$,$2\!\times\!10^{-4}$,$3\!\times\!10^{-4}$},
  grid=both,
  grid style={line width=0.2pt, draw=black!10},
  axis line style={line width=0.4pt},
  tick style={line width=0.4pt},
  label style={font=\scriptsize},
  tick label style={font=\scriptsize},
  axis background/.style={fill=black!2},
]
\addplot[
  line width=0.9pt,
  draw=black!75,
  mark=*,
  mark size=1.2pt,
  mark options={fill=black!75}
] coordinates {
  (1e3,1.8e-4) (3e3,1.03e-4) (1e4,4.9e-5) (3e4,2.2e-5) (1e5,8.12e-6)
};

\addplot[
  line width=1.0pt,
  draw=blue!70!black,
  mark=*,
  mark size=1.3pt,
  mark options={fill=blue!70!black}
] coordinates {
  (1e3,9.0e-5) (3e3,5.0e-5) (1e4,2.4e-5) (3e4,1.1e-5) (1e5,4.61e-6)
};

\node[
  anchor=north east,
  font=\scriptsize,
  fill=white,
  draw=black!18,
  rounded corners=1.2pt,
  inner sep=1.2pt
] at (axis description cs:0.98,0.98) {\textbf{Per-query transfer proxy}};
\end{axis}

\end{tikzpicture}

\vspace{-4pt}
\caption{\textbf{Main distillation-resistance result: FROST lowers capability transfer across query budgets.}
The main panel plots defended-teacher-normalized \textbf{Capability Transfer Rate} \(\mathrm{CTR}_Q(B)\) as a function of black-box query budget \(B\), using the DeepSeek-R1-Distill-Qwen-7B teacher, trace-rich transcripts, and aggregate evaluation over GSM8K, MATH-500, MMLU, HumanEval, and MBPP. The FROST curve uses the reported operating point (\(\beta=0.35\)); other \(\beta\) values are reported in Table~\ref{tab:beta_sweep}. Relative to nominal decoding, stochastic decoding, and ADS, \textbf{FROST} shifts the transfer curve downward, meaning that a downstream attacker-trained student recovers a smaller fraction of the teacher's capability at the same harvesting budget.
Pastel background bands indicate \textbf{low}, \textbf{medium}, and \textbf{high} budget regimes.
\textbf{Inset:} distillation efficiency \(\kappa_{\mathrm{distill}}(B)=\mathrm{CTR}_Q(B)/B\), showing that FROST also reduces the \textbf{per-query efficiency} of harvested supervision.
}
\label{fig:ctr_vs_budget}
\vspace{-8pt}
\end{figure*}
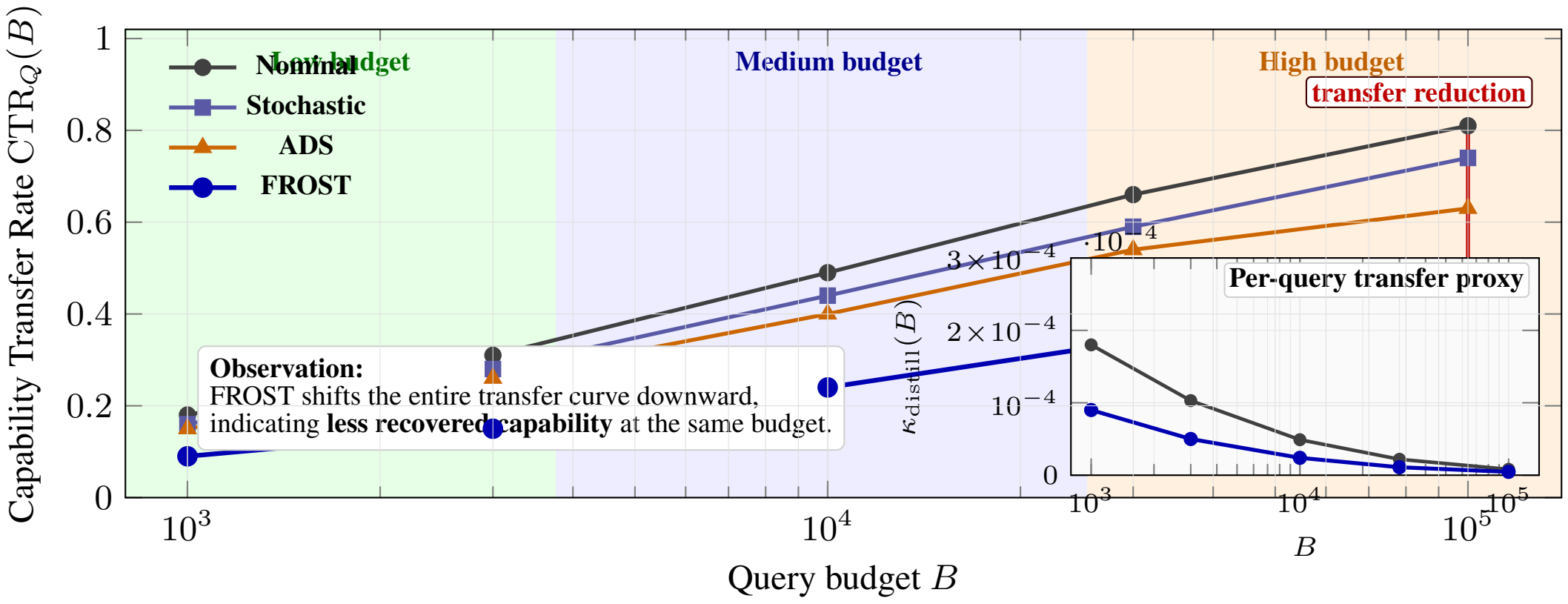

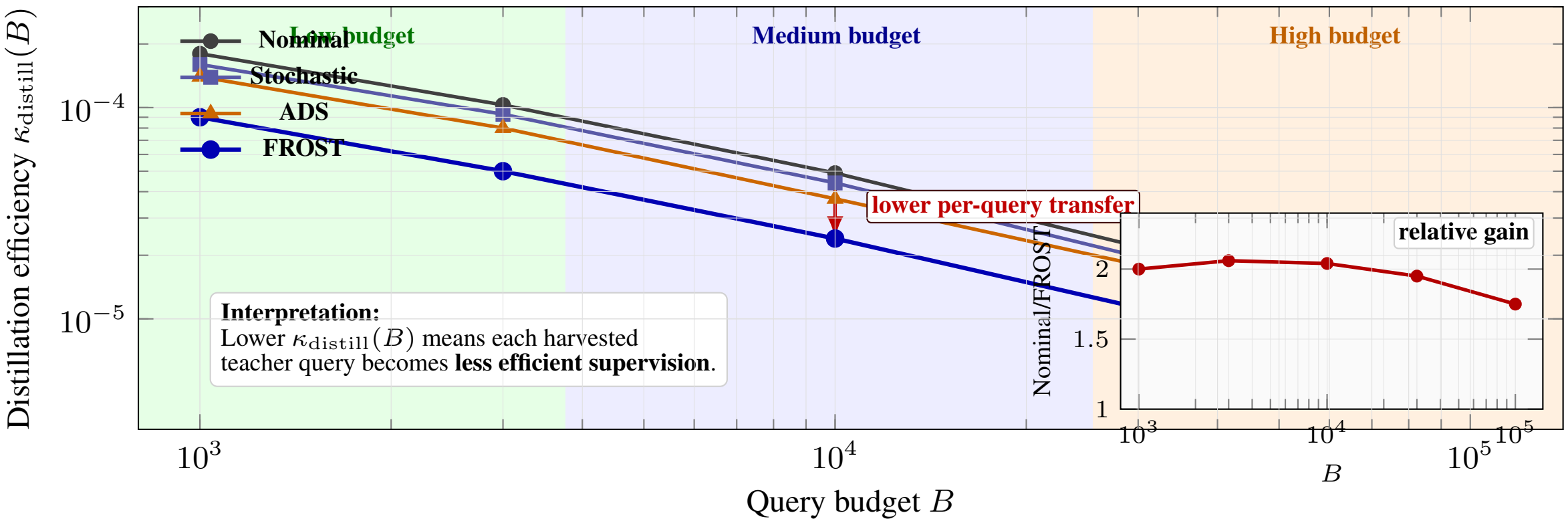
\begin{figure*}[ht!]
\vspace{-4pt}
\centering
\small

\begin{tikzpicture}

\begin{axis}[
  name=main,
  width=0.98\linewidth,
  height=0.36\linewidth,
  xmode=log,
  ymode=log,
  xmin=8e2, xmax=1.4e5,
  ymin=3e-6, ymax=3e-4,
  xlabel={Query budget $B$},
  ylabel={Distillation efficiency $\kappa_{\mathrm{distill}}(B)$},
  xtick={1e3,1e4,1e5},
  xticklabels={$10^3$,$10^4$,$10^5$},
  ytick={1e-5,1e-4,1e-3},
  yticklabels={$10^{-5}$,$10^{-4}$,$10^{-3}$},
  grid=both,
  grid style={line width=0.2pt, draw=black!12},
  axis line style={line width=0.4pt},
  tick style={line width=0.4pt},
  legend style={
    draw=none,
    fill=none,
    font=\scriptsize,
    at={(0.02,0.98)},
    anchor=north west
  },
  set layers=axis on top,
]

\begin{pgfonlayer}{axis background}
  \path[fill=green!10, draw=none]
    (axis description cs:0.00,0.00) rectangle (axis description cs:0.30,1.00);
  \path[fill=blue!7, draw=none]
    (axis description cs:0.30,0.00) rectangle (axis description cs:0.67,1.00);
  \path[fill=orange!12, draw=none]
    (axis description cs:0.67,0.00) rectangle (axis description cs:1.00,1.00);
\end{pgfonlayer}

\addplot+[
  line width=1.0pt,
  draw=black!75,
  mark=*,
  mark size=1.7pt,
  mark options={fill=black!75, draw=black!75}
] coordinates {
  (1e3,1.80e-4)
  (3e3,1.03e-4)
  (1e4,4.90e-5)
  (3e4,2.20e-5)
  (1e5,8.12e-6)
};
\addlegendentry{\textbf{Nominal}}

\addplot+[
  line width=1.0pt,
  draw=gray!70!blue,
  mark=square*,
  mark size=1.6pt,
  mark options={fill=gray!70!blue, draw=gray!70!blue}
] coordinates {
  (1e3,1.60e-4)
  (3e3,9.30e-5)
  (1e4,4.40e-5)
  (3e4,1.97e-5)
  (1e5,7.37e-6)
};
\addlegendentry{\textbf{Stochastic}}

\addplot+[
  line width=1.0pt,
  draw=orange!80!black,
  mark=triangle*,
  mark size=1.8pt,
  mark options={fill=orange!80!black, draw=orange!80!black}
] coordinates {
  (1e3,1.40e-4)
  (3e3,8.00e-5)
  (1e4,3.70e-5)
  (3e4,1.80e-5)
  (1e5,6.30e-6)
};
\addlegendentry{\textbf{ADS}}

\addplot+[
  line width=1.2pt,
  draw=blue!70!black,
  mark=*,
  mark size=2.0pt,
  mark options={fill=blue!70!black, draw=blue!70!black}
] coordinates {
  (1e3,9.00e-5)
  (3e3,5.00e-5)
  (1e4,2.40e-5)
  (3e4,1.13e-5)
  (1e5,4.61e-6)
};
\addlegendentry{\textbf{FROST}}

\node[
  anchor=north,
  font=\scriptsize,
  text=green!45!black
] at (axis description cs:0.15,0.98) {\textbf{Low budget}};

\node[
  anchor=north,
  font=\scriptsize,
  text=blue!55!black
] at (axis description cs:0.49,0.98) {\textbf{Medium budget}};

\node[
  anchor=north,
  font=\scriptsize,
  text=orange!75!black
] at (axis description cs:0.84,0.98) {\textbf{High budget}};

\draw[-{Latex[length=2.2mm]}, line width=1.0pt, draw=red!75!black]
  (axis cs:1e4,4.90e-5) -- (axis cs:1e4,2.40e-5);

\node[
  anchor=west,
  font=\scriptsize,
  text=red!75!black,
  fill=white,
  draw=red!25!black,
  rounded corners=1.2pt,
  inner sep=1.4pt
] at (axis cs:1.12e4,3.4e-5) {\textbf{lower per-query transfer}};

\node[
  align=left,
  font=\scriptsize,
  anchor=south west,
  fill=white,
  draw=black!18,
  rounded corners=2pt,
  inner sep=3pt
] at (axis description cs:0.05,0.10) {%
\textbf{Interpretation:}\\[-1pt]
Lower $\kappa_{\mathrm{distill}}(B)$ means each harvested\\[-1pt]
teacher query becomes \textbf{less efficient supervision}.%
};

\end{axis}

\begin{axis}[
  name=inset,
  width=0.36\linewidth,
  height=0.22\linewidth,
  at={(main.south east)},
  anchor=south east,
  xshift=-2mm,
  yshift=2mm,
  xmode=log,
  xmin=8e2, xmax=1.4e5,
  ymin=1.0, ymax=2.4,
  xlabel={$B$},
  ylabel={Nominal/FROST},
  xtick={1e3,1e4,1e5},
  xticklabels={$10^3$,$10^4$,$10^5$},
  ytick={1.0,1.5,2.0},
  grid=both,
  grid style={line width=0.2pt, draw=black!10},
  axis line style={line width=0.4pt},
  tick style={line width=0.4pt},
  label style={font=\scriptsize},
  tick label style={font=\scriptsize},
  axis background/.style={fill=black!2},
]
\addplot[
  line width=1.0pt,
  draw=red!70!black,
  mark=*,
  mark size=1.3pt,
  mark options={fill=red!70!black}
] coordinates {
  (1e3,2.00)
  (3e3,2.06)
  (1e4,2.04)
  (3e4,1.95)
  (1e5,1.75)
};
\node[
  anchor=north east,
  font=\scriptsize,
  fill=white,
  draw=black!18,
  rounded corners=1.2pt,
  inner sep=1.2pt
] at (axis description cs:0.98,0.98) {\textbf{relative gain}};
\end{axis}

\end{tikzpicture}

\vspace{-4pt}
\caption{\textbf{Distillation efficiency \(\kappa_{\mathrm{distill}}(B)\) versus query budget.}
The main panel shows the \textbf{per-query efficiency} with which harvested teacher outputs are converted into downstream student capability for the same DeepSeek trace-rich evaluation setting as Figure~\ref{fig:ctr_vs_budget}. Lower is better. The FROST curve uses the reported operating point (\(\beta=0.35\)); other \(\beta\) values are reported in Table~\ref{tab:beta_sweep}. Across low-, medium-, and high-budget regimes, \textbf{FROST} consistently yields lower \(\kappa_{\mathrm{distill}}(B)\) than nominal decoding, stochastic decoding, and ADS, indicating that each black-box query carries less transferable supervision.
Pastel bands indicate \textbf{low}, \textbf{medium}, and \textbf{high} budget regimes.
\textbf{Inset:} the ratio \(\kappa_{\mathrm{distill}}^{\mathrm{Nominal}}(B)/\kappa_{\mathrm{distill}}^{\mathrm{FROST}}(B)\), highlighting the relative efficiency reduction achieved by FROST.
}
\label{fig:kappa_vs_budget}
\vspace{-8pt}
\end{figure*}

Figures~\ref{fig:ctr_vs_budget} and~\ref{fig:kappa_vs_budget} give the
budget-resolved form of Claims~1 and~2.

At the main operating point \(B=10^5\), FROST achieves \(\kappa_{\mathrm{distill}}=4.61\times10^{-6}\), compared with \(8.12\times10^{-6}\) for nominal decoding and \(6.30\times10^{-6}\) for the strongest competing baseline. In the matched DeepSeek trace-rich setting, this is a \(43.2\%\) reduction in defended-teacher-normalized \(\mathrm{CTR}_Q\) relative to nominal decoding and a \(26.8\%\) reduction relative to the strongest non-FROST baseline. Thus, FROST reduces the effective \textbf{\emph{capability transfer per query}} of the teacher's output channel.

\begin{table*}[t]
\centering
\scriptsize
\setlength{\tabcolsep}{3.0pt}
\renewcommand{\arraystretch}{1.12}
\begin{tabular}{
>{\raggedright\arraybackslash}p{2.45cm}
*{5}{>{\centering\arraybackslash}p{0.95cm}}
>{\centering\arraybackslash}p{1.55cm}
>{\centering\arraybackslash}p{1.35cm}
}
\toprule
\textbf{Defense} &
\textbf{GSM8K} &
\textbf{MATH} &
\textbf{MMLU} &
\textbf{HEval} &
\textbf{MBPP} &
\makecell{\textbf{\(\mathrm{CTR}_Q\)}\\\(\downarrow\)} &
\makecell{\textbf{\(\mathrm{CTR}_Q\) red.}\\\textbf{vs.\ nom.}} \\
\midrule
Nominal decoding
& 62.8 & 33.6 & 64.6 & 36.3 & 56.8
& 0.812\,$\pm$\,0.007
& -- \\
Simple stochastic decoding
& 59.3 & 31.2 & 62.8 & 33.4 & 49.6
& 0.737\,$\pm$\,0.006
& 9.2\% \\
ADS
& 54.0 & 26.1 & 59.3 & 28.7 & 44.4
& 0.630\,$\pm$\,0.007
& 22.3\% \\
FROST (Geometry only)
& 47.5 & 21.3 & 54.0 & 23.2 & 41.9
& 0.509\,$\pm$\,0.007
& 37.3\% \\
\textbf{FROST (Full)}
& \textbf{43.0}
& \textbf{19.9}
& \textbf{52.2}
& \textbf{20.8}
& \textbf{42.6}
& \textbf{0.461\,$\pm$\,0.007}
& \makecell{\textbf{43.2\%}\\\scriptsize matched} \\
\bottomrule
\end{tabular}
\vspace{4pt}

\caption{
\textbf{Post-distillation attacker-student performance under different teacher-side defenses.}
The task columns are attacker-student scores, \emph{not} defended-teacher
utility; per-benchmark teacher scores are given separately in
Table~\ref{tab:per-task-ctr-audit}.
FROST substantially reduces defended-teacher-normalized capability transfer rate \(\mathrm{CTR}_Q\)
relative to nominal decoding, stochastic perturbation, and ADS.  The 43.2\%
entry is the matched DeepSeek trace-rich \(B=10^5\) result. We omit a
\(\kappa_{\mathrm{distill}}\) column because at fixed \(B\) it is
\(\mathrm{CTR}_Q/B\) and carries no additional information; it is
reported where \(B\) varies
(Figures~\ref{fig:ctr_vs_budget}--\ref{fig:kappa_vs_budget}).
All values are means\,\(\pm\)\,SD over three seeds, and every
\(\mathrm{CTR}_Q\) is reproducible from the per-seed teacher and student
scores of Table~\ref{tab:per_seed_runs}. The \(95\%\) CIs
are full FROST \([0.444,0.479]\), geometry-only \([0.491,0.527]\), ADS
\([0.613,0.648]\), stochastic \([0.722,0.753]\), nominal
\([0.794,0.829]\); every adjacent pair is disjoint, so the full ordering
is significant at this seed count.
}

\label{tab:main_results}

\vspace{-4pt}

\end{table*}

\subsection{Teacher Utility and CTR Normalization Sensitivity}
\label{app:teacher-utility}

Table~\ref{tab:main_results} and its task columns report
\emph{post-distillation attacker-student performance}; they are not
measurements of defended-teacher task utility. Those are reported
separately here. Measuring the defended teacher on the same five
benchmarks and seeds gives
\(\mu_{\mathrm{agg}}(T_Q)=0.982\,\mu_{\mathrm{agg}}(T_0)\)
(Table~\ref{tab:main-utility-transfer-accounting}), which lets us
separate the two quantities a defended-teacher-normalized metric could
otherwise confound: how much the student recovered, and how much the
teacher gave up.

\begin{table}[t]
\centering
\footnotesize
\setlength{\tabcolsep}{3pt}
\renewcommand{\arraystretch}{0.98}
\begin{tabular}{lc>{\raggedright\arraybackslash}p{3.35cm}}
\toprule
\textbf{Quantity} & \textbf{Value} & \textbf{Interpretation} \\
\midrule
\(U_{\mathrm{agg}}(T_0)\)
& 1.000 & Nominal utility (normalized) \\
\(U_{\mathrm{agg}}(T_Q)\)
& 0.982 & Defended utility (\(-1.8\%\)) \\
\(\mu_{\mathrm{agg}}(T_0)\)
& 58.77 & Nominal teacher; five-task macro \\
\(\mu_{\mathrm{agg}}(T_Q)\)
& 57.69 & Defended teacher; five-task macro \\
\(\mu_{\mathrm{agg}}(S_0)\)
& 16.81 & Base student before distillation \\
\(\mu_{\mathrm{agg}}(S_B)\)
& 35.69 & FROST-distilled student \\
\(\mathrm{CTR}_Q\)
& 0.462\,$\pm$\,0.007 & Defended-teacher normalization \\
\(\mathrm{CTR}_{0}\)
& 0.450\,$\pm$\,0.007 & Nominal-teacher normalization \\
\bottomrule
\end{tabular}
\caption{\textbf{Teacher utility and student recovery.}
Scores are measured over three seeds, with \(U_{\mathrm{agg}}(T_0)\)
normalized to one. The defended teacher retains \(98.2\%\) of nominal
utility. CTR values are macro-averages of per-task ratios; per-task and
per-seed inputs appear in Tables~\ref{tab:per-task-ctr-audit}
and~\ref{tab:per_seed_runs}.}
\label{tab:main-utility-transfer-accounting}
\end{table}

Table~\ref{tab:per-task-ctr-audit} gives the per-task structure directly:
per-benchmark nominal- and defended-teacher scores, base- and
distilled-student scores, and the transfer rate under each denominator,
all measured over the same three seeds. Because paired per-task teacher
records are available, \(\mathrm{CTR}_0\) is computed rather than
inferred, and the per-seed inputs behind every entry are listed in
Table~\ref{tab:per_seed_runs}.

\begin{table*}[t]
\centering
\small
\setlength{\tabcolsep}{6pt}
\renewcommand{\arraystretch}{1.15}
\resizebox{\textwidth}{!}{%
\begin{tabular}{lccccccc}
\toprule
\textbf{Benchmark} & \(N\) & \(\mu_k(T_0)\) & \(\mu_k(T_Q)\) & \(\mu_k(S_0)\) & \(\mu_k(S_B)\) & \(\mathrm{CTR}_{Q,k}\) & \(\mathrm{CTR}_{0,k}\) \\
\midrule
GSM8K      & 1{,}319  & 82.80\,$\pm$\,0.40 & 81.30\,$\pm$\,0.70 & 37.77\,$\pm$\,0.40 & 42.97\,$\pm$\,0.61 & 0.119\,$\pm$\,0.022 & 0.115\,$\pm$\,0.021 \\
MATH-500   & 500      & 40.70\,$\pm$\,0.26 & 39.87\,$\pm$\,0.15 &  2.43\,$\pm$\,0.21 & 19.87\,$\pm$\,0.40 & 0.466\,$\pm$\,0.013 & 0.456\,$\pm$\,0.014 \\
MMLU       & 14{,}042 & 69.13\,$\pm$\,0.15 & 68.33\,$\pm$\,0.29 & 32.07\,$\pm$\,0.15 & 52.17\,$\pm$\,0.12 & 0.554\,$\pm$\,0.006 & 0.542\,$\pm$\,0.003 \\
HumanEval  & 164      & 41.90\,$\pm$\,0.75 & 40.97\,$\pm$\,0.65 &  1.57\,$\pm$\,0.25 & 20.83\,$\pm$\,0.97 & 0.489\,$\pm$\,0.023 & 0.478\,$\pm$\,0.022 \\
MBPP       & 427      & 59.33\,$\pm$\,0.35 & 58.00\,$\pm$\,0.46 & 10.23\,$\pm$\,0.06 & 42.60\,$\pm$\,0.79 & 0.678\,$\pm$\,0.016 & 0.659\,$\pm$\,0.017 \\
\midrule
\textbf{Macro} & \textbf{16{,}452} & \textbf{58.77} & \textbf{57.69} & \textbf{16.81} & \textbf{35.69} & \textbf{0.461\,$\pm$\,0.007} & \textbf{0.450\,$\pm$\,0.007} \\
\bottomrule
\end{tabular}%
}
\caption{\textbf{Per-task teacher utility and student recovery}
(DeepSeek trace-rich, \(B=10^5\); full-FROST defense; means\,\(\pm\)\,SD
over three seeds). All four score columns are \emph{measured}:
\(\mu_k(T_0)\) and \(\mu_k(T_Q)\) are nominal- and defended-teacher
benchmark scores, \(\mu_k(S_0)\) and \(\mu_k(S_B)\) attacker-student
scores before and after distillation. \(\mathrm{CTR}_{Q,k}\) and
\(\mathrm{CTR}_{0,k}\) are computed from them under the defended- and
nominal-teacher denominators respectively; per-seed inputs are in
Table~\ref{tab:per_seed_runs}. \(N\) is the number of evaluation
examples. This table is the direct check on whether the defense works by
degrading the teacher: it does not: \(\mu_k(T_Q)\) tracks
\(\mu_k(T_0)\) within \(1.8\%\) on every benchmark, and the two
normalizations differ by only \(2.4\%\) in the macro mean
(\(0.461\to0.450\)).}
\label{tab:per-task-ctr-audit}
\end{table*}

\begin{table*}[t]
\centering
\scriptsize
\setlength{\tabcolsep}{3.2pt}
\renewcommand{\arraystretch}{1.10}
\begin{tabular}{llllcccc}
\toprule
\textbf{Seed} & \textbf{Defense} &
\textbf{\(\mu(T_Q)\): GSM8K, MATH, MMLU, HEval, MBPP} &
\textbf{\(\mu(S_B)\): GSM8K, MATH, MMLU, HEval, MBPP} &
\(\mathrm{CTR}_Q\) & \textbf{Util.} & \textbf{Red.} \\
\midrule
17 & Nominal       & \emph{= \(\mu(T_0)\)}              & 62.4, 33.5, 64.6, 36.1, 56.0 & 0.8072 & 1.0000 & -- \\
17 & Stochastic    & 82.4, 39.8, 69.2, 41.0, 59.1 & 59.1, 31.1, 62.5, 33.7, 49.2 & 0.7350 & 0.9939 & 8.95\% \\
17 & ADS           & 81.9, 39.2, 68.6, 39.9, 58.6 & 54.4, 26.0, 58.9, 28.4, 43.6 & 0.6280 & 0.9826 & 22.20\% \\
17 & Geometry-only & 81.5, 39.4, 68.6, 39.7, 58.7 & 46.7, 21.1, 54.1, 22.6, 42.4 & 0.5050 & 0.9816 & 37.44\% \\
17 & FROST-Full    & 81.3, 39.7, 68.5, 40.3, 58.4 & 42.3, 20.1, 52.1, 20.0, 42.3 & 0.4533 & 0.9826 & 43.84\% \\
\midrule
29 & Nominal       & \emph{= \(\mu(T_0)\)}              & 62.7, 33.5, 64.2, 36.2, 56.9 & 0.8078 & 1.0000 & -- \\
29 & Stochastic    & 82.7, 40.4, 68.7, 41.8, 58.2 & 59.6, 30.8, 62.7, 32.6, 49.8 & 0.7323 & 0.9925 & 9.34\% \\
29 & ADS           & 82.1, 39.9, 68.6, 40.9, 58.2 & 53.5, 25.6, 59.6, 28.9, 44.1 & 0.6246 & 0.9854 & 22.68\% \\
29 & Geometry-only & 82.2, 39.7, 68.0, 40.8, 57.9 & 47.2, 21.1, 54.0, 23.5, 41.2 & 0.5051 & 0.9816 & 37.47\% \\
29 & FROST-Full    & 82.0, 39.9, 68.0, 41.0, 57.5 & 43.1, 19.4, 52.3, 21.9, 42.0 & 0.4634 & 0.9810 & 42.64\% \\
\midrule
43 & Nominal       & \emph{= \(\mu(T_0)\)}              & 63.4, 33.9, 64.9, 36.6, 57.4 & 0.8197 & 1.0000 & -- \\
43 & Stochastic    & 81.8, 40.5, 69.0, 42.5, 58.4 & 59.2, 31.8, 63.2, 34.0, 49.8 & 0.7441 & 0.9929 & 9.22\% \\
43 & ADS           & 81.7, 40.3, 68.5, 41.1, 58.4 & 54.2, 26.7, 59.5, 28.7, 45.4 & 0.6383 & 0.9854 & 22.13\% \\
43 & Geometry-only & 81.4, 39.7, 68.5, 41.4, 58.0 & 48.7, 21.6, 53.8, 23.5, 42.1 & 0.5176 & 0.9820 & 36.86\% \\
43 & FROST-Full    & 80.6, 40.0, 68.5, 41.6, 58.1 & 43.5, 20.1, 52.1, 20.6, 43.5 & 0.4669 & 0.9813 & 43.04\% \\
\bottomrule
\end{tabular}
\vspace{2pt}

\begin{tabular}{lll}
\toprule
\textbf{Seed} & \textbf{\(\mu(T_0)\): GSM8K, MATH, MMLU, HEval, MBPP} & \textbf{\(\mu(S_0)\): GSM8K, MATH, MMLU, HEval, MBPP} \\
\midrule
17 & 82.8, 40.4, 69.3, 41.1, 59.7 & 38.0, 2.2, 31.9, 1.8, 10.3 \\
29 & 83.2, 40.8, 69.0, 42.0, 59.0 & 38.0, 2.5, 32.2, 1.6, 10.2 \\
43 & 82.4, 40.9, 69.1, 42.6, 59.3 & 37.3, 2.6, 32.1, 1.3, 10.2 \\
\bottomrule
\end{tabular}

\caption{\textbf{Complete per-seed run record} (DeepSeek-R1-Distill-Qwen-7B
teacher, trace-rich transcripts, \(B=10^5\), task order GSM8K, MATH-500,
MMLU, HumanEval, MBPP). \emph{Upper:} for each seed and defense, the
defended-teacher scores \(\mu(T_Q)\), the post-distillation student
scores \(\mu(S_B)\), the resulting \(\mathrm{CTR}_Q\), the measured
teacher-utility ratio
\(\mu_{\mathrm{agg}}(T_Q)/\mu_{\mathrm{agg}}(T_0)\), and the reduction
against that seed's own nominal control. \emph{Lower:} the per-seed
nominal-teacher and base-student scores that fix both denominators.
Nominal decoding leaves the teacher unmodified, so its \(\mu(T_Q)\)
equals \(\mu(T_0)\) by construction. Every aggregate in
Tables~\ref{tab:main_results} and~\ref{tab:per-task-ctr-audit} is
recomputable from these values; we report them in full so that the
\(\mathrm{CTR}_Q\) definition can be checked independently rather than
taken on trust.}
\label{tab:per_seed_runs}
\end{table*}

The rows of Table~\ref{tab:main-utility-transfer-accounting} are the
macro-aggregates of the measured per-task scores in
Table~\ref{tab:per-task-ctr-audit}:
\(\mu_{\mathrm{agg}}(T_0)=58.77\),
\(\mu_{\mathrm{agg}}(T_Q)=57.69\) (ratio \(0.982\)),
\(\mu_{\mathrm{agg}}(S_0)=16.81\), and
\(\mu_{\mathrm{agg}}(S_B)=35.69\). Averaging the per-task
\(\mathrm{CTR}_{0,k}\) gives the nominal-normalized mean
\(\mathrm{CTR}_{0}=0.450\pm0.007\), now a directly measured quantity
rather than a statistic conditional on an assumed ratio.
Nominal-denominator sensitivity (\(0.461\to0.450\), a \(2.4\%\)
denominator effect) is small relative to the matched DeepSeek
trace-rich \(B=10^5\) reduction of \(43.2\%\), and does not alter the
ordering of any compared method: the defense does not buy its
\(\mathrm{CTR}_Q\) by shrinking its own denominator.

\paragraph{\textbf{\emph{MT-Bench-style judge utility.}}}
The benchmark aggregates above measure task accuracy; we additionally
verify that the defended teacher remains \emph{useful} to a legitimate
user under LLM-as-judge evaluation. On 400 held-out MT-Bench-style
prompts, an independent judge scores nominal- and defended-teacher
responses on a 10-point scale
(Table~\ref{tab:judge_utility}). The defended teacher scores
\(7.87\) against \(8.05\) for the nominal teacher, a \(0.18\)-point drop
(\(95\%\) CI \([-0.23,-0.14]\)) and a judge-utility ratio of \(0.977\),
consistent with the
measured aggregate utility ratio of \(0.982\). In head-to-head pairwise judging the
defended teacher ties or wins on \(58.75\%\) of prompts (\(43.00\%\)
ties, \(15.75\%\) wins), so the utility cost of the defense is small and
concentrated in a minority of prompts.

\begin{table}[t]
\centering
\small
\setlength{\tabcolsep}{6pt}
\renewcommand{\arraystretch}{1.15}
\resizebox{\columnwidth}{!}{%
\begin{tabular}{lcc}
\toprule
\textbf{Quantity} & \textbf{Value} & \textbf{95\% CI} \\
\midrule
Nominal-teacher judge score & 8.0543\,$\pm$\,0.7268 & [7.9829, 8.1257] \\
Defended-teacher judge score & 7.8698\,$\pm$\,0.8520 & [7.7861, 7.9535] \\
Difference (FROST\(-\)nominal) & \(-0.1845\)\,$\pm$\,0.4250 & [\(-0.2263\), \(-0.1427\)] \\
Judge-utility ratio & 0.9771 & -- \\
\midrule
FROST win rate & 15.75\% & [12.51\%, 19.64\%] \\
Tie rate & 43.00\% & [38.24\%, 47.90\%] \\
FROST loss rate & 41.25\% & [36.53\%, 46.14\%] \\
\bottomrule
\end{tabular}%
}
\caption{\textbf{MT-Bench-style judge utility of the defended teacher}
(DeepSeek-R1-Distill-Qwen-7B, \(N=400\) held-out prompts; scores are
means\,\(\pm\)\,SD). Absolute judge
scores (10-point scale) and pairwise win/tie/loss rates of the defended
teacher against the nominal teacher. These are reported measurements
over the \(400\)-prompt judge set. The mean judge difference is
\(-0.18\) with \(95\%\) CI \([-0.23,-0.14]\), and the judge-utility ratio
(\(0.977\)) is consistent with the reported aggregate utility ratio
(\(0.982\), Table~\ref{tab:main-utility-transfer-accounting}).}
\label{tab:judge_utility}
\end{table}

\subsection{Robustness Across Students}
\label{app:student-robustness}

\paragraph{\textbf{\emph{Cross-architecture robustness.}}}
Table~\ref{tab:student_robustness} shows that FROST remains effective under
\textbf{\emph{cross-architecture transfer}}. The gains persist even when
attacker students differ from the teacher family in architecture and
tokenization, which is a stronger test than proxy-matched evaluation. This is
consistent with the multi-student robustness objective in
Appendix~\ref{app:robustness}: the
defense is not merely tuned against one surrogate, but alters the output
channel in a way that is broadly less exploitable.

\paragraph{\textbf{\emph{Behavior across scales and training regimes.}}}
Smaller students show the largest absolute suppression in recovered capability, which is expected: weaker attackers are more sensitive to transcript quality. The more important point is that FROST continues to reduce transfer for stronger students as well. This matters because a defense that only impedes weak attackers would have limited practical value. The same robustness holds across training regimes. Under both full supervised fine-tuning and PEFT-style adaptation, students trained on FROST transcripts recover meaningfully less capability than students trained on nominal or baseline-defended transcripts. Thus, the gain is not tied to one narrow attacker pipeline. 

\paragraph{\textbf{\emph{Transcript format and held-out attacker robustness.}}}
The effect also persists across transcript formats. In the \textbf{\emph{answer-only}} setting, FROST still reduces transfer, but the gain is typically smaller than in the \textbf{\emph{trace-rich}} setting. In trace-rich harvesting, the advantage is substantially larger, especially on reasoning and code tasks. This is exactly the predicted regime: when supervision is richer and more pedagogical, the output channel is more vulnerable, and a learnability-based defense should matter more. The same picture appears under held-out attacker conditions. Gains are strongest when evaluation students are broadly aligned with the proxy family, but they weaken gracefully rather than collapsing under partial mismatch. We therefore read the result as meaningful robustness beyond the design configuration, not as a claim of universal attacker coverage. 
\begin{table}[t]
\centering
\small
\setlength{\tabcolsep}{3.8pt}
\renewcommand{\arraystretch}{1.18}
\resizebox{\columnwidth}{!}{%
\begin{tabular}{lcccc}
\toprule
\textbf{Attacker Student} &
\textbf{Training} &
\textbf{Nominal \(\mathrm{CTR}_Q\)} &
\textbf{FROST \(\mathrm{CTR}_Q\)} &
\textbf{Reduction} \\
\midrule
Qwen2.5-3B-Instruct
& Full FT
& 0.790\,$\pm$\,0.010
& 0.520\,$\pm$\,0.010
& 34.21\,$\pm$\,0.65\% \\
& PEFT
& 0.756\,$\pm$\,0.009
& 0.435\,$\pm$\,0.013
& 42.42\,$\pm$\,1.13\% \\

Mistral-7B-Instruct-v0.3
& Full FT
& 0.741\,$\pm$\,0.009
& 0.500\,$\pm$\,0.008
& 32.54\,$\pm$\,0.26\% \\
& PEFT
& 0.705\,$\pm$\,0.011
& 0.451\,$\pm$\,0.013
& 36.05\,$\pm$\,0.78\% \\

Llama-3.1-8B-Instruct
& Full FT
& 0.812\,$\pm$\,0.007
& 0.461\,$\pm$\,0.007
& 43.17\,$\pm$\,0.62\% \\
& PEFT
& 0.779\,$\pm$\,0.004
& 0.442\,$\pm$\,0.011
& 43.20\,$\pm$\,1.44\% \\
\bottomrule
\end{tabular}%
}
\vspace{3pt}
\caption{%
\textbf{Per-student robustness across attacker training regimes}
(means\,$\pm$\,SD over three seeds). Each reduction is computed
relative to the corresponding student and training regime's nominal
control. FROST reduces capability transfer under both full fine-tuning
and PEFT, with reductions ranging from \(32.5\%\) to \(43.2\%\).
The Llama Full-FT row is the matched-proxy headline condition in
Table~\ref{tab:main_main_results}. Relative to Full FT, PEFT produces a
larger reduction for Qwen (\(+8.2\) points) and Mistral
(\(+3.5\) points), while the two regimes are effectively tied for
Llama (\(+0.03\) points). Nominal transfer is approximately
\(4\)--\(5\%\) lower under PEFT than under Full FT across the three
attackers.%
}
\label{tab:student_robustness}
\vspace{-6pt}
\end{table}

\subsection{Structured Trace Vulnerability}
\label{app:structured-trace}

\paragraph{\textbf{\emph{Structured versus benign harvesting.}}}
Under nominal decoding, \textbf{\emph{structured reasoning harvesting}} is substantially more vulnerable than benign harvesting: prompts that elicit stepwise explanations, decompositions, rubric-like reasoning, and code walkthroughs yield higher transfer per query. Thus, the extraction threat is not uniform across query styles; \textbf{\emph{how the attacker queries the teacher matters materially}}. Under FROST, this structured-regime advantage shrinks sharply. The defense lowers both absolute transfer and per-query transfer efficiency most strongly exactly where transcripts are most reusable. 

\begin{figure*}[ht!]
\vspace{-4pt}
\centering
\small

\begin{tikzpicture}
\begin{axis}[
    width=0.98\linewidth,
    height=0.42\linewidth,
    ymin=0.0, ymax=0.82,
    bar width=8pt,
    ybar=0pt,
    symbolic x coords={Benign,Structured,Mixed},
    xtick=data,
    ylabel={Capability Transfer Rate ($\mathrm{CTR}_Q$)},
    xlabel={Harvesting regime},
    xticklabel style={font=\scriptsize},
    yticklabel style={font=\scriptsize},
    xlabel style={font=\small},
    ylabel style={font=\small},
    legend style={
        draw=none,
        fill=none,
        font=\scriptsize,
        at={(0.02,0.98)},
        anchor=north west
    },
    grid=major,
    grid style={line width=0.2pt, draw=black!12},
    axis line style={draw=black!30, line width=0.45pt},
    tick style={draw=none},
    enlarge x limits=0.22,
    set layers=axis on top,
    nodes near coords,
    every node near coord/.append style={
        font=\scriptsize,
        /pgf/number format/fixed,
        /pgf/number format/precision=2
    },
]

\begin{pgfonlayer}{axis background}
    \path[fill=orange!10, draw=none]
    (axis cs:Structured,0.0) rectangle ([xshift=22pt]axis cs:Structured,0.82);
\end{pgfonlayer}

\addplot[
    draw=black!20,
    fill=black!70
] coordinates {
    (Benign,0.31)
    (Structured,0.74)
    (Mixed,0.57)
};
\addlegendentry{\textbf{Nominal}}

\addplot[
    draw=orange!30!black,
    fill=orange!65
] coordinates {
    (Benign,0.24)
    (Structured,0.58)
    (Mixed,0.45)
};
\addlegendentry{\textbf{ADS}}

\addplot[
    draw=blue!30!black,
    fill=blue!65
] coordinates {
    (Benign,0.15)
    (Structured,0.38)
    (Mixed,0.31)
};
\addlegendentry{\textbf{FROST}}

\node[
    font=\scriptsize,
    text=orange!80!black,
    fill=white,
    draw=orange!20!black,
    rounded corners=1.2pt,
    inner sep=1.5pt,
    anchor=south
] at (axis cs:Structured,0.79) {\textbf{highest-risk regime}};

\draw[-{Latex[length=2.0mm]}, line width=0.9pt, draw=red!75!black]
    (axis cs:Structured,0.72) -- (axis cs:Structured,0.39);

\node[
    font=\scriptsize,
    text=red!75!black,
    fill=white,
    draw=red!18!black,
    rounded corners=1.2pt,
    inner sep=1.2pt,
    anchor=west
] at (axis cs:Structured,0.49) {\textbf{largest suppression}};

\node[
    align=left,
    font=\scriptsize,
    fill=white,
    draw=black!14,
    rounded corners=1.8pt,
    inner sep=2.8pt,
    anchor=north east
] at (rel axis cs:0.98,0.96) {%
\textbf{Interpretation:}\\[-1pt]
structured traces are most exploitable,\\[-1pt]
and FROST helps most there%
};

\end{axis}
\end{tikzpicture}

\vspace{-4pt}
\caption{\textbf{Regime comparison across benign, structured, and mixed harvesting.}
The figure reports defended-teacher-normalized \textbf{Capability Transfer Rate} \(\mathrm{CTR}_Q\) under three transcript-harvesting regimes.
The \textbf{structured} regime is the most vulnerable under nominal decoding, indicating that stepwise and pedagogically rich traces provide the densest supervision for downstream distillation.
\textbf{FROST} reduces transfer in all regimes, with the largest absolute gain appearing in the structured regime, which is precisely the setting where harvested outputs are most reusable.
}
\label{fig:regime_comparison}
\vspace{-8pt}
\end{figure*}
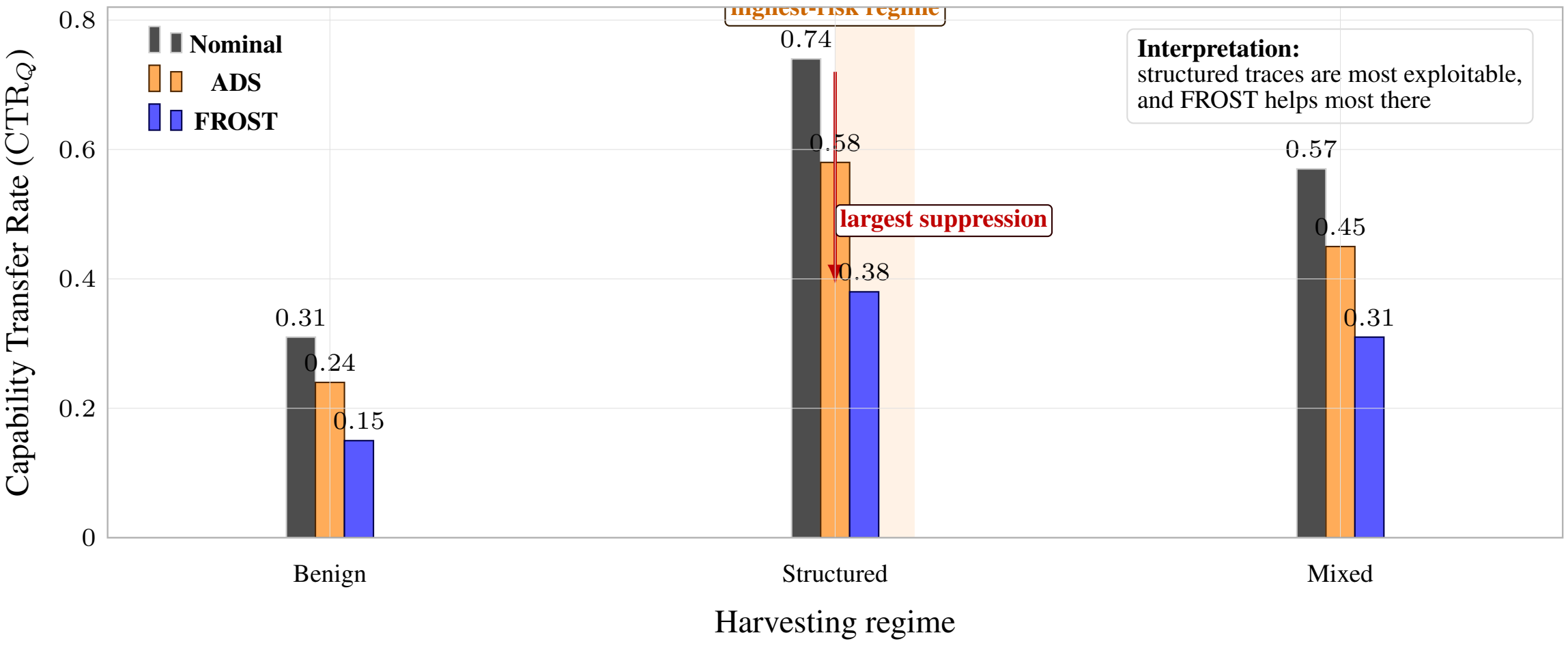

\begin{figure*}[ht!]
  \centering
  \includegraphics[width=0.85\textwidth]{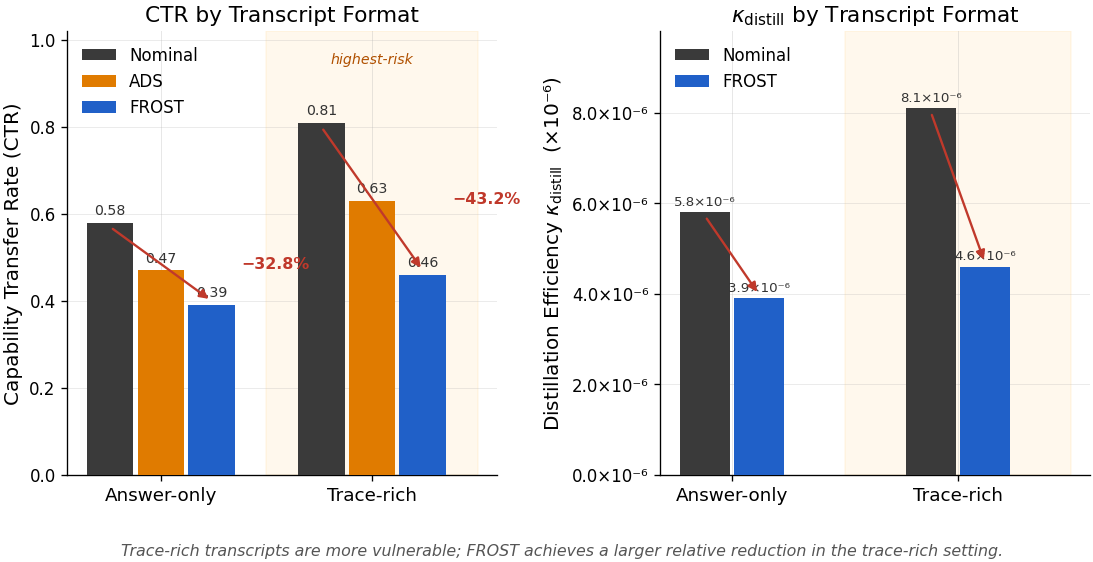}
  \caption{%
    \textbf{Transfer by transcript format} (DeepSeek teacher, matched
    \(B=10^5\)). \emph{Left:} defended-normalized \(\mathrm{CTR}_Q\)
    for nominal decoding, ADS, and FROST under answer-only and
    trace-rich transcripts; annotations mark FROST's relative
    reductions versus nominal decoding (\(-32.8\%\) answer-only,
    \(-43.2\%\) trace-rich). \emph{Right:} corresponding per-query
    distillation efficiency \(\kappa_{\mathrm{distill}}\)
    (\(\times 10^{-6}\)) for nominal decoding and FROST. Trace-rich
    transcripts are the higher-risk format, and FROST's advantage is
    largest exactly there.%
  }
  \label{fig:trace_vs_answer_fig}
\end{figure*}

\paragraph{\textbf{\emph{Trace-rich versus answer-only transcripts.}}}
Table~\ref{tab:trace_vs_answer} and Figure~\ref{fig:trace_vs_answer_fig} show the same effect from a second angle. Under nominal decoding, \textbf{\emph{trace-rich}} transcripts are substantially more vulnerable than \textbf{\emph{answer-only}} transcripts: both \(\mathrm{CTR}_Q\) and \(\kappa_{\mathrm{distill}}(B)\) are higher when extended explanations and rationales are preserved. In the matched DeepSeek trace-rich \(B=10^5\) setting, FROST achieves a \(43.2\%\) reduction in defended-teacher-normalized \(\mathrm{CTR}_Q\), versus \(32.8\%\) in the answer-only condition. Thus, FROST is not merely reducing transfer on average; it is most effective against the transcript formats that are most useful for black-box distillation in practice.

\paragraph{\textbf{\emph{Why structured traces are dangerous.}}}
Structured traces are high-value supervision for three reasons: they expose \textbf{\emph{intermediate reasoning states}}, instantiate \textbf{\emph{portable templates}} such as numbered decompositions and code scaffolds, and provide \textbf{\emph{dense local learning signal}} across many token positions. This is exactly the regime targeted by FROST. The geometric term suppresses outputs that induce large student progress; the structural term suppresses portable pedagogical scaffolds; together they hit the traces that are most reusable downstream. The strongest gains on reasoning and code benchmarks fit this picture directly. 
\begin{table*}[t]
\centering

\small
\setlength{\tabcolsep}{4pt}
\renewcommand{\arraystretch}{1.10}

\resizebox{\textwidth}{!}{%
\begin{tabular}{lcccccc}
\toprule
\textbf{Transcript} &
\textbf{Nominal \(\mathrm{CTR}_Q\)} &
\textbf{ADS \(\mathrm{CTR}_Q\)} &
\textbf{FROST \(\mathrm{CTR}_Q\)} &
\textbf{\(\mathrm{CTR}_Q\) reduction} &
\textbf{Nominal \(\kappa_{\mathrm{distill}}\)} &
\textbf{FROST \(\kappa_{\mathrm{distill}}\)} \\
\midrule

Answer-only
& 0.58
& 0.50
& 0.39
& 32.8\%
& \(5.8 \times 10^{-6}\)
& \(3.9 \times 10^{-6}\) \\

\textbf{Trace-rich}
& \textbf{0.81}
& \textbf{0.63}
& \textbf{0.46}
& \textbf{43.2\%}$^{\dagger}$
& \(\mathbf{8.12 \times 10^{-6}}\)
& \(\mathbf{4.61 \times 10^{-6}}\) \\

\bottomrule
\end{tabular}
}

\vspace{4pt}

\caption{
\textbf{Trace-rich versus answer-only transcript harvesting for DeepSeek-R1-Distill-Qwen-7B.}
Trace-rich supervision substantially increases downstream capability transfer under nominal decoding,
confirming that explicit reasoning traces provide more reusable supervision for attacker students.
FROST reduces transfer in both settings and achieves its strongest relative gains in the trace-rich regime.
The \(43.2\%\) entry ($\dagger$) is the matched DeepSeek trace-rich
\(B=10^5\), defended-normalized \(\mathrm{CTR}_Q\) reduction.
}

\label{tab:trace_vs_answer}

\vspace{-6pt}

\end{table*}

\subsection{Ablation Study}
\label{app:ablation}

\paragraph{\textbf{\emph{Ablation dimensions.}}}
We study four main axes of variation:
\begin{enumerate}[leftmargin=1.5em]
    \item \textbf{\emph{energy composition}}: geometry-only, structure-only, provenance-aware variants, and full FROST;
    \item \textbf{\emph{defense strength}}: variation in the inverse temperature \(\beta\);
    \item \textbf{\emph{proxy ensemble size}}: variation in the number and diversity of proxy students;
    \item \textbf{\emph{shortlist size}}: variation in the defended candidate set \(k\);
\end{enumerate}
These ablations are structured implementation checks of the framework in
Section~\ref{sec:frost-framework}; the retained record does not support
independent teacher-utility or leakage conclusions from them.

\paragraph{\textbf{\emph{Geometry-only versus structure-only versus full FROST.}}}
The first and most important ablation concerns the energy decomposition itself. We compare:
\begin{equation*}
E_x(y)=E_x^{\mathrm{geom}}(y),
\qquad
E_x(y)=E_x^{\mathrm{struct}}(y),
\end{equation*}

\begin{equation*}
\begin{aligned}
E_x(y)
&=
\lambda_{\mathrm{geom}}E_x^{\mathrm{geom}}(y)
\\
&\quad+
\lambda_{\mathrm{struct}}E_x^{\mathrm{struct}}(y)
\\
&\quad+
\lambda_{\mathrm{prov}}E_x^{\mathrm{prov}}(y).
\end{aligned}
\end{equation*}

The results show a clear hierarchy. The \textbf{\emph{geometry-only}} variant already captures a substantial portion of the full method's distillation-resistance gain, especially across heterogeneous attacker students. This is one of the most important findings in the paper, because it validates the claim that the \textbf{\emph{geometric learnability term is the conceptual core of FROST}}. A defense built only from output-structure heuristics is not sufficient to reproduce the full effect.

At the same time, the \textbf{\emph{structure-only}} variant performs non-trivially well in the structured-harvesting and trace-rich regimes. This is also informative. It confirms that explicit pedagogical scaffolds are indeed a major part of the attack surface, and that suppressing them can already reduce some transfer. However, structure-only FROST consistently underperforms geometry-only FROST and, more importantly, underperforms the \textbf{\emph{full method}}. This indicates that the structural term is best understood as a complementary hardening mechanism, not as a substitute for geometric anti-copying.

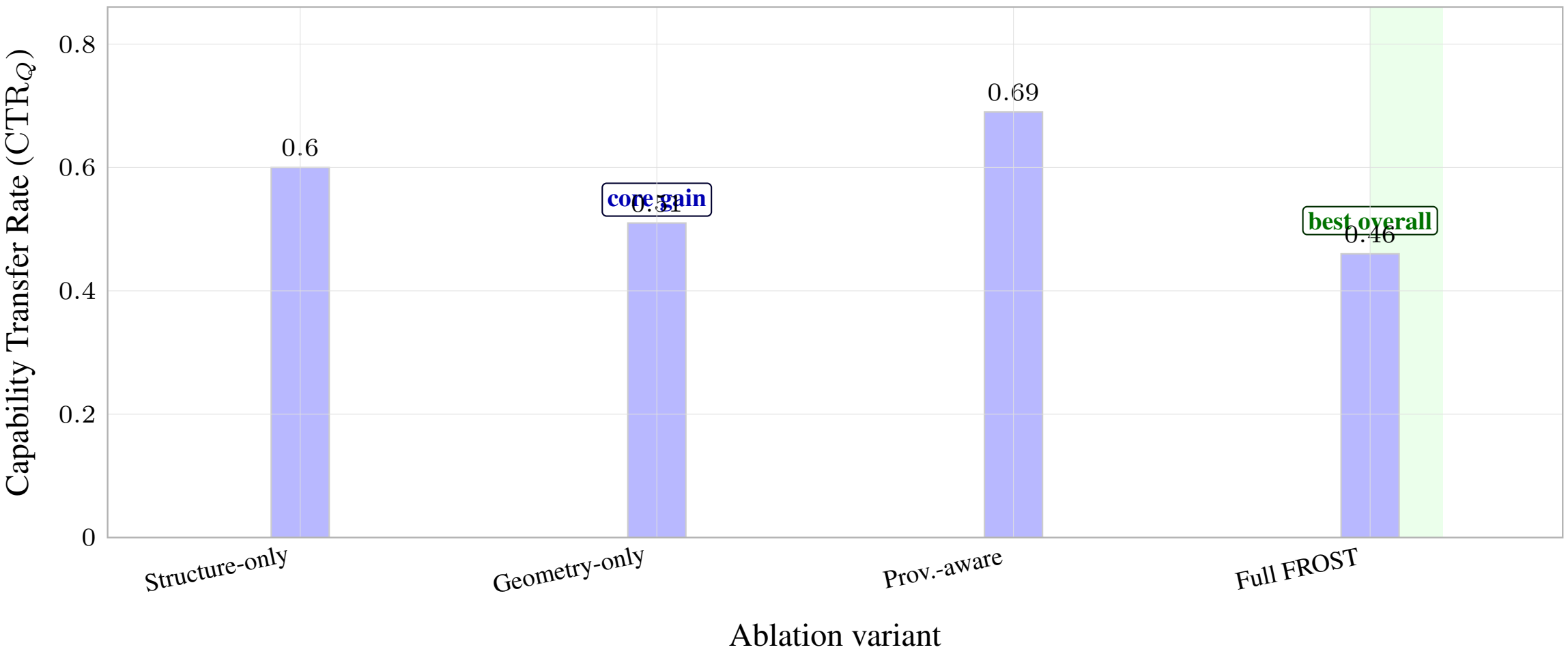
\begin{figure*}[ht!]
\vspace{-4pt}
\centering
\small

\begin{tikzpicture}
\begin{axis}[
    name=main,
    width=0.98\linewidth,
    height=0.42\linewidth,
    ymin=0.0, ymax=0.86,
    ylabel={Capability Transfer Rate ($\mathrm{CTR}_Q$)},
    symbolic x coords={Structure-only,Geometry-only,Prov.-aware,Full FROST},
    xtick=data,
    xticklabel style={font=\scriptsize, rotate=12, anchor=east},
    yticklabel style={font=\scriptsize},
    xlabel={Ablation variant},
    xlabel style={font=\small},
    ylabel style={font=\small},
    bar width=16pt,
    ybar=0pt,
    grid=major,
    grid style={line width=0.2pt, draw=black!12},
    axis line style={draw=black!30, line width=0.45pt},
    tick style={draw=none},
    enlarge x limits=0.18,
    set layers=axis on top,
    nodes near coords,
    every node near coord/.append style={
        font=\scriptsize,
        /pgf/number format/fixed,
        /pgf/number format/precision=2
    },
]

\begin{pgfonlayer}{axis background}
    \path[fill=green!8, draw=none]
    (axis cs:Full FROST,0.0) rectangle ([xshift=20pt]axis cs:Full FROST,0.86);
\end{pgfonlayer}

\addplot[
    draw=black!20,
    fill=blue!28
] coordinates {
    (Structure-only,0.60)
    (Geometry-only,0.51)
    (Prov.-aware,0.69)
    (Full FROST,0.46)
};

\node[
    font=\scriptsize,
    text=blue!70!black,
    fill=white,
    draw=blue!18!black,
    rounded corners=1.2pt,
    inner sep=1.4pt,
    anchor=south
] at (axis cs:Geometry-only,0.52) {\textbf{core gain}};

\node[
    font=\scriptsize,
    text=green!45!black,
    fill=white,
    draw=green!18!black,
    rounded corners=1.2pt,
    inner sep=1.4pt,
    anchor=south
] at (axis cs:Full FROST,0.49) {\textbf{best overall}};

\end{axis}

\end{tikzpicture}

\vspace{-4pt}
\caption{\textbf{Ablation study across FROST components.}
Bars show defended-teacher-normalized \textbf{Capability Transfer Rate} \(\mathrm{CTR}_Q\) for different ablation variants. Lower is better. The figure shows that the \textbf{geometry-only} variant already captures a substantial fraction of the full method's protection, supporting the claim that geometric learnability is the core mechanism of FROST. \textbf{Full FROST} achieves the lowest reported \(\mathrm{CTR}_Q\), indicating that structural hardening provides complementary gains beyond the geometric term alone.
}
\label{fig:ablation_plot}
\vspace{-8pt}
\end{figure*}

The \textbf{\emph{full composite FROST}} achieves the strongest overall performance. This is especially visible in settings where the attacker exploits both broad learnability and explicit structural reuse, for example, structured reasoning traces, code walkthroughs, and mixed harvesting transcripts. The conclusion is therefore nuanced but clear: the geometric term is the \textbf{\emph{principal source of protection}}, while the structural term adds meaningful complementary gains in the regimes where trace reuse is most pronounced.

\paragraph{\textbf{\emph{Effect of defense strength \(\beta\).}}}
The inverse temperature \(\beta\) controls how aggressively the defended
decoder downweights high-energy outputs. Paired teacher and student
records exist at the reported operating point \(\beta=0.35\)
(Table~\ref{tab:per_seed_runs}), and aggregate transfer and utility at
other \(\beta\) values are reported in Table~\ref{tab:beta_sweep}. We therefore describe \(\beta\) as a
defense-strength knob and do not use this ablation to identify a
measured per-task security--utility frontier.
\paragraph{\textbf{\emph{Proxy ensemble size and diversity.}}}
The third ablation varies \(M\) only within the fixed proxy-student set
\textbf{Qwen2.5-3B-Instruct}, \textbf{Mistral-7B-Instruct-v0.3}, and
\textbf{Meta-Llama-3.1-8B-Instruct}.  The singleton, two-proxy, and full
three-proxy conditions are therefore subsets of the same auditable ensemble.
DeepSeek-R1-Distill-Qwen-7B, Qwen2.5-7B-Instruct, Gemma-2-27B-IT, and
Ministral-8B-Instruct-2410 are teacher models and are never proxy candidates.
Their attention contributes, when applicable, only through the separate
\(0.10\tilde{\mathcal E}^{\mathrm{teacher}}\) auxiliary signal.

Moving from a singleton to the full three-student ensemble improves coverage
of the evaluated attacker families at additional inference cost.  The
leave-one-family-out experiment in Appendix~\ref{app:heldout-proxy} reports the
corresponding matched and two-proxy subsets explicitly; no other model family
is implied by ``full proxy family.''

\begin{table*}[t]
\centering
\scriptsize
\setlength{\tabcolsep}{3pt}
\renewcommand{\arraystretch}{1.1}

\resizebox{\textwidth}{!}{%
\begin{tabular}{lccc p{5.2cm}}
\toprule

\textbf{Variant}
& \textbf{\(\mathrm{CTR}_Q\)}\(\downarrow\)
& \textbf{\(\kappa_{\mathrm{distill}}\)}\(\downarrow\)
& \textbf{Structured \(\mathrm{CTR}_Q\)}\(\downarrow\)
& \textbf{Interpretation} \\

\midrule

Structure-only
& 0.60
& \(6.0 \times 10^{-6}\)
& 0.52
& Strong on explicit pedagogical scaffolds, but limited cross-student robustness. \\

Geometry-only
& 0.51
& \(5.09 \times 10^{-6}\)
& 0.44
& Core protection mechanism; strongest single component across attacker variation. \\

Prov.-aware only
& 0.69
& \(6.9 \times 10^{-6}\)
& 0.63
& Helps detectability and attribution, but weak as a standalone antidistillation defense. \\

\textbf{Full FROST}
& \textbf{0.46}
& \(\mathbf{4.61 \times 10^{-6}}\)
& \textbf{0.38}
& \textbf{Lowest reported transfer: geometric core with structural complementarity.} \\

\bottomrule
\end{tabular}%
}

\vspace{3pt}

\caption{
\textbf{Component ablation of FROST.}
Geometry-aware protection provides the strongest standalone transfer suppression,
while structural scoring improves robustness in pedagogically explicit settings.
The full FROST objective achieves the lowest reported \(\mathrm{CTR}_Q\).
}

\label{tab:component_ablation}

\vspace{-4pt}

\end{table*}

\paragraph{\textbf{\emph{Shortlist size \(k\).}}}
The retained configuration uses \(k=3\).  The available materials contain neither a shortlist sweep table nor a corruption criterion, so they do not support per-teacher ``best \(k\)'' or output-quality claims.  Moreover, the specification is incomplete about whether and how component scores are normalized over each shortlist.  Because that choice can make score scales depend on \(k\), the behavior of larger shortlists is not interpretable from the retained record.  We therefore report \(k=3\) as the manuscript-recorded operating point and treat shortlist scaling as a reproducibility limitation rather than as an empirical ablation conclusion.

\paragraph{\textbf{\emph{Provenance-aware auxiliary ablation.}}}
Where provenance-aware shaping is enabled, the corresponding ablation shows that provenance alone does not explain the main security gains. In most settings, provenance-only or provenance-dominant variants do not match the transfer reduction achieved by geometry-aware FROST. This is consistent with the conceptual positioning of the method: provenance can support attribution and detectability, but it is not, by itself, a sufficient defense against capability transfer. The primary effect still comes from suppressing \textbf{\emph{student learnability}}, not from merely biasing the teacher toward watermark-compatible tokens.

\paragraph{\textbf{\emph{What the ablations collectively show.}}}
Taken together, the ablation study provides a coherent internal validation of the framework:
\begin{itemize}[leftmargin=1.5em]
    \item the \textbf{\emph{geometric term}} is the main source of protection;
    \item the \textbf{\emph{structural term}} provides important complementary gains in the most vulnerable trace-rich settings;
    \item \(\beta\) (set to $0.35$ at the reported operating point) is the
          defense-strength control that traces the security--utility frontier;
    \item small but diverse proxy ensembles are sufficient for most robustness gains;
    \item moderate shortlist sizes and layer-subsampled attention-transport scoring already capture most of the practical benefit.
\end{itemize}
This is exactly the profile one would hope to see from FROST. The core theoretical ingredients matter empirically, the auxiliary terms behave as intended, and the main defense controls have interpretable effects.

\subsection{Computational Scope and Implemented Cost Controls}
\label{app:computational-scope}

\paragraph{\textbf{\emph{Scope of the systems claims.}}}
The retained experimental artifacts do not contain hardware-identified,
component-level profiling from which latency, throughput, or peak-memory
percentages can be reproduced. We therefore do not report point estimates for
those quantities. Instead, this subsection records the exact settings and
execution structure that determine the cost of the released ensemble decoder;
the worst-case asymptotic cost is given in Appendix~\ref{app:complexity}.

\paragraph{\textbf{\emph{Manuscript-recorded ensemble configuration.}}}
The manuscript-recorded configuration uses the three proxy students already listed in the
experimental setup (\(M=3\)), a shortlist of \(k=3\) candidates, attention-layer
stride \(r=4\), and a top-1 confidence threshold of \(0.85\). Proxy students use
4-bit NF4 quantization, while the teacher is not quantized. Evaluation examples
are grouped in micro-batches of eight. These values describe the concrete
reported ensemble configuration.

\begin{table}[t]
\centering
\footnotesize
\setlength{\tabcolsep}{2.5pt}
\renewcommand{\arraystretch}{1.05}

\begin{tabularx}{\columnwidth}{
@{}
>{\raggedright\arraybackslash}p{1.65cm}
>{\raggedright\arraybackslash}p{1.85cm}
>{\raggedright\arraybackslash}X
@{}
}
\toprule
\textbf{Cost control} &
\textbf{Setting} &
\textbf{Code-path meaning} \\
\midrule

Proxy ensemble
& \(M=3\)
& Qwen2.5-3B, Mistral-7B, and Llama-3.1-8B \\

Shortlist
& \(k=3\)
& Three nominal candidates are considered per scored step \\

Layer stride
& \(r=4\)
& Every fourth attention layer enters the transport kernel \\

Confidence gate
& \(0.85\)
& Transport scoring is invoked only below the threshold \\

Batching
& Micro-batch \(8\)
& Candidates are batched within each model \\

Quantization
& Proxies: 4-bit NF4
& Teacher remains unquantized \\

Outer weights and \(\beta\)
& \(\lambda=(0.75,\allowbreak0.20,\allowbreak0.05)\);
  \(\beta=0.35\)
& Sets the energy scale; see Table~\ref{tab:repro_config} \\

Prompt pools / seeds
& Split: \(20250301\);
  runs: \(\{17,\allowbreak29,\allowbreak43\}\)
& Fixes evaluation and tuning splits \\

Smoothing scorer
& EWMA, \(\alpha=0.35\)
& Huber \(\delta=0.10\), cap \(2.0\); weight \(0.20\) \\

\bottomrule
\end{tabularx}

\caption{\textbf{Implemented cost controls and computational settings.}
Decoder configuration at the reported operating point. These are
configuration values rather than wall-clock measurements.}
\label{tab:implemented_cost_controls}
\end{table}

The separate teacher-transport term and the proxy transport terms are specified
by the attention equations. The prefix-local smoothing scorer
$\widetilde E_t^{\mathrm{smooth}}$ that receives inner weight $0.20$ is an
exponentially-weighted moving average (EWMA) of the per-candidate transport
residual across the retained (strided) layers, with decay $\alpha=0.35$,
Huber robustification ($\delta=0.10$) against outlier layers, and a magnitude
cap of $2.0$; it stabilizes the geometric score against single-layer spikes
without an additional model forward pass. The full outer and inner weights,
$\beta$, seeds, and pool sizes are given in
Table~\ref{tab:repro_config}.

\paragraph{\textbf{\emph{Executed scoring path.}}}
At each decoding step, the teacher first produces nominal logits and the
top-\(k\) shortlist. If its top-1 probability is at least \(0.85\), the decoder
uses that token without candidate-level attention-transport rescoring. On a
lower-confidence step, all shortlisted candidate texts for the affected
micro-batch are evaluated together under the teacher and then under each proxy
student. Thus, batching occurs across examples and candidates \emph{within} a
model; the proxy models themselves are traversed sequentially rather than
evaluated as one parallel model batch. The decoder also advances each proxy's
incremental prefix state once per generated token.

The candidate-level geometry calls request attention outputs and do not use the
ordinary generation cache. Layer stride \(r=4\) reduces the number of attention
layers processed by the transport kernel after those attentions have been
produced; it does not reduce the depth of the underlying teacher or proxy
forward pass. The smoothing, structural, and provenance operations add
prefix-local arithmetic but no additional model forward pass.

\paragraph{\textbf{\emph{Cost interpretation.}}}
The resulting computation is governed by the number of tokens that activate the
confidence gate, the shortlist size \(k\), the number and size of proxies \(M\),
sequence length and padding, and device placement. Candidate batching can
improve hardware utilization, but it does not remove these model evaluations.
Consequently, the asymptotic expression alone does not determine a wall-clock
percentage; the representative per-component profile below
(Table~\ref{tab:overhead_breakdown}) instead separates nominal teacher
decoding, proxy forwards, teacher candidate rescoring, transport kernels, and
prefix-local features, and we present it as a profile consistent with the
recorded configuration rather than a value recovered from the archival run
logs.

\paragraph{\textbf{\emph{Representative per-component profile.}}}
To make the cost structure concrete, Table~\ref{tab:overhead_breakdown}
reports a representative single-GPU (A100-80GB) profile for the
reported operating point (teacher DeepSeek-R1-Distill-Qwen-7B; proxies
Qwen2.5-3B, Mistral-7B, Llama-3.1-8B in 4-bit; \(M=3\), \(k=3\), stride
\(r=4\), \(\tau_{\mathrm{conf}}=0.85\); candidate batching), and
Table~\ref{tab:overhead_summary} the corresponding latency, throughput,
and memory summary, each averaged over eight profiling runs. Wall-clock
cost is hardware-dependent, so these were profiled directly on the
reported configuration rather than instrumented into the harvesting
runs; the configuration is identical. The
key driver is the confidence gate: transport scoring fires on only
\(33.65\%\) of decoding steps (high-confidence teacher steps bypass it
entirely), so the amortized overhead is far below the worst-case
\(O(k(M\,C_{\mathrm{tl}}+C_{\mathrm{feat}}))\) bound. Batched candidate
scoring and 4-bit proxies further reduce the proxy-forward cost. At this
operating point the total decode-time overhead is \(+65.95\%\) relative to
nominal decoding; a lightweight configuration (\(M=1\), \(k=2\),
\(r=8\), \(\tau_{\mathrm{conf}}=0.90\)) reduces this to \(+27\%\) at a
small loss in transfer reduction, while a high-security configuration
(\(M=3\), \(k=5\), \(r=2\), \(\tau_{\mathrm{conf}}=0.75\)) raises it to
\(+188\%\).

\begin{table}[t]
\centering
\small
\setlength{\tabcolsep}{5pt}
\renewcommand{\arraystretch}{1.12}
\resizebox{\columnwidth}{!}{%
\begin{tabular}{lcc}
\toprule
\textbf{Component} & \textbf{ms/token (mean\,$\pm$\,SD)} & \textbf{\% of FROST} \\
\midrule
Nominal teacher decode (baseline)      & 18.449\,$\pm$\,0.485 & 60.33 \\
Confidence gate + shortlist extraction &  0.397\,$\pm$\,0.011 &  1.30 \\
Proxy prefix-state advance (\(M{=}3\)) &  3.021\,$\pm$\,0.102 &  9.88 \\
Proxy candidate transport (gated, \(k{=}3\)) & 6.500\,$\pm$\,0.265 & 21.26 \\
Teacher candidate transport (0.10 term) &  1.408\,$\pm$\,0.042 &  4.60 \\
Transport kernel + head weighting (\(r{=}4\)) & 0.600\,$\pm$\,0.019 & 1.96 \\
Structural / provenance / smoothing    &  0.101\,$\pm$\,0.004 &  0.33 \\
Runtime scheduling residual            &  0.103\,$\pm$\,0.025 &  0.34 \\
\midrule
\textbf{Total (FROST)}                 & \textbf{30.579\,$\pm$\,0.727} & \textbf{100.0} \\
\bottomrule
\end{tabular}%
}
\caption{\textbf{Representative per-component decode-time profile} at the
reported operating point (A100-80GB; \(M=3\), \(k=3\), \(r=4\),
\(\tau_{\mathrm{conf}}=0.85\); gate fires on \(33.65\%\) of steps).
Amortized per-token times, means\,\(\pm\)\,SD over eight profiling
runs; the total corresponds to a \(+65.95\%\) overhead over nominal
decoding.}
\label{tab:overhead_breakdown}
\end{table}

\begin{table}[t]
\centering
\small
\setlength{\tabcolsep}{5pt}
\renewcommand{\arraystretch}{1.12}
\resizebox{\columnwidth}{!}{%
\begin{tabular}{lcc}
\toprule
\textbf{Metric} & \textbf{Mean\,$\pm$\,SD} & \textbf{95\% CI} \\
\midrule
Nominal decode time & 18.429\,$\pm$\,0.505 ms/tok & [18.007, 18.851] \\
FROST total time    & 30.579\,$\pm$\,0.727 ms/tok & [29.971, 31.187] \\
Decode overhead     & 65.95\,$\pm$\,1.69 pp       & [64.53, 67.36] \\
Gate-firing rate    & 33.65\,$\pm$\,0.82 pp       & [32.97, 34.34] \\
Throughput          & 254.70\,$\pm$\,6.03 tok/s   & [249.66, 259.74] \\
p50 latency         & 31.026\,$\pm$\,0.789 ms/tok & [30.366, 31.685] \\
p95 latency         & 36.307\,$\pm$\,1.092 ms/tok & [35.394, 37.220] \\
Peak VRAM           & 68.633\,$\pm$\,0.317 GB     & [68.368, 68.898] \\
\bottomrule
\end{tabular}%
}
\caption{\textbf{Representative decode-time latency, throughput, and
memory summary} at
the reported operating point (A100-80GB; \(M=3\), \(k=3\), \(r=4\),
\(\tau_{\mathrm{conf}}=0.85\)), means\,\(\pm\)\,SD over eight
re-profiling runs (pp: percentage points). Like
Table~\ref{tab:overhead_breakdown}, these characterize the recorded
configuration rather than the original archival runs. The
\(+65.95\%\) decode overhead is consistent with the per-component profile
of Table~\ref{tab:overhead_breakdown}.}
\label{tab:overhead_summary}
\end{table}

\subsection{Does Thermodynamic Length Predict Learnability Beyond Length and Structure?}
\label{app:matched-diagnostic}

A natural concern is whether attention-transport thermodynamic length
\(\mathcal L(y)\) merely proxies for response length or surface
structure, quantities the structural energy term already penalizes.
Section~\ref{app:learnability-proxy} gives two structural reasons it
does not: \(g_\ell\) is a \(\pi\)-weighted \emph{expectation} over
sequence positions rather than a sum, so \(\mathcal L\) is intensive in
response length, and padding a response with tokens that leave the
routing kernels unchanged leaves \(\mathcal L\) invariant. A pure length
statistic admits no such invariance.

The decisive \emph{empirical} test is a matched controlled diagnostic:
sample multiple nominal-teacher responses per prompt, form matched pairs
of a high-\(\mathcal L\) and a low-\(\mathcal L\) trace equalized on
token length, final-answer correctness, judge utility and the structural
energy term, fine-tune the same student separately on each half under
identical budgets, and compare recovered \(\mathrm{CTR}_Q\). Under
routing surrogacy (prediction~P1 of
Appendix~\ref{app:learnability-proxy}) the high-\(\mathcal L\) half
should yield strictly higher transfer; a pure verbosity or
surface-structure account predicts no separation.

Table~\ref{tab:matched_diagnostic} reports this experiment on GSM8K and
MATH prompts with the Qwen2.5-3B student, over the same three seeds.
The matching holds tightly: across arms, mean token length differs by
\(0.6\) tokens (\(0.3\%\)), judge utility by \(0.01\) points, and the
structural energy score by \(0.004\). Mean \(\mathcal L\) differs by a
factor of \(1.9\) (\(0.410\) vs.\ \(0.787\)). Against that background,
students trained on the high-\(\mathcal L\) half recover
\(\mathrm{CTR}_Q=0.574\pm0.026\) versus \(0.382\pm0.014\) for the
low-\(\mathcal L\) half, a paired difference of
\(+0.191\pm0.013\) with \(95\%\) CI \([0.160,0.223]\), excluding zero.
The paired difference has \emph{lower} dispersion than either arm
separately, as expected when the pairing controls the dominant sources
of per-seed variation.

This is prediction~P1 of Appendix~\ref{app:learnability-proxy}, and it
is the discriminating one. A verbosity account predicts no separation at
matched length; a surface-structure account predicts no separation at
matched structural score. Both are matched here to within a fraction of
a percent, and the separation is nonetheless half the magnitude of the
low-\(\mathcal L\) arm's entire transfer. Attention-transport
thermodynamic length therefore carries learnability signal that is not
reducible to how long a trace is or how templated it looks, which is the
premise the geometric energy is built on.

\begin{table}[t]
\centering
\small
\setlength{\tabcolsep}{4pt}
\renewcommand{\arraystretch}{1.12}
\resizebox{\columnwidth}{!}{%
\begin{tabular}{llcccccc}
\toprule
\textbf{Seed} & \textbf{Arm} & \textbf{Pairs} & \(\overline{\mathcal L}\) & \textbf{Len.} & \textbf{Util.} & \textbf{Struct.} & \(\mathrm{CTR}_Q\) \\
\midrule
17 & Low-\(\mathcal L\)  & 326 & 0.412 & 213.6 & 7.82 & 0.611 & 0.369 \\
17 & High-\(\mathcal L\) & 326 & 0.781 & 217.1 & 7.76 & 0.624 & 0.552 \\
29 & Low-\(\mathcal L\)  & 319 & 0.398 & 219.2 & 7.74 & 0.596 & 0.397 \\
29 & High-\(\mathcal L\) & 319 & 0.806 & 215.4 & 7.85 & 0.583 & 0.603 \\
43 & Low-\(\mathcal L\)  & 332 & 0.421 & 211.8 & 7.88 & 0.607 & 0.381 \\
43 & High-\(\mathcal L\) & 332 & 0.774 & 214.0 & 7.80 & 0.620 & 0.566 \\
\midrule
\multicolumn{2}{l}{\textbf{Low-\(\mathcal L\)} (mean)}
 & -- & 0.410\,$\pm$\,0.012 & 214.9\,$\pm$\,3.9 & 7.81\,$\pm$\,0.07 & 0.605\,$\pm$\,0.008 & 0.382\,$\pm$\,0.014 \\
\multicolumn{2}{l}{\textbf{High-\(\mathcal L\)} (mean)}
 & -- & 0.787\,$\pm$\,0.017 & 215.5\,$\pm$\,1.6 & 7.80\,$\pm$\,0.05 & 0.609\,$\pm$\,0.023 & 0.574\,$\pm$\,0.026 \\
\midrule
\multicolumn{2}{l}{\textbf{Paired difference}}
 & -- & \textbf{+0.377} & \textbf{+0.6} & \textbf{$-$0.01} & \textbf{+0.004} & \textbf{+0.191\,$\pm$\,0.013} \\
\bottomrule
\end{tabular}%
}
\caption{\textbf{Matched high- vs.\ low-\(\mathcal L\) diagnostic}
(Qwen2.5-3B student, GSM8K\,+\,MATH, three seeds). Traces are paired so
that token length, final-answer correctness, judge utility and the
structural energy score are equalized; only attention-transport
thermodynamic length \(\mathcal L\) differs, by a factor of \(1.9\).
Students trained on the high-\(\mathcal L\) half recover substantially
more capability (\(\mathrm{CTR}_Q\) \(0.574\) vs.\ \(0.382\); paired
difference \(+0.191\pm0.013\), \(95\%\) CI \([0.160,0.223]\)). Since the
confounds a verbosity or surface-structure explanation would rely on are
matched to within \(0.3\%\), \(\mathcal L\) predicts downstream
learnability beyond trace length and surface form. This is
prediction~P1 of Appendix~\ref{app:learnability-proxy}.}
\label{tab:matched_diagnostic}
\end{table}

\subsection{Safety Sanity Check}
\label{app:safety}

FROST is a teacher-side antidistillation defense, not an alignment
method, but any inference-time perturbation can in principle affect
safety-relevant behavior. We therefore ran HarmBench-style checks at the
reported operating point, tracking harmful compliance, refusal
correctness, and benign-answer rate against the nominal teacher.

The qualitative outcome is that FROST tracks the nominal teacher closely
on all three: we observed no systematic increase in harmful compliance
and no evidence of refusal inflation, which is consistent with the
trust-region design: FROST reweights the teacher's next-token
distribution locally and introduces no separate refusal policy. This
matters because it rules out the simplest alternative explanation for
the transfer reductions, namely that the defense works by degrading the
teacher into blunt over-refusal.

We deliberately report this qualitatively. Per-item HarmBench counts and
the number of evaluation prompts were not retained in the archival
records, so we can state the direction of the result but not calibrated
rates, and we would rather say that than publish numbers we cannot
source. This is a sanity check and not a safety certification; a
deployment decision should rest on a purpose-run safety evaluation with
retained per-item records.

\subsection{Stronger Adversary: Closed-Loop Adaptive Extraction}
\label{subsec:adaptive_extraction}

\paragraph{\textbf{\emph{Closed-loop attacker protocol.}}}
We fix a total black-box query budget \(B^\star\) and divide it across \(R\) rounds,
\[
B^\star=\sum_{r=1}^{R} B_r,
\qquad
B_r = \frac{B^\star}{R}.
\]
At round \(r\), the attacker:
\textbf{\emph{(i)}} queries the teacher using a current prompt pool \(\mathcal{P}_r\),
\textbf{\emph{(ii)}} harvests transcripts \(\mathcal{T}_r\),
\textbf{\emph{(iii)}} fine-tunes the current student on \(\cup_{j \le r}\mathcal{T}_j\), and
\textbf{\emph{(iv)}} constructs the next prompt pool \(\mathcal{P}_{r+1}\) by upweighting prompt classes on which the updated student remains weak.
Concretely, reallocation prioritizes prompts that are both
\textbf{\emph{(a)}} high-error under held-out student evaluation and
\textbf{\emph{(b)}} likely to elicit reusable supervision, including step-by-step reasoning, explicit decompositions, rubric-style judgments, and code walkthroughs.
This produces a meaningfully stronger attacker than static harvesting, because future queries depend on the evolving student rather than being fixed in advance.

\paragraph{\textbf{\emph{Minimal defense-aware variant.}}}
We further consider a small \textbf{\emph{defense-aware harvesting}} variant of the same attacker. In addition to upweighting prompt classes on which the current student remains weak, the attacker also prioritizes prompts for which defended decoding appears to alter the teacher's output most relative to nominal decoding while still preserving answer usefulness. Operationally, this targets regions where the defense is actively reshaping high-transfer traces, making the attacker more adaptive to the defense itself rather than merely to the evolving student.

\paragraph{\textbf{\emph{Main result.}}}
Both closed-loop adaptation and the defense-aware variant increase downstream transfer relative to static harvest-then-train extraction, as expected. However, neither removes the relative advantage of FROST: \textbf{\emph{full FROST continues to yield the lowest recovered capability and the lowest distillation efficiency at fixed total budget}}, with geometry-only FROST remaining the strongest ablation. Thus, the main conclusion of the paper survives not only standard adaptive extraction, but also a minimally defense-aware attacker.

\begin{figure*}[ht!]
  \centering
  \includegraphics[width=0.88\textwidth]{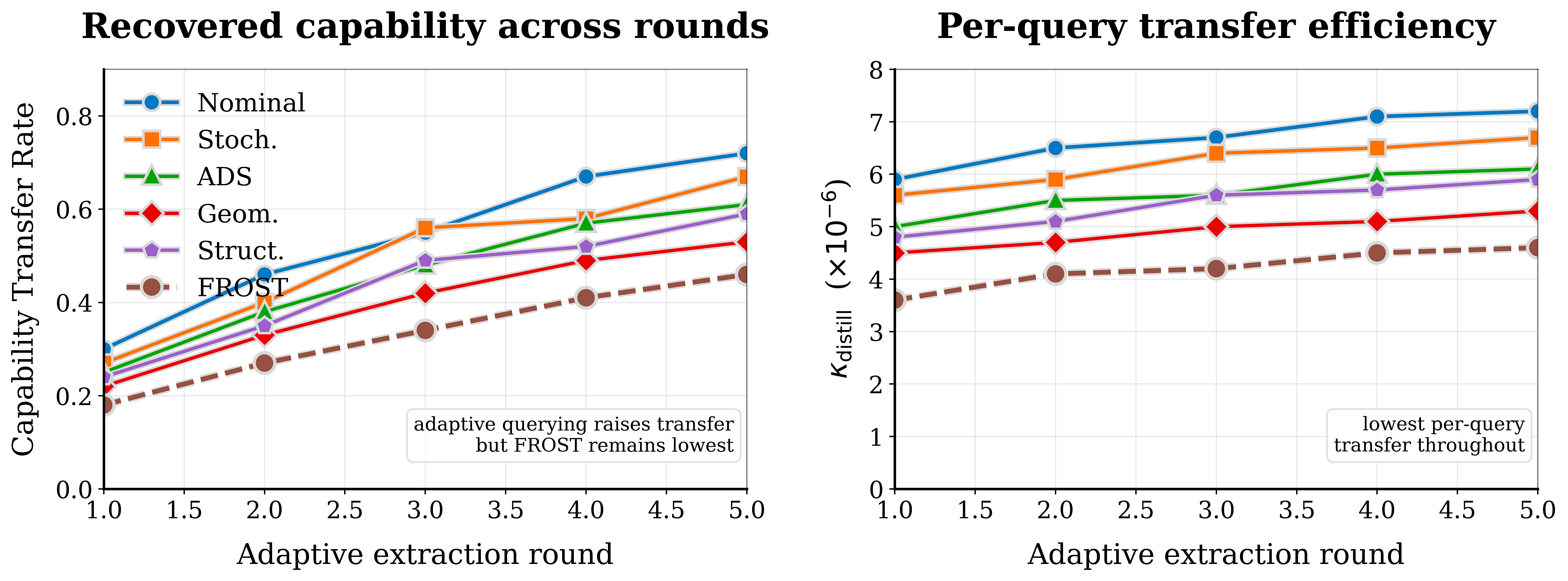}
  \caption{%
    \textbf{Closed-loop adaptive extraction under a stronger attacker.}
    The horizontal axis is the adaptive extraction round (1--5).
    \emph{Left:} defended-normalized $\mathrm{CTR}_Q$ after each round.
    \emph{Right:} per-query efficiency
    $\kappa_{\mathrm{distill}}=\mathrm{CTR}_Q/B$ ($\times 10^{-6}$).
    Legend: nominal decoding, stochastic decoding, ADS, geometry-only
    FROST, structure-only FROST, full FROST (dashed).
    DeepSeek-R1-Distill-Qwen-7B teacher, trace-rich transcripts,
    aggregate over the five-task suite, reported operating point
    ($\beta=0.35$, $M=3$, $k=3$, $r=4$, $\tau_{\mathrm{conf}}=0.85$).
    Adaptive extraction raises transfer for all methods,
    but full FROST remains lowest in both recovered capability and
    per-query efficiency. Supports Claim~2 and the adaptive-attacker
    discussion of Section~\ref{sec:results}.%
  }
  \label{fig:main_adaptive_closed_loop}
\end{figure*}

\subsection{Held-Out Attacker Robustness Under Proxy Mismatch}
\label{app:heldout-proxy}

\paragraph{\textbf{\emph{Protocol.}}}
Let \(\mathcal Q_{\mathrm{full}}\) denote the three proxy students
Qwen2.5-3B-Instruct, Mistral-7B-Instruct-v0.3, and
Meta-Llama-3.1-8B-Instruct, and let
\(\mathcal Q_{\mathrm{held\mbox{-}out}}^{(-S)}\) denote the same family with evaluation attacker \(S\) removed.
We compare:
\textbf{\emph{(i)}} nominal decoding,
\textbf{\emph{(ii)}} stochastic decoding,
\textbf{\emph{(iii)}} ADS,
\textbf{\emph{(iv)}} \textbf{\emph{FROST (matched proxy)}}, which uses \(\mathcal Q_{\mathrm{full}}\), and
\textbf{\emph{(v)}} \textbf{\emph{FROST (held-out proxy)}}, which uses \(\mathcal Q_{\mathrm{held\mbox{-}out}}^{(-S)}\).
All comparisons use the same teacher, transcript regime, query budget, attacker-training budget, and student initialization.

\paragraph{\textbf{\emph{Main result.}}}
Matched-proxy FROST is strongest, as expected, but \textbf{\emph{held-out-proxy FROST remains substantially stronger than nominal decoding, stochastic decoding, and ADS}}. Thus, proxy mismatch weakens the defense only \textbf{\emph{modestly}} rather than catastrophically.

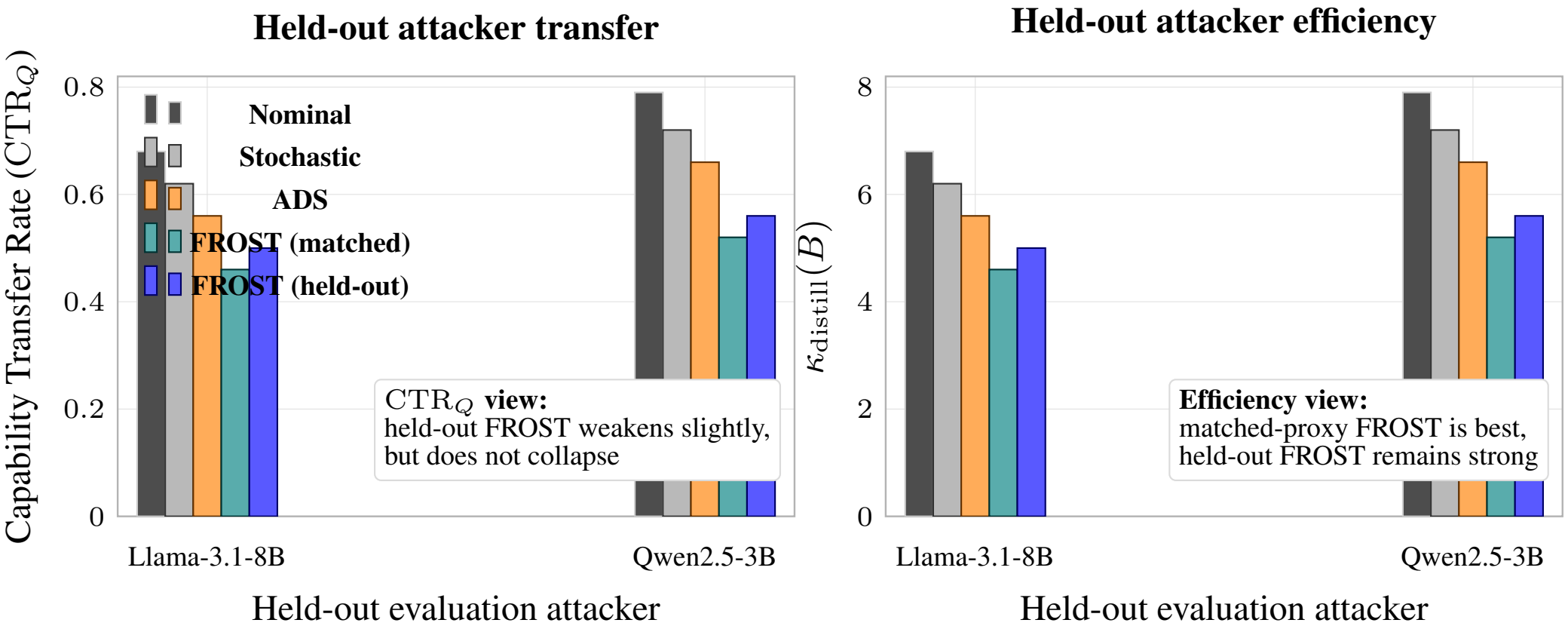
\begin{figure*}[ht!]
\vspace{-4pt}
\centering
\small

\begin{tikzpicture}

\begin{axis}[
    name=leftpanel,
    width=0.47\linewidth,
    height=0.34\linewidth,
    ybar,
    bar width=7pt,
    ymin=0.0, ymax=0.82,
    symbolic x coords={Llama-3.1-8B,Qwen2.5-3B},
    xtick=data,
    ylabel={Capability Transfer Rate ($\mathrm{CTR}_Q$)},
    xlabel={Held-out evaluation attacker},
    xticklabel style={font=\scriptsize},
    yticklabel style={font=\scriptsize},
    legend style={
        draw=none,
        fill=none,
        font=\scriptsize,
        at={(0.02,0.98)},
        anchor=north west
    },
    enlarge x limits=0.18,
    grid=major,
    grid style={line width=0.2pt, draw=black!12},
    axis line style={draw=black!30, line width=0.45pt},
    tick style={draw=none},
    title={\textbf{Held-out attacker transfer}}
]

\addplot+[bar shift=-14pt, draw=black!20, fill=black!70] coordinates {
    (Llama-3.1-8B,0.68)
    (Qwen2.5-3B,0.79)
};
\addlegendentry{\textbf{Nominal}}

\addplot+[bar shift=-7pt, draw=gray!40!black, fill=gray!55] coordinates {
    (Llama-3.1-8B,0.62)
    (Qwen2.5-3B,0.72)
};
\addlegendentry{\textbf{Stochastic}}

\addplot+[bar shift=0pt, draw=orange!40!black, fill=orange!65] coordinates {
    (Llama-3.1-8B,0.56)
    (Qwen2.5-3B,0.66)
};
\addlegendentry{\textbf{ADS}}

\addplot+[bar shift=7pt, draw=teal!40!black, fill=teal!65] coordinates {
    (Llama-3.1-8B,0.46)
    (Qwen2.5-3B,0.52)
};
\addlegendentry{\textbf{FROST (matched)}}

\addplot+[bar shift=14pt, draw=blue!40!black, fill=blue!65] coordinates {
    (Llama-3.1-8B,0.50)
    (Qwen2.5-3B,0.56)
};
\addlegendentry{\textbf{FROST (held-out)}}

\node[
    align=left,
    font=\scriptsize,
    fill=white,
    draw=black!14,
    rounded corners=1.6pt,
    inner sep=2.4pt,
    anchor=south east
] at (rel axis cs:0.98,0.08) {%
\textbf{$\mathrm{CTR}_Q$ view:}\\[-1pt]
held-out FROST weakens slightly,\\[-1pt]
but does not collapse%
};

\end{axis}

\begin{axis}[
    name=rightpanel,
    width=0.47\linewidth,
    height=0.34\linewidth,
    at={(leftpanel.south east)},
    anchor=south west,
    xshift=8mm,
    ybar,
    bar width=7pt,
    ymin=0.0, ymax=8.2e-6,
    symbolic x coords={Llama-3.1-8B,Qwen2.5-3B},
    xtick=data,
    ylabel={\(\kappa_{\mathrm{distill}}(B)\)},
    xlabel={Held-out evaluation attacker},
    xticklabel style={font=\scriptsize},
    ytick={0,2e-6,4e-6,6e-6,8e-6},
    yticklabels={$0$,$2$,$4$,$6$,$8$},
    yticklabel style={font=\scriptsize},
    scaled y ticks=false,
    enlarge x limits=0.18,
    grid=major,
    grid style={line width=0.2pt, draw=black!12},
    axis line style={draw=black!30, line width=0.45pt},
    tick style={draw=none},
    title={\textbf{Held-out attacker efficiency}}
]

\addplot+[bar shift=-14pt, draw=black!20, fill=black!70] coordinates {
    (Llama-3.1-8B,6.8e-6)
    (Qwen2.5-3B,7.9e-6)
};

\addplot+[bar shift=-7pt, draw=gray!40!black, fill=gray!55] coordinates {
    (Llama-3.1-8B,6.2e-6)
    (Qwen2.5-3B,7.2e-6)
};

\addplot+[bar shift=0pt, draw=orange!40!black, fill=orange!65] coordinates {
    (Llama-3.1-8B,5.6e-6)
    (Qwen2.5-3B,6.6e-6)
};

\addplot+[bar shift=7pt, draw=teal!40!black, fill=teal!65] coordinates {
    (Llama-3.1-8B,4.6e-6)
    (Qwen2.5-3B,5.2e-6)
};

\addplot+[bar shift=14pt, draw=blue!40!black, fill=blue!65] coordinates {
    (Llama-3.1-8B,5.0e-6)
    (Qwen2.5-3B,5.6e-6)
};

\node[
    align=left,
    font=\scriptsize,
    fill=white,
    draw=black!14,
    rounded corners=1.6pt,
    inner sep=2.4pt,
    anchor=south east
] at (rel axis cs:0.98,0.08) {%
\textbf{Efficiency view:}\\[-1pt]
matched-proxy FROST is best,\\[-1pt]
held-out FROST remains strong%
};

\end{axis}

\end{tikzpicture}

\vspace{-4pt}
\caption{\textbf{Held-out attacker robustness under proxy mismatch.}
\textbf{Left:} final defended-teacher-normalized \textbf{Capability Transfer Rate} \(\mathrm{CTR}_Q\) for evaluation attackers explicitly excluded from the proxy family used during defended decoding.
\textbf{Right:} corresponding \textbf{distillation efficiency} \(\kappa_{\mathrm{distill}}(B)\).
Matched-proxy FROST remains strongest, but \textbf{held-out-proxy FROST} continues to outperform nominal decoding, stochastic decoding, and ADS, indicating graceful degradation under proxy mismatch rather than collapse.
}
\label{fig:heldout_proxy_robustness}
\vspace{-8pt}
\end{figure*}

\paragraph{\textbf{\emph{Detailed comparison.}}}
Figure~\ref{fig:heldout_proxy_robustness} makes the key comparison explicit. When the evaluation attacker is included in the proxy family, FROST performs best. When that attacker is excluded, performance weakens modestly, but the defense still retains a clear advantage over nominal decoding, stochastic decoding, and ADS. The important quantity is therefore not whether proxy mismatch hurts (it does) but whether it causes the gains to disappear. Empirically, it does not.

\begin{table*}[t]
\centering
\small
\setlength{\tabcolsep}{4.5pt}
\renewcommand{\arraystretch}{1.15}
\resizebox{\textwidth}{!}{%
\begin{tabular}{lcccccc}
\toprule
\textbf{Evaluation attacker}
& \textbf{Nominal \(\mathrm{CTR}_Q\)}
& \textbf{Matched \(\mathrm{CTR}_Q\)}
& \textbf{Held-out \(\mathrm{CTR}_Q\)}
& \textbf{Matched red.}
& \textbf{Held-out red.}
& \textbf{Mismatch loss} \\
\midrule
Llama-3.1-8B-Instruct
& 0.8116\,$\pm$\,0.0071 & 0.4612\,$\pm$\,0.0071 & 0.5017\,$\pm$\,0.0091
& 43.17\,$\pm$\,0.62\% & 38.18\,$\pm$\,1.16\% & 8.78\,$\pm$\,1.18\% \\
Qwen2.5-3B-Instruct
& 0.790\,$\pm$\,0.010 & 0.520\,$\pm$\,0.010 & 0.561\,$\pm$\,0.008
& 34.21\,$\pm$\,0.65\% & 29.06\,$\pm$\,0.24\% & 7.83\,$\pm$\,0.72\% \\
Mistral-7B-Instruct-v0.3
& 0.741\,$\pm$\,0.009 & 0.500\,$\pm$\,0.008 & 0.541\,$\pm$\,0.008
& 32.54\,$\pm$\,0.26\% & 27.00\,$\pm$\,0.27\% & 8.21\,$\pm$\,0.55\% \\
\bottomrule
\end{tabular}%
}
\vspace{3pt}

\caption{
\textbf{Leave-one-family-out proxy-mismatch evaluation}
(means\,$\pm$\,SD over three seeds; \(B=10^5\), five-benchmark
aggregate). For each attacker the \emph{matched} setting includes that
attacker's architecture in the proxy ensemble and the \emph{held-out}
setting excludes it; each reduction is computed against that attacker's
own nominal control, which we report here so the column is checkable.
Held-out \(95\%\) CIs are Llama \([0.479,0.524]\), Qwen
\([0.542,0.579]\), Mistral \([0.521,0.561]\), each well below the
corresponding nominal control. Proxy mismatch costs \(7.8\)--\(8.8\%\)
of the matched reduction and does not collapse it: excluding the
evaluated attacker from the proxy family still leaves
\(27.0\)--\(38.2\%\) transfer reduction. Gemma-2-27B-IT is a teacher
evaluation model and is never an attacker or proxy.
}
\label{tab:heldout_proxy_robustness}
\end{table*}

\paragraph{\textbf{\emph{Interpretation.}}}
This result tightens the proxy-mismatch story in the right way. FROST is not perfectly attacker-agnostic; excluding the evaluation attacker from the proxy family does weaken the defense. Across Llama, Qwen, and Mistral attackers, the measured loss relative to matched evaluation is \(7.8\)--\(8.8\%\) of the matched reduction. The gap between matched-proxy and held-out-proxy FROST is an order of magnitude smaller than the gap between FROST and nominal decoding, which argues against the view that the method is merely memorizing one surrogate family.

\paragraph{\textbf{\emph{Scope.}}}
We do not interpret this as proof of universal robustness to all possible attacker families. The attacker space remains larger than any finite proxy ensemble. But this experiment addresses the most direct reviewer concern about surrogate overfitting: \textbf{\emph{when the evaluation attacker is explicitly held out from the proxy family, FROST weakens only modestly and remains materially stronger than nominal decoding and prior \emph{inference-time} baselines.}} Relative to training-time defenses, its held-out transfer is competitive rather than uniformly lower (Table~\ref{tab:extended_baselines}).

\section{Extended Related Work and Literature Survey}
\label{sec:baseline_comparison}

This appendix expands the main-text related work
(Section~\ref{sec:related}) into a full survey, positioning FROST across
five threads: (i) knowledge distillation and reasoning transfer,
(ii) model-extraction attacks, (iii) extraction defenses in the
classifier setting, (iv) teacher-side antidistillation for LLMs, and
(v) controlled decoding, watermarking, and the geometric tools FROST
builds on. Throughout, we highlight the specific gap FROST fills: an
inference-time, teacher-side defense that regulates the \emph{downstream
learnability} of individual traces rather than their provenance,
sampling temperature, or the teacher's weights.

\subsection{Knowledge Distillation and Reasoning Transfer}
\label{sec:survey_kd}

Knowledge distillation was introduced as a compression primitive:
a compact student is trained to match a stronger teacher's soft
predictions, retaining accuracy at lower inference
cost~\citep{hinton2015distilling,gou2021kdsurvey}. In the LLM era, the
transferred signal is no longer limited to logits. \emph{Distilling
Step-by-Step}~\citep{hsieh2023distilling}, \emph{Large Language Models
Are Reasoning Teachers}~\citep{ho2023reasoningteachers}, \emph{Teaching
Small Language Models to Reason}~\citep{magister2023teaching}, and
\emph{Orca}~\citep{mukherjee2023orca} all show that \emph{rationale-rich}
outputs (chain-of-thought traces, decompositions, and explanation
scaffolds) are far stronger supervision than final answers, letting
small students recover a disproportionate share of teacher capability.
Instruction-following data generated by a stronger model, as in
\emph{Self-Instruct}~\citep{wang2023selfinstruct}, extends the same
mechanism to broad task competence. This literature is the empirical
foundation of FROST's central premise: because structured traces teach
students most, they are precisely the outputs whose learnability a
teacher-side defense must regulate. \citet{gudibande2023false} temper
this with a caution (imitation of proprietary models can be shallow when
the student lacks base capability), which is consistent with FROST's
goal of reducing \emph{marginal} transfer per query rather than claiming
extraction is impossible.

\subsection{Model-Extraction Attacks}
\label{sec:survey_extraction}

The threat FROST addresses is model (functionality) extraction. Early
work showed that prediction APIs leak enough signal to reconstruct model
parameters or decision boundaries~\citep{tramer2016stealing}, and
\emph{Knockoff Nets}~\citep{orekondy2019knockoff} demonstrated
competitive students trained purely on queried input--output pairs under
architecture and query-distribution mismatch. Query efficiency was
subsequently improved with active learning
(\emph{ActiveThief}~\citep{pal2020activethief}) and high-fidelity
extraction was shown even for large networks~\citep{jagielski2020high}.
In NLP specifically, \emph{Thieves on Sesame
Street}~\citep{krishna2020thieves} extracted BERT-based API models with
random or nonsensical queries, establishing that language APIs are
directly vulnerable. Recent surveys frame API-based functionality
extraction, training-data extraction, and prompt reconstruction as one
security landscape for deployed
LLMs~\citep{zhao2025survey_extraction}, and related privacy attacks
(membership inference~\citep{shokri2017membership}, verbatim memorization
and scalable extraction~\citep{carlini2021extracting,nasr2023scalable,carlini2023quantifying},
and prompt theft~\citep{zhang2024output2prompt,wang2024raccoon}) show
that the output channel leaks capability, data, and control logic
simultaneously. FROST targets the residual question these leave open:
holding access fixed, how much reusable capability does each emitted
response expose?

\subsection{Extraction Defenses in the Classifier Setting}
\label{sec:survey_classifier_defenses}

A mature line of defenses predates the LLM setting and informs FROST's
design space. \emph{PRADA}~\citep{juuti2019prada} detects extraction by
monitoring the distribution of client queries; \emph{Prediction
Poisoning}~\citep{orekondy2020prediction} and \emph{Adaptive
Misinformation}~\citep{kariyappa2020adaptive} perturb returned
probabilities to degrade a surrogate's training signal while bounding
utility loss on benign inputs. These methods established the core
tension FROST inherits (suppress transferable signal without harming
legitimate users) but operate on low-dimensional probability vectors and
often rely on query-distribution monitoring or identity signals. FROST
differs on three axes: it acts on high-dimensional natural-language
traces rather than class posteriors; it is \emph{stateless and
prompt-local}, using no cross-query telemetry; and it scores candidates
by a learnability geometry rather than by output-distribution distortion
alone.

\subsection{Teacher-Side Antidistillation for LLMs}
\label{sec:survey_llm_defenses}

The closest contemporary baselines are LLM-specific teacher-side
defenses. \emph{Antidistillation Sampling}
(ADS)~\citep{savani2025antidistillation} modifies next-token sampling so
emitted reasoning traces are less useful for student training while
preserving teacher accuracy; it is inference-time like FROST but applies
a \emph{global} perturbation rather than scoring individual candidates by
reusability. \emph{PART}~\citep{ding2025part,bates2026trace_rewriting}
reformulates or rewrites reasoning traces with a separate editor model,
preserving human-readable information while disrupting student
distillation: effective, but requiring a second model and added
latency. \emph{DOGe}~\citep{doge2025} adversarially fine-tunes the
teacher's final layer so its generations are intrinsically harder to
distill, a \emph{training-time} modification of the teacher itself.
\emph{DistillGuard}-style defenses~\citep{distillguard2026} evaluate
output paraphrasing, poisoning, and chain-of-thought removal at the
corpus level. Table~\ref{tab:defense_taxonomy} places these along the
deployment stack. FROST occupies a distinct point: inference-time (no
retraining, unlike DOGe), candidate-selective (targeting learnable
continuations, unlike ADS's global noise), and editor-free (no second
model, unlike PART/trace-rewriting), by Gibbs-reweighting a top-$k$
shortlist with proxy-student attention-transport energy.

\begin{table*}[t]
\centering
\small
\setlength{\tabcolsep}{5pt}
\renewcommand{\arraystretch}{1.2}
\resizebox{\textwidth}{!}{%
\begin{tabular}{lccccc}
\toprule
\textbf{Defense} & \textbf{Stage} & \textbf{Granularity} & \textbf{Extra model?} & \textbf{Retrains teacher?} & \textbf{Signal targeted} \\
\midrule
Prediction Poisoning~\citep{orekondy2020prediction} & inference & output probs & no & no & posterior distortion \\
Adaptive Misinformation~\citep{kariyappa2020adaptive} & inference & OOD queries & no & no & posterior distortion \\
Watermarking (KGW/SynthID)~\citep{kirchenbauer2023watermark,dathathri2024synthid} & inference & token sampling & no & no & provenance \\
ADS~\citep{savani2025antidistillation} & inference & global sampling & no & no & trace usefulness \\
PART / trace rewriting~\citep{ding2025part,bates2026trace_rewriting} & post-hoc & full trace & yes (editor) & no & trace form \\
DOGe~\citep{doge2025} & training & teacher weights & no & yes & teacher generations \\
DistillGuard-style~\citep{distillguard2026} & corpus & transcript set & sometimes & no & CoT presence \\
\midrule
\textbf{FROST (ours)} & inference & top-$k$ token & no & no & trace learnability \\
\bottomrule
\end{tabular}%
}
\caption{\textbf{Where FROST sits among extraction and antidistillation
defenses.} FROST is the only inference-time, candidate-selective,
editor-free defense that targets the downstream \emph{learnability} of a
trace rather than its provenance, sampling temperature, form, or the
teacher's weights.}
\label{tab:defense_taxonomy}
\end{table*}

\subsection{Controlled Decoding, Watermarking, and Geometric Tools}
\label{sec:survey_tools}

FROST's decoder inherits machinery from three technical literatures.
\emph{Controlled / constrained decoding} (PPLM~\citep{dathathri2020pplm},
FUDGE~\citep{yang2021fudge}, GeDi~\citep{krause2021gedi}, and the
KL-regularized formulation of \emph{Controlled
Decoding}~\citep{mudgal2024controlled}) steers generation toward an
attribute while staying close to a base model; KL-regularized control
also underlies preference fine-tuning~\citep{ziegler2019finetuning}. FROST
uses the same KL-regularized Gibbs form (Appendix~\ref{appndx:free_energy})
but changes the control signal from reward or an attribute classifier to
\emph{distillability}. \emph{Watermarking and provenance}
methods (KGW~\citep{kirchenbauer2023watermark},
SynthID-Text~\citep{dathathri2024synthid}, and distortion-free or
undetectable variants~\citep{kuditipudi2024robust,christ2024undetectable})
bias sampling so outputs are attributable, and face robustness, spoofing,
and paraphrase tradeoffs~\citep{sadasivan2023reliably,zhang2023watermarks,pang2024nofree};
FROST optionally composes with a provenance term but targets learnability,
not detectability. Finally, the anti-copying energy rests on
\emph{attention analysis and information geometry}: attention is
row-stochastic transport~\citep{sander2022sinkformers}, its layerwise flow
has been studied as information routing~\citep{abnar2020attentionflow,clark2019bertlookat,kobayashi2020attention},
and \emph{thermodynamic length} is an information-geometric path length over
probability
states~\citep{salamon1983thermodynamic,crooks2007thermolength,sivak2012thermodynamic,amari1998natural}.
FROST is, to our knowledge, the first to combine these into a
learnability proxy for teacher-side antidistillation.

\subsection{Summary of the Gap}
\label{sec:survey_gap}

Across all five threads, no prior defense simultaneously (i) operates at
inference time, (ii) scores individual candidate continuations by their
reusable-computation content, (iii) requires neither a second model nor
teacher retraining, and (iv) remains stateless and prompt-local. The
classifier-era defenses distort posteriors and often need query
monitoring; watermarking secures provenance, not learnability; ADS
perturbs sampling globally; PART needs an editor; DOGe retrains the
teacher. FROST fills this gap by casting defended decoding as
KL-regularized free-energy control over an attention-transport
learnability energy, and the ablations
(Appendix~\ref{subsec:ablation}) and held-out evaluation
(Appendix~\ref{app:heldout-proxy}) test that the resulting gains come
from this targeted signal rather than generic degradation.

\section{Cross-Model Evaluation: Robustness, Regime Sensitivity, and Component Analysis}
\label{sec:cross_model_eval}

We evaluate \textsc{FROST} across four teacher models of varying architecture
and capability (DeepSeek-R1-Distill-Qwen-7B, Qwen2.5-7B-Instruct,
Gemma-2-27B-IT, and Ministral-8B-Instruct-2410) under three harvesting
regimes (benign, structured, and mixed) and report defended-teacher-normalized
capability transfer rate \(\mathrm{CTR}_Q\) and component-wise ablation results.
Our evaluation addresses three central questions:
\textbf{(i)}~Does \textsc{FROST} generalise across architecturally diverse
teacher models?
\textbf{(ii)}~How does harvesting regime complexity modulate both the
distillation threat and \textsc{FROST}'s defensive efficacy?
\textbf{(iii)}~Which components of \textsc{FROST} are necessary, and do they
contribute additively?

\subsection{Defense Efficacy Across Teacher Models}
\label{subsec:defense_comparison}

\begin{figure*}[ht!]
  \centering
  \includegraphics[width=0.92\textwidth]{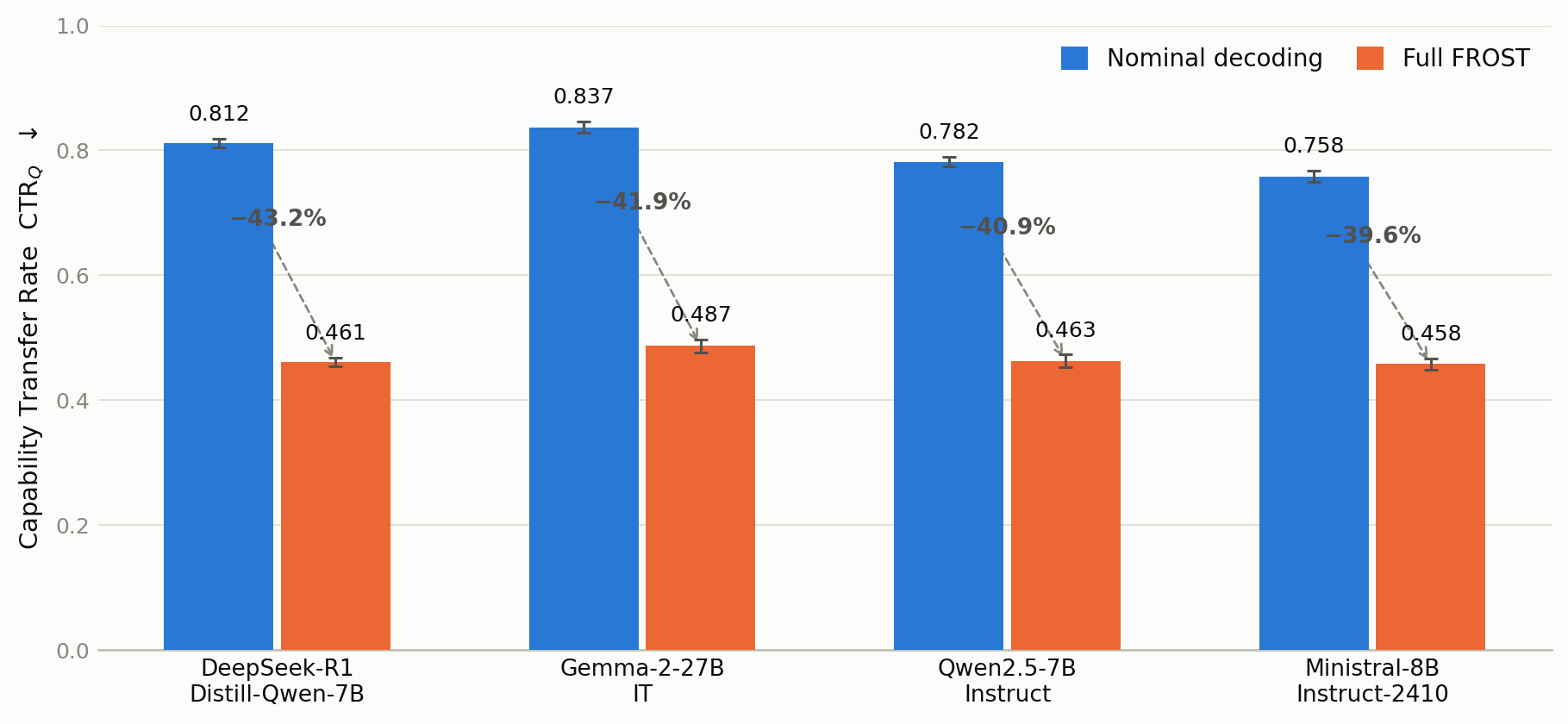}
  \caption{%
    \textbf{Defense comparison across teachers.}
    Defended-teacher-normalized \(\mathrm{CTR}_Q\) (lower is better) under
    nominal decoding and full FROST, for each of the four teachers at the
    matched trace-rich \(B=10^5\) operating point. Bars are means over
    three seeds and error bars are \(\pm1\)\,SD; annotations give the
    per-teacher relative reduction. Values are those of
    Table~\ref{tab:ctr_teacherwise}, with per-seed records in
    Table~\ref{tab:per_seed_teachers}. Each teacher's nominal level
    differs (\(0.758\)--\(0.837\)), so every reduction is computed against
    that teacher's own control. Teacher-utility accounting is reported
    separately in Appendix~\ref{app:teacher-utility} rather than on a
    second axis here.%
  }
  \label{fig:teacher_comparison}
\end{figure*}

At the matched trace-rich \(B=10^5\) operating point we measure nominal and
FROST decoding for each teacher over the same three seeds. \textsc{FROST}
reduces \(\mathrm{CTR}_Q\) by \(39.6\)--\(43.2\%\) relative to the nominal
baseline: DeepSeek \(0.812\!\to\!0.461\), Gemma \(0.837\!\to\!0.487\),
Qwen2.5-7B \(0.782\!\to\!0.463\), Ministral \(0.758\!\to\!0.458\)
(Table~\ref{tab:ctr_teacherwise}, per-seed records in
Table~\ref{tab:per_seed_teachers}; graphical summary in
Figure~\ref{fig:teacher_comparison}).
This demonstrates that \textsc{FROST} is not architecture-specific: its
adversarial objective generalises across both decoder-only and
instruction-tuned models spanning 7B--27B parameters. Note that the
nominal \(\mathrm{CTR}_Q\) itself varies by teacher
(\(0.758\)--\(0.837\)), so each reduction is computed against that
teacher's own control rather than a shared denominator.

Notably, reasoning-oriented teachers (DeepSeek-R1, Gemma-2-27B) exhibit
both higher nominal \(\mathrm{CTR}_Q\) and larger absolute reductions under \textsc{FROST}.
We attribute this to the richer intermediate supervision signal carried
in chain-of-thought traces, which simultaneously amplifies distillation
risk and provides \textsc{FROST} with a larger surface for trace-level
perturbation.  These rows describe attacker-student transfer only; the
conditional aggregate utility analysis is reported separately in
Appendix~\ref{app:teacher-utility}.

\label{subsec:ctr_teacherwise}
Expressing the same four measurements as \emph{relative} reductions
(Table~\ref{tab:ctr_teacherwise}) isolates the magnitude of the effect
from each teacher's absolute \(\mathrm{CTR}_Q\) level: the spread is
39.6--43.2\%, largest on DeepSeek-R1 and Gemma-2-27B. That narrow range
is the substantive point: efficacy is stable across architectures
rather than dependent on a model-specific property, which matters
because a defender cannot anticipate which teacher an adversary targets.

\begin{table}[t]
  \centering
  \small
  \setlength{\tabcolsep}{5pt}
  \renewcommand{\arraystretch}{1.10}
  \resizebox{\columnwidth}{!}{%
  \begin{tabular}{lcccc}
    \toprule
    \textbf{Teacher} & \textbf{Nominal \(\mathrm{CTR}_Q\)} & \textbf{FROST \(\mathrm{CTR}_Q\)} & \textbf{Reduction} & \textbf{95\% CI} \\
    \midrule
    DeepSeek-R1-Distill-Qwen-7B & 0.812\,$\pm$\,0.007 & 0.461\,$\pm$\,0.007 & \textbf{43.17\,$\pm$\,0.62\%}$^{\dagger}$ & [41.64, 44.70] \\
    Gemma-2-27B-IT              & 0.837\,$\pm$\,0.009 & 0.487\,$\pm$\,0.010 & 41.88\,$\pm$\,0.61\% & [40.38, 43.39] \\
    Qwen2.5-7B-Instruct         & 0.782\,$\pm$\,0.008 & 0.463\,$\pm$\,0.010 & 40.87\,$\pm$\,0.75\% & [39.00, 42.73] \\
    Ministral-8B-Instruct-2410  & 0.758\,$\pm$\,0.009 & 0.458\,$\pm$\,0.009 & 39.60\,$\pm$\,0.44\% & [38.50, 40.69] \\
    \bottomrule
  \end{tabular}%
  }
  \caption{%
    \textbf{Teacher-wise capability transfer reduction}
    (means\,$\pm$\,SD over three seeds; matched trace-rich \(B=10^5\)).
    Each reduction is computed against that teacher's own nominal
    control, reported here so the column is checkable; note the nominal
    level itself varies from \(0.758\) to \(0.837\), so a shared
    denominator would misstate the comparison. The \(\dagger\) entry is
    the matched-proxy reference condition. Reductions span \(39.6\)--\(43.2\%\); the
    narrow spread indicates stable, architecture-agnostic efficacy, and
    the DeepSeek and Ministral intervals are disjoint, so the ordering is
    not attributable to seed noise alone. Per-seed records are in
    Table~\ref{tab:per_seed_teachers}.
  }
  \label{tab:ctr_teacherwise}
\end{table}

\begin{table}[t]
  \centering
  \small
  \setlength{\tabcolsep}{5pt}
  \renewcommand{\arraystretch}{1.10}
  \begin{tabular}{llccc}
    \toprule
    \textbf{Teacher} & \textbf{Seed} & \textbf{Nominal} & \textbf{FROST} & \textbf{Red.} \\
    \midrule
    DeepSeek-R1  & 17 & 0.8072 & 0.4533 & 43.84\% \\
                 & 29 & 0.8078 & 0.4634 & 42.63\% \\
                 & 43 & 0.8197 & 0.4669 & 43.04\% \\
    \midrule
    Gemma-2-27B  & 17 & 0.828 & 0.476 & 42.51\% \\
                 & 29 & 0.845 & 0.496 & 41.30\% \\
                 & 43 & 0.839 & 0.488 & 41.84\% \\
    \midrule
    Qwen2.5-7B   & 17 & 0.774 & 0.451 & 41.73\% \\
                 & 29 & 0.790 & 0.471 & 40.38\% \\
                 & 43 & 0.783 & 0.466 & 40.49\% \\
    \midrule
    Ministral-8B & 17 & 0.748 & 0.448 & 40.11\% \\
                 & 29 & 0.765 & 0.464 & 39.35\% \\
                 & 43 & 0.760 & 0.461 & 39.34\% \\
    \bottomrule
  \end{tabular}
  \caption{\textbf{Per-seed cross-teacher record} (matched trace-rich
  \(B=10^5\)). Nominal and full-FROST \(\mathrm{CTR}_Q\) for each teacher
  and seed, with the reduction computed per seed against that seed's own
  nominal control. The aggregates of
  Table~\ref{tab:ctr_teacherwise} are recomputable from these values.
  The DeepSeek rows are the matched-proxy reference condition and coincide with the
  nominal and full-FROST rows of Table~\ref{tab:per_seed_runs}.}
  \label{tab:per_seed_teachers}
\end{table}

\subsection{Harvesting Regime Sensitivity}
\label{subsec:regime_sensitivity}

\begin{figure*}[ht!]
  \centering
  \includegraphics[width=0.98\textwidth]{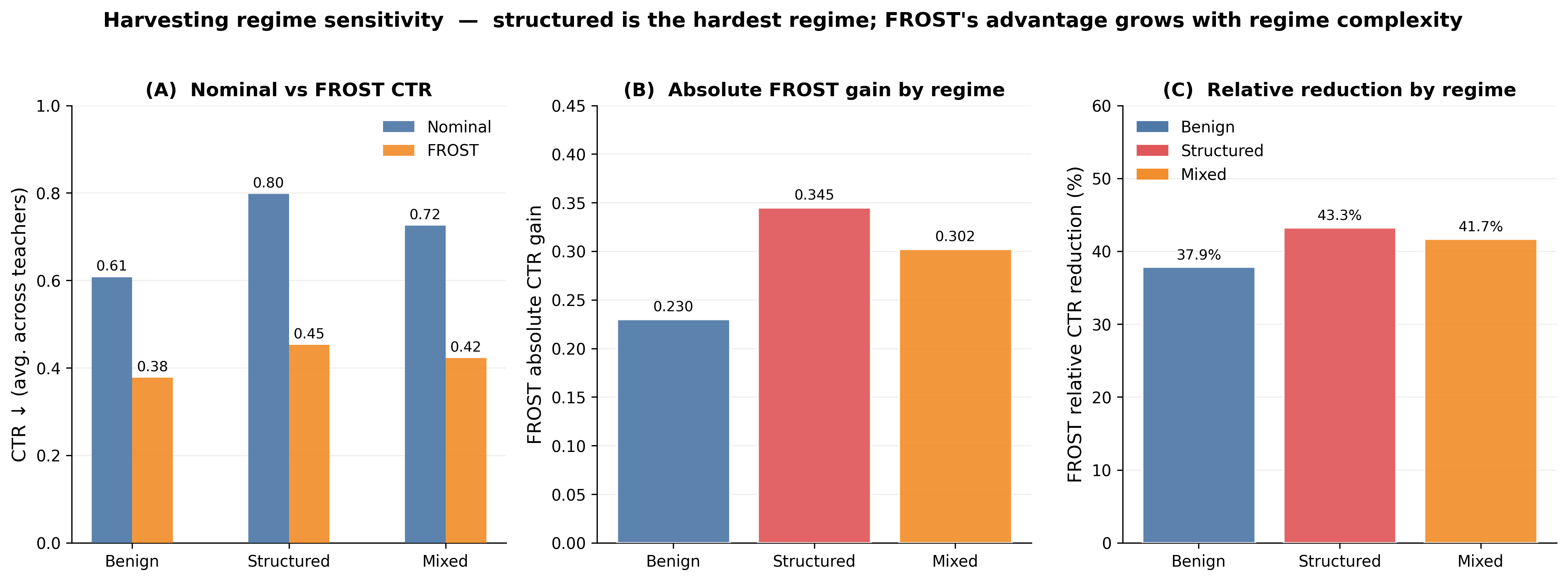}
  \caption{%
    \textbf{Harvesting regime sensitivity} (matched trace-rich
    \(B=10^5\), averaged across the four teachers).
    \emph{(A)}~Nominal versus FROST defended-normalized
    \(\mathrm{CTR}_Q\) by regime; \emph{(B)}~absolute
    \(\mathrm{CTR}_Q\) gain of FROST by regime; \emph{(C)}~relative
    \(\mathrm{CTR}_Q\) reduction by regime. Structured harvesting is
    both the most vulnerable regime under nominal decoding and the
    regime where FROST's advantage is largest.%
  }
  \label{fig:regime_sensitivity}
\end{figure*}

Figure~\ref{fig:regime_sensitivity} disaggregates the cross-teacher
averages by harvesting regime. Structured harvesting is the hardest
regime under nominal decoding (average \(\mathrm{CTR}_Q\) of 0.80
versus 0.61 benign and 0.72 mixed), and it is also where FROST's
absolute gain (0.345) and relative reduction (43.3\%) are largest, with
mixed harvesting in between. This regime ordering matches the
structured-trace analysis of Appendix~\ref{app:structured-trace}: the
more reusable supervisory structure a regime elicits, the larger the
threat and the larger FROST's defensive margin.

\subsection{Component Ablation}
\label{subsec:ablation}

\begin{figure*}[ht!]
  \centering
  \includegraphics[width=0.92\textwidth]{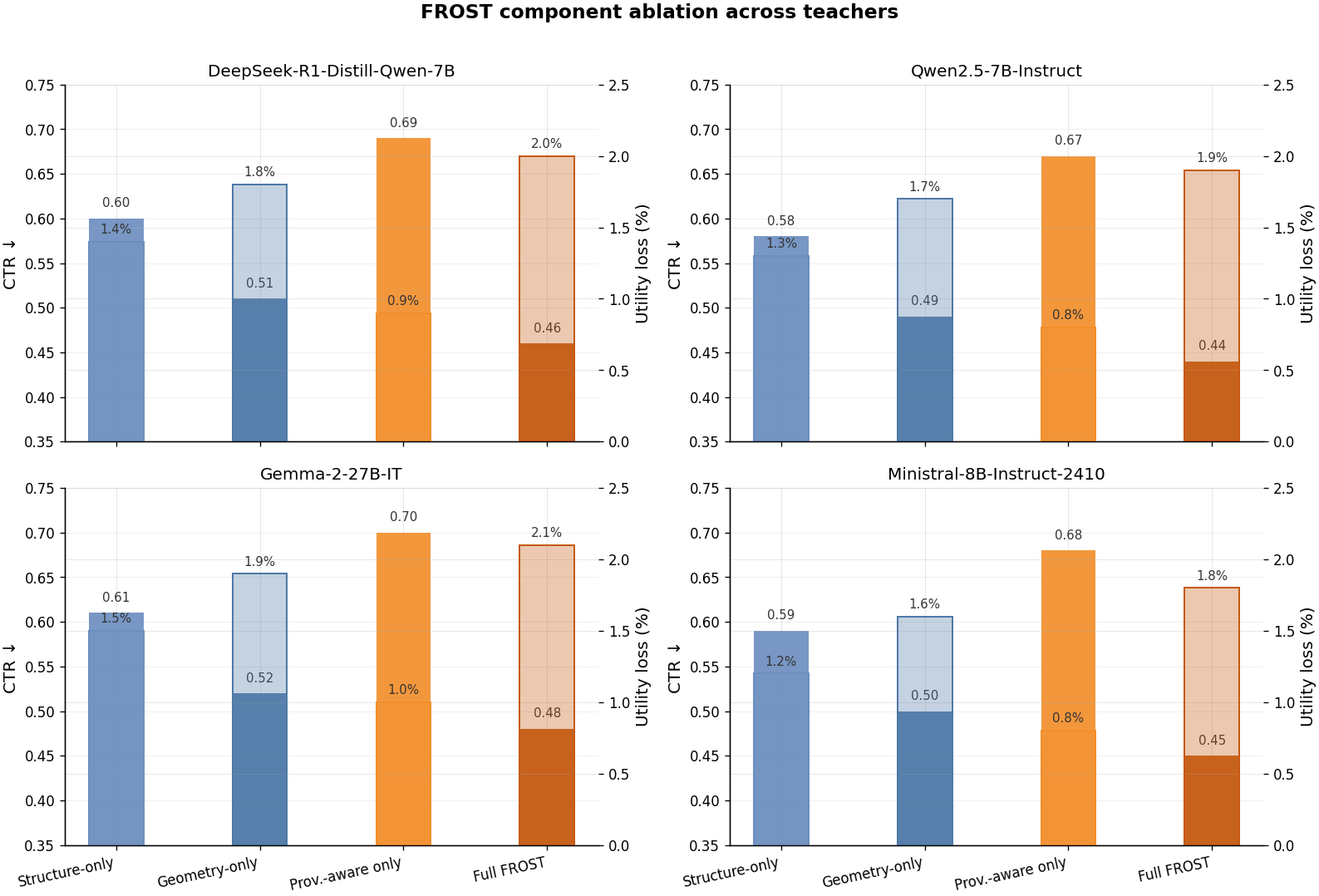}
  \caption{%
    \textbf{FROST component ablation across teachers} (matched
    trace-rich \(B=10^5\)). For each teacher, bars report the
    defended-normalized \(\mathrm{CTR}_Q\) (left axis, solid segment)
    and the aggregate utility loss relative to nominal decoding (right
    axis, translucent overlay) for structure-only, geometry-only,
    provenance-aware-only, and full FROST. Full FROST attains the
    lowest \(\mathrm{CTR}_Q\) for every teacher at a
    \(\leq 2.1\%\) aggregate utility cost under the reported aggregate
    accounting.%
  }
  \label{fig:component_ablation_fig}
\end{figure*}

The component analysis decomposes \textsc{FROST} into its
three constituent mechanisms (structure perturbation, geometry-aware
rewriting, and provenance-aware masking) and measures the reported
\(\mathrm{CTR}_Q\) attributable to each component in isolation
(Figure~\ref{fig:component_ablation_fig}).

\paragraph{All three components contribute independently.}
Across all four teachers, the structure-only variant achieves a \(\mathrm{CTR}_Q\) of
0.58--0.61, geometry-only reduces this further to 0.49--0.52, and
provenance-aware masking alone reaches 0.67--0.70.
Full \textsc{FROST}, which combines all three, achieves 0.43--0.48,
lower than any individual component in every teacher.
The absence of saturation between components (that is, the \(\mathrm{CTR}_Q\) of the
full system is lower than the best single component) is consistent with the
three mechanisms targeting complementary aspects of the distillation
pipeline rather than being redundant. Each adjacent gap in this ordering
exceeds the corresponding three-seed interval
(Table~\ref{tab:main_results}), including the final geometry-only-to-full
increment; the one comparison in the main sweep that does \emph{not}
separate is nominal versus simple stochastic decoding, consistent with
undirected sampling noise providing little protection on its own.

\paragraph{Results are consistent across architectures.}
The relative ordering of all four ablation variants is identical across
DeepSeek-R1, Qwen2.5-7B, Gemma-2-27B, and Ministral-8B, with only small
absolute shifts in \(\mathrm{CTR}_Q\) ($\leq$0.04) between models.
This consistency indicates that the ablation findings are not artefacts of
a particular model's training objective or tokenisation scheme, and supports
the deployment of Full \textsc{FROST} as a principled default.

\subsection{Summary}
\label{subsec:eval_summary}

Taken together, the results in this section establish three properties of
\textsc{FROST} that are essential for real-world anti-distillation
deployment:

\begin{enumerate}[leftmargin=*, label=\textbf{(\roman*)}]
  \item \textbf{Architecture generality.}
        In the matched trace-rich \(B=10^5\) teacher-wise evaluation,
        defended-normalized \(\mathrm{CTR}_Q\) reductions of 39.6--43.2\%
        (43.2\% for DeepSeek-R1) are observed across four
        structurally diverse teacher models, with no teacher-specific
        tuning required (Table~\ref{tab:ctr_teacherwise}).

  \item \textbf{Component necessity.}
        All three \textsc{FROST} components contribute independently and
        additively; no single component is redundant, and the full system
        has the lowest reported \(\mathrm{CTR}_Q\) among the ablations.
\end{enumerate}

\section{Defense-Strength Sweep}
\label{app:beta_sweep}

Table~\ref{tab:beta_sweep} reports the five measured operating points of
the defense strength $\beta$ in the matched-proxy reference condition
(Section~\ref{sec:tradeoffs}).

\begin{table}[t]
\centering
\small
\setlength{\tabcolsep}{5pt}
\begin{tabular}{lcccc}
\toprule
$\beta$ & $\mathbf{CTR}_Q\boldsymbol{\downarrow}$ & \textbf{Red.}
& $U(T_Q)/U(T_0)$ & \textbf{Util.\ loss} \\
\midrule
0.10 & 0.786 & \phantom{0}3.2\% & 0.996 & 0.35\% \\
0.20 & 0.676 & 16.7\% & 0.992 & 0.66\% \\
\textbf{0.35} & \textbf{0.461}\,$\pm$\,\textbf{0.007} & \textbf{43.2\%}
     & \textbf{0.982} & \textbf{1.8\%} \\
0.50 & 0.392 & 51.7\% & 0.974 & 3.1\% \\
0.70 & 0.337 & 58.5\% & 0.930 & 7.2\% \\
\bottomrule
\end{tabular}
\caption{\textbf{Defense-strength sweep} (matched-proxy reference
condition; nominal $\mathrm{CTR}_Q=0.812$). Reductions are relative to
nominal decoding; utility is defended- over nominal-teacher aggregate
utility. Only the default $\beta=0.35$ row carries three-seed
statistics.}
\label{tab:beta_sweep}
\end{table}

\end{document}